\documentclass{article}

\usepackage[margin=1in]{geometry}
\usepackage[round]{natbib}

\usepackage{amsmath,amsfonts,bm}

\def\eqref#1{equation~\ref{#1}}

\def\floor#1{\lfloor #1 \rfloor}
\def\1{\bm{1}}

\def\eps{{\epsilon}}

\def\vzero{{\bm{0}}}
\def\vone{{\bm{1}}}

\def\vtheta{{\bm{\theta}}}
\def\va{{\bm{a}}}
\def\vb{{\bm{b}}}
\def\vc{{\bm{c}}}

\def\ve{{\bm{e}}}

\def\vg{{\bm{g}}}
\def\vh{{\bm{h}}}

\def\vr{{\bm{r}}}

\def\vu{{\bm{u}}}
\def\vv{{\bm{v}}}
\def\vw{{\bm{w}}}
\def\vx{{\bm{x}}}
\def\vy{{\bm{y}}}
\def\vz{{\bm{z}}}

\def\mA{{\bm{A}}}
\def\mB{{\bm{B}}}
\def\mC{{\bm{C}}}
\def\mD{{\bm{D}}}
\def\mE{{\bm{E}}}
\def\mF{{\bm{F}}}

\def\mH{{\bm{H}}}
\def\mI{{\bm{I}}}
\def\mJ{{\bm{J}}}

\def\mM{{\bm{M}}}
\def\mN{{\bm{N}}}

\def\mP{{\bm{P}}}
\def\mQ{{\bm{Q}}}
\def\mR{{\bm{R}}}
\def\mS{{\bm{S}}}
\def\mT{{\bm{T}}}
\def\mU{{\bm{U}}}
\def\mV{{\bm{V}}}
\def\mW{{\bm{W}}}
\def\mX{{\bm{X}}}

\def\mZ{{\bm{Z}}}

\def\mSigma{{\bm{\Sigma}}}

\DeclareMathAlphabet{\mathsfit}{\encodingdefault}{\sfdefault}{m}{sl}
\SetMathAlphabet{\mathsfit}{bold}{\encodingdefault}{\sfdefault}{bx}{n}

\def\gE{{\mathcal{E}}}

\def\gN{{\mathcal{N}}}

\def\gP{{\mathcal{P}}}

\newcommand{\prob}{\mathbb{P}}
\newcommand{\E}{\mathbb{E}}
\newcommand{\Ls}{\mathcal{L}}
\newcommand{\R}{\mathbb{R}}

\DeclareMathOperator*{\argmax}{arg\,max}
\DeclareMathOperator*{\argmin}{arg\,min}

\DeclareMathOperator{\Sp}{span}

\renewcommand{\eqref}[1]{\textup{(\ref{#1})}}

\usepackage{microtype}
\usepackage{amssymb,amsthm,mathtools}
\usepackage{booktabs,multirow,array}
\usepackage{xcolor}
\usepackage{graphicx}
\usepackage{float}
\usepackage{enumitem,needspace}
\usepackage{algorithm}
\usepackage[noend]{algpseudocode}
\usepackage{tikz}
\usetikzlibrary{positioning,arrows.meta,calc}

\usepackage{hyperref}
\usepackage{url}
\usepackage[capitalise,noabbrev]{cleveref}

\hypersetup{colorlinks=true,linkcolor=black,citecolor=black,urlcolor=black,
  pdftitle={The Role of Weight Decay in Training Data Reconstruction from Feature-Learning Networks},
  pdfauthor={Edward Tansley, Coralia Cartis},bookmarksnumbered=true}

\newtheorem{theorem}{Theorem}[section]
\newtheorem{proposition}[theorem]{Proposition}
\newtheorem{lemma}[theorem]{Lemma}
\newtheorem{corollary}[theorem]{Corollary}
\newtheorem*{wdinfstatement}{Theorem~\ref{thm:wd-inf} (formal statement)}
\newtheorem*{acceptstatement}{Theorem~\ref{thm:accept} (formal statement)}
\theoremstyle{definition}
\newtheorem{assumption}{Assumption}
\theoremstyle{remark}
\newtheorem{remark}[theorem]{Remark}

\crefname{assumption}{Assumption}{Assumptions}
\crefname{conjecture}{Conjecture}{Conjectures}
\crefname{algorithm}{Algorithm}{Algorithms}

\def\valpha{{\bm{\alpha}}}
\def\vbeta{{\bm{\beta}}}
\def\vgamma{{\bm{\gamma}}}
\def\veta{{\bm{\eta}}}
\def\vzeta{{\bm{\zeta}}}
\def\vpsi{{\bm{\psi}}}
\def\vell{{\bm{\ell}}}
\def\mPi{{\bm{\Pi}}}

\newcommand{\Lrecon}{\mathcal{L}_{\mathrm{recon}}}
\newcommand{\Ltrain}{\mathcal{L}_{\mathrm{train}}}
\newcommand{\xh}{\tilde\vx}
\newcommand{\id}{\mathrm{id}}
\newcommand{\thref}{\vtheta_{\mathrm{ref}}}
\newcommand{\rref}{\rho_{\mathrm{ref}}}
\newcommand{\smin}{s_{\min}}

\newcommand{\miss}{\mathrm{miss}}
\newcommand{\pf}{_{\#}}

\newcommand{\muP}{$\mu$P}

\begin{document}

\title{The Role of Weight Decay in Training Data Reconstruction from Feature-Learning Networks}
\author{Edward Tansley\thanks{Mathematical Institute, Woodstock Road, University of Oxford, Oxford, UK, OX2 6GG. \texttt{edward.tansley@maths.ox.ac.uk}.} \quad and \quad Coralia Cartis\thanks{Mathematical Institute, Woodstock Road, University of Oxford, Oxford, UK, OX2 6GG. \texttt{coralia.cartis@maths.ox.ac.uk}.}}
\date{}

\maketitle

\begin{abstract}
The weights of a trained neural network can be used to reconstruct its training examples. Reconstruction guarantees in the neural tangent kernel (NTK) regime rely on per-neuron parameter changes vanishing as the width grows. We study what changes when wide networks learn features, in the maximal update parametrisation (\muP). For two-layer networks trained without weight decay, we prove that the stationarity attack has a nonzero residual at the true training data at short times during training (to leading order as the training time tends to zero), and our experiments show that this mismatch persists at convergence. With weight decay, the outcome depends on the reference relative to which the weights are penalised. For two-layer networks at exact stationary points, the distribution of the trained weights is absolutely continuous with respect to Lebesgue measure if and only if that of the reference is. With a random reference, the trained weights therefore avoid any fixed set of zero volume, whereas under standard weight decay every stationary point lies in such a set. With anchored weight decay, which penalises the distance to a random or pretrained reference, this identifies the active training points (those with nonzero loss derivative) at sufficient width. With standard weight decay, sufficiently few distinct neurons and a rank condition instead allow different datasets to satisfy the same stationarity equations. At global minimisers of the infinite-width mean-field problem, when the reference law has a density, the law of the trained neurons is the image of the reference law under the optimal transport map for the quadratic cost. For fully connected deep networks with anchored weight decay, the row space of the change in the matrix between the first two hidden layers equals the span of the first-layer features of the active training points. Under density, rank and width conditions, these points are the only inputs whose features lie in this span. This gives an algorithm that searches for points separately and filters candidates with a subspace test. Experiments on synthetic data, MNIST and CIFAR-10 distinguish local identifiability from blind search and demonstrate reconstruction from models trained in single precision, where two-layer networks are recovered directly and three-layer networks rely on the joint refinement stage once single-precision updates stall before forming a second-layer spectral gap.
\end{abstract}

\section{Introduction}
\label{sec:intro}

Neural networks are often trained on sensitive data and then released, for example after fine-tuning a pretrained model. Data reconstruction attacks aim to recover training data from the trained weights alone, testing whether individual examples are determined by the weights; neural networks can memorise examples \citep{zhang2017understanding,feldman2020does} and reproduce training data \citep{carlini2021extracting,carlini2023extracting}. \citet{haim2022reconstructing} used the result that homogeneous networks trained with exponentially tailed classification losses converge in direction to KKT points of a margin-maximisation problem \citep{lyu2020gradient,ji2020directional}. These points satisfy an optimality condition, $\vtheta=\sum_i\beta_i\nabla_\vtheta f_\vtheta(\vx_i)$, that an attacker can invert, and \citet{buzaglo2023deconstructing} extended it to stationary points with weight decay. \citet{loo2024understanding} proved that, in the infinite-width neural tangent kernel (NTK) regime, the training set is uniquely determined by the trained weights and initialisation: each neuron's parameter change vanishes with width, and the network is linearised around initialisation.

These NTK results leave open what changes when per-neuron parameter changes remain of order one during training. We study this in the maximal update parametrisation (\muP) of \citet{yang2021tensor}, which we call feature learning; for two-layer networks this coincides with the mean-field scaling \citep{mei2018mean,chizat2018global,rotskoff2018neural,sirignano2020mean}.

\begin{figure}[t]
\centering
\includegraphics[width=\textwidth]{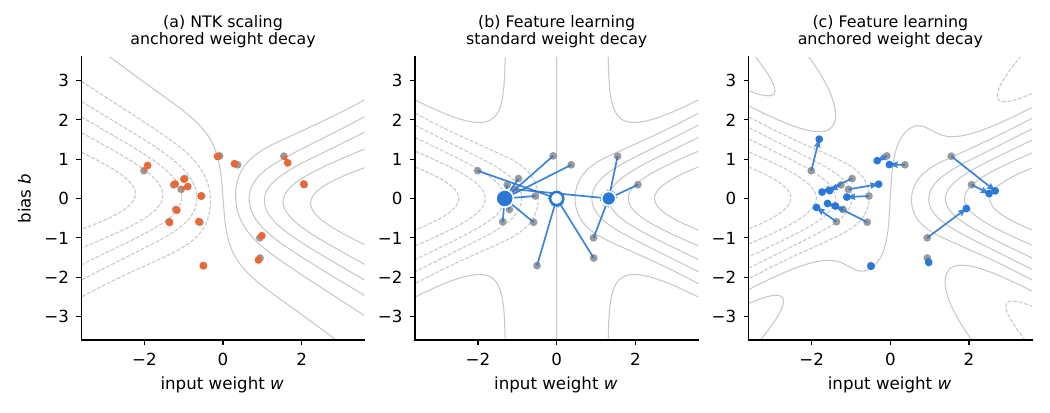}
\caption{Two-layer network ($m=300$, 15 neurons shown) trained to a stationary point on six 1D points; arrows join initial (grey) to trained input weights $(\vw,b)$, over level sets of $g_\mu$ (\cref{eq:gamma}). (a) NTK, anchored: $O(m^{-1/2})$ displacements. (b) Feature learning, standard: neurons converge to two sign-symmetric points and the origin. (c) Feature learning, anchored: order-one, non-degenerate displacements. Recovery: 6/6 in (a) and (c), 0/6 in (b).}
\label{fig:neurons}
\end{figure}

We compare two-layer networks trained with and without weight decay in both regimes, and study fully connected deep networks with anchored weight decay (tested at depths three and four). Our guarantees identify the active training points (those with nonzero loss derivative, hence the full set when all are active), and for the squared loss the coefficients also determine the labels (\cref{fig:neurons}).

We consider three questions. The first is whether the trained weights satisfy the equation that the attack inverts, the second is whether this equation has a unique solution, and the third is whether a blind search (initialised without knowledge of the data) finds it. Our theory answers the first two under explicit assumptions; our experiments answer the third and test the second locally by restarting near the true data (\cref{tab:summary}). Our contributions are as follows.

\begin{table}[t]
\centering\small
\caption{Summary of our findings. ``Recovered'' means that a blind attack finds the training points. ``Identifiable'' means global uniqueness under the density and width assumptions of \cref{thm:full}; local identifiability means uniqueness in a neighbourhood of the active training set.}
\label{tab:summary}
\begin{tabular}{@{}p{3.1cm}p{5.6cm}p{6.7cm}@{}}
\toprule
two layers & \textbf{NTK regime} & \textbf{feature learning}\\
\midrule
no weight decay & short-time residual has an extra factor $1/m$; recovery improves with width & positive short-time residual; persists empirically at convergence; 0\% of CIFAR-10 images recovered to 5\%, after fine-tuning and from initialisation\\
standard weight decay & nothing recovered & neurons concentrate on few vectors; non-unique in small networks; nothing recovered, also in larger networks with well-conditioned Jacobians\\
anchored weight decay & identifiable; most points recovered & identifiable; transport at infinite-width global minima; most points recovered\\
\midrule
deep, anchored & \multicolumn{2}{p{12.3cm}}{low-rank second-layer change; separate searches in the first-layer span with an acceptance test; all CIFAR-10 fine-tuning examples recovered at $n=20$ in float64 (three and four layers, feature learning)}\\
\bottomrule
\end{tabular}
\end{table}

\begin{itemize}
\item Without weight decay, we prove that the weight change leaves the span of the final per-example gradients at short times during training (to leading order as the training time $t\downarrow0$) under feature learning, whereas the leading coefficient carries an extra $1/m$ factor in the NTK scaling; experiments show the same contrast at convergence (\cref{sec:noreg}).
\item Treating standard ($\bar\vtheta=0$) and anchored ($\bar\vtheta=\vtheta_0$, L2-SP; \citealp{li2018explicit}) weight decay as regularisation relative to a reference, we prove for two-layer networks that stationary weights have a joint density (a distribution absolutely continuous with respect to Lebesgue measure) if and only if the reference does (\cref{sec:standard}). Under standard weight decay they lie in a fixed set of zero volume, and neurons can concentrate on so few distinct vectors that multiple datasets satisfy the same stationarity equations. With a reference having a joint density, the active training set is determined at sufficient width (\cref{sec:anchored}), and at infinite-width global minimisers the law of the trained neurons is the image of the reference law under the optimal transport map for the quadratic cost (\cref{thm:wd-inf}).
\item In deep anchored networks ($L\ge3$), we show that the change between the first two hidden layers has rank equal to the number of active points, its row space equals the active feature span at sufficient width, and the active points are its only preimages, yielding separate per-point searches and an acceptance test (\cref{sec:depth}).
\item We validate these predictions on synthetic data, MNIST and CIFAR-10 (including single-precision models), comparing both regimes, all three procedures, and fine-tuning versus training from initialisation (\cref{sec:experiments}). Near-truth and Jacobian tests separate local identifiability from blind search: under standard weight decay, larger two-layer networks have well-conditioned Jacobians, yet blind search recovers no point.
\end{itemize}

\paragraph{Related work.}
Recent theory gives reconstruction guarantees for linear-in-parameters models \citep{iurada2026law,tansley2026efficient} and two-layer polynomial networks \citep{shen2026identifiability}, while \citet{wynne2025reconstructing} writes the attack objective as a kernel discrepancy. Our finite-width identifiability proof adapts the counting argument of \citet{barzilai2025querying} using the joint density of anchored neurons. \citet{tansley2026efficient} extract the input span from the first-layer change; we apply this structure one layer up to learned features to isolate individual points (federated-learning attacks likewise use rank-one batch gradients; \citealp{zhu2021rgap,kariyappa2023cocktail,wang2023reconstructing}). Further related work and full statements of cited results are given in \cref{app:related,app:literature}.

\paragraph{Notation.}
We write vectors and matrices in bold lower- and upper-case letters, respectively. For a vector, matrix or parameter tensor, $\|\cdot\|$ is the entrywise Euclidean (Frobenius) norm and $\|\cdot\|_2$ is the operator norm. For a subspace $S$, $\mPi_S$ is the orthogonal projector onto $S$ and $\Sp$ denotes a span. For a two-layer neuron $\vu\coloneqq(a,\vw,b)$, we write $\vv\coloneqq(\vw,b)$ and $\xh\coloneqq(\vx,1)$, so that $\vw^\top\vx+b=\langle\vv,\xh\rangle$. For a map $T$ and a measure $\rho$, $T\pf\rho$ is the pushforward of $\rho$ by $T$, and a random vector has a \emph{joint density} if its law is absolutely continuous with respect to Lebesgue measure. The index $\ell$ denotes a layer, $\ell(\cdot,y)$ denotes the loss, and $\iota$ indexes weight and bias tensors (the network quantities $L,m_\ell,\vz_\ell,\vh_\ell,\ve_\ell$ are defined in \cref{sec:setup,sec:depth}).

\section{Setting}
\label{sec:setup}

\paragraph{Networks.}
We consider fully connected networks of depth $L\ge2$, counting the linear readout as a layer, with input dimension $m_0=d$ and hidden widths $m_1,\dots,m_{L-1}$:
\begin{equation}\label{eq:net-deep}
\begin{aligned}
\vh_0(\vx)&=\vx,\quad c_0=1,&\qquad f_\vtheta(\vx)&=c_{L-1}\va^\top\vh_{L-1}(\vx),\\
\vz_\ell(\vx)&=c_{\ell-1}\mW_\ell\vh_{\ell-1}(\vx)+\vb_\ell,&\qquad \vh_\ell(\vx)&=\sigma(\vz_\ell(\vx)),\quad 1\le\ell\le L-1.
\end{aligned}
\end{equation}
Here $\mW_\ell\in\R^{m_\ell\times m_{\ell-1}}$, $\va\in\R^{m_{L-1}}$, and the hidden widths are positive integers. The readout is linear and has no bias. The scaling factors $c_\ell$, and the tensor multipliers $P_\iota$ of \eqref{eq:objective} below, are fixed and positive, with $P_{\mW_1}=P_{\vb_1}$. We call a network deep when $L\ge3$. A two-layer network ($L=2$) with $m=m_1$ neurons and $c_m\coloneqq c_1$ is
\begin{equation}\label{eq:net}
f_\vtheta(\vx)=c_m\sum_{j=1}^m\phi(\vu_j;\vx),\qquad\phi(\vu;\vx)\coloneqq a\,\sigma(\vw^\top \vx+b),
\end{equation}
with neuron $\vu=(a,\vw,b)\in\R^{d+2}$, and all its tensors share one multiplier $P$.

\paragraph{Regimes.}
In the \emph{NTK} regime \citep{jacot2018neural}, $c_\ell=m_\ell^{-1/2}$ ($1\le\ell\le L-1$) and $P_\iota=1$. Under \emph{feature learning} (\muP{} for SGD; \citealp{yang2021tensor}) with equal hidden widths $m$, we set $c_\ell=m^{-1/2}$ ($1\le\ell\le L-2$), $c_{L-1}=1/m$, and $P_\iota=m$: preconditioned updates scale each tensor's step size by $P_\iota$ and divide its penalty in \eqref{eq:objective} by $P_\iota$. For $L=2$ this is the mean-field scaling ($c_m=1/m, P=m$); for $L\ge3$, \muP{} retains $m^{-1/2}$ on hidden layers rather than $1/m$ as in \citet{nguyen2020rigorous} \citep[App.~E]{yang2021tensor}. Unless stated otherwise, initial weights are independent centred Gaussians with variance $1/d$ in $\mW_1$ and $1$ elsewhere.

\begin{assumption}\label{as:sigma}
The activation $\sigma$ is real-analytic, not a polynomial, definable in an o-minimal expansion of the real field, and $\sigma'(t)\to0$ as $t\to+\infty$ or $t\to-\infty$. The loss $\ell(\cdot,y)$ is convex and real-analytic.
\end{assumption}

Both \cref{as:sigma} and the transport result in \cref{thm:wd-inf} are satisfied by tanh and the logistic sigmoid. The loss functions we consider are the squared loss $\ell(f,y)=\tfrac12(f-y)^2$ and the logistic loss $\ell(f,y)=\log(1+e^{-yf})$ (\cref{app:ablations}), both of which are convex and real-analytic.

\paragraph{Weight decay relative to a reference.}
With training data $(\vx_i,y_i)_{i\le n}$, a reference $\bar\vtheta$ and a strength $\lambda>0$, we minimise
\begin{equation}\label{eq:objective}
\Ls(\vtheta)\coloneqq\Ltrain(\vtheta)+\frac\lambda2\sum_\iota\frac{\|\vtheta_\iota-\bar\vtheta_\iota\|^2}{P_\iota},\qquad\Ltrain(\vtheta)\coloneqq\sum_{i=1}^n\ell\big(f_\vtheta(\vx_i),y_i\big),
\end{equation}
where $\iota$ runs over the weight and bias tensors ($P_\iota=P$ for two layers). \emph{Standard} weight decay sets $\bar\vtheta=0$, whereas \emph{anchored} weight decay sets $\bar\vtheta=\vtheta_0$, where $\vtheta_0$ is either the initialisation \citep{hu2020simple} or a pretrained model as in L2-SP fine-tuning \citep{li2018explicit}. We also consider training without weight decay. We write $\Delta\vtheta\coloneqq\vtheta-\bar\vtheta$ for the change from the reference, with $\Delta\mW_\ell$ and $\Delta\vb_\ell$ for the matrix and bias blocks, and let $\mathcal P$ denote the operator that multiplies tensor $\iota$ by $P_\iota$ (so $\mathcal P=P\mI$ for two layers).

\paragraph{The stationarity equation.}
Let $\beta_i\coloneqq-\ell'(f_\vtheta(\vx_i),y_i)/\lambda$ be the loss coefficients. At a stationary point of \eqref{eq:objective}, every tensor satisfies
\begin{equation}\label{eq:stat-deep}
\vtheta_\iota-\bar\vtheta_\iota=\sum_{i=1}^n\beta_i\,P_\iota\,\frac{\partial f_\vtheta(\vx_i)}{\partial\vtheta_\iota},
\end{equation}
which is the condition of \citet{haim2022reconstructing} and \citet{buzaglo2023deconstructing}. The training points with $\beta_i\neq0$ are called \emph{active}. For the squared loss $\ell(f,y)=\tfrac12(f-y)^2$ the labels follow from the coefficients, $y_i=f_\vtheta(\vx_i)+\lambda\beta_i$.

For a two-layer network, \eqref{eq:stat-deep} can be written neuron by neuron. Let $s_m\coloneqq Pc_m$ (so $s_m=1$ under feature learning and $m^{-1/2}$ in the NTK regime) and $\alpha_i\coloneqq s_m\beta_i$. With the signed measure $\mu\coloneqq\sum_i\alpha_i\delta_{\vx_i}$, whose atoms are the active training points, define
\begin{equation}\label{eq:gamma}
G_\mu(\vu)\coloneqq\sum_{i=1}^n\alpha_i\,\phi(\vu;\vx_i)=a\,g_\mu(\vw,b),\qquad g_\mu(\vw,b)\coloneqq\sum_{i=1}^n\alpha_i\,\sigma(\vw^\top \vx_i+b).
\end{equation}
At a stationary point, every neuron then satisfies
\begin{equation}\label{eq:stat}
\vu_j-\bar \vu_j=\nabla G_\mu(\vu_j),\qquad\text{equivalently}\qquad\nabla h_\mu(\vu_j)=\bar \vu_j,\quad h_\mu(\vu)\coloneqq\tfrac12\|\vu\|^2-G_\mu(\vu).
\end{equation}
The trained weights therefore give the values of $\nabla G_\mu$ at the $m$ neurons; reconstruction requires \eqref{eq:stat} to hold (at least approximately), the neurons to be sufficiently non-degenerate to determine $\mu$, and $\vtheta,\bar\vtheta$ to be observed to sufficient accuracy.

\paragraph{Threat model and attack.}
The attacks evaluated here use the training-set size $n$ and the input preprocessing, in addition to the trained weights, architecture, scaling, $\lambda$ and a reference $\thref$: the initialisation, the public pretrained model, or $0$. Knowing a random initialisation is a strong assumption, so we treat anchoring at initialisation mainly as a controlled setting and L2-SP fine-tuning from a public model as the practical case. The \emph{stationarity attack} \citep{haim2022reconstructing,buzaglo2023deconstructing} chooses candidates $\hat\mX=[\hat\vx_1,\dots,\hat\vx_k]^\top$ and coefficients $\hat\vbeta$ to solve
\begin{equation}\label{eq:attack}
\min_{\hat\mX\in\R^{k\times d},\,\hat\vbeta\in\R^{k}}\ \Lrecon(\hat\mX,\hat\vbeta),\qquad
\Lrecon(\hat\mX,\hat\vbeta)\coloneqq
\Big\|\vtheta-\thref-\sum_{p=1}^k\hat\beta_p\,\mathcal P\nabla_\vtheta f_\vtheta(\hat\vx_p)\Big\|^2.
\end{equation}
For a given $\hat\mX$, we eliminate $\hat\vbeta$ in closed form by variable projection \citep{golub1973differentiation,iurada2026law,tansley2026efficient}. For $\vtheta\neq\thref$, the \emph{projected residual} at the true data is \[ \varepsilon \coloneqq \frac{\min_{\hat\vbeta}\Lrecon(\mX,\hat\vbeta)}{\|\vtheta-\thref\|^2} = \frac{\|(\mI-\mP_\vtheta)(\vtheta-\thref)\|^2}{\|\vtheta-\thref\|^2}, \] where $\mP_\vtheta$ projects orthogonally onto $\Sp\{\mathcal P\nabla_\vtheta f_\vtheta(\vx_i):i\le n\}$. For $\vx_i\neq0$, a point is recovered if some candidate has relative error $\|\hat\vx-\vx_i\|/\|\vx_i\|\le 5\%$. The active signed measure is \emph{identifiable} if no other canonical signed measure (merged atoms, nonzero coefficients) with at most $k$ atoms satisfies the equations; local identifiability means uniqueness among $n$-atom datasets in a neighbourhood of $(\mX,\vbeta)$, tested numerically via full column rank of the candidate Jacobian in \eqref{eq:attack} and by attacks started from the true inputs perturbed by 1\% as well as larger perturbations up to 50\% (\cref{tab:radii}). A point that stays at a 1\% starting perturbation already meets the 5\% criterion, so we also report the final error and the fraction returning below $0.5\%$ (\cref{tab:cifar}).

\paragraph{Assumptions on training.}
\begin{assumption}\label{as:stationary}
The inputs are distinct, the reference $\bar\vtheta$ has a joint density, and the trained weights $\vtheta$ are an exact stationary point of \eqref{eq:objective}, obtained from $\bar\vtheta$ by a \emph{standard training procedure}.\footnote{The selected weights are measurable random variables satisfying stationarity, for example $\vtheta=T(\bar\vtheta,\xi)$ for a jointly Borel-measurable map $T$ and an auxiliary random seed $\xi$. The deterministic case omits $\xi$. Procedures built from finitely many continuous operations, or measurable pointwise limits of them (for example, standard training algorithms such as gradient descent, SGD, or Adam), have this measurability property.}
\end{assumption}

Under \cref{as:stationary}, exact stationarity gives \eqref{eq:stat} for two layers and \eqref{eq:stat-deep} at any depth, while a reference with a joint density gives trained weights with a joint density (\cref{thm:wd,lem:density-deep}). A random initialisation has this property, as does a pretrained model satisfying \cref{cor:ft}(a). In particular, preconditioned heavy-ball momentum on \eqref{eq:objective}, $\vv^{(s+1)}=\gamma\vv^{(s)}+\mathcal P\nabla\Ls(\vtheta^{(s)})$ and $\vtheta^{(s+1)}=\vtheta^{(s)}-\eta\vv^{(s+1)}$ ($\gamma\in[0,1)$, $\eta>0$, $\vv^{(0)}=0$), has fixed points $(\vtheta^*,\vv^*)$ with $\vv^*=0$ and $\nabla\Ls(\vtheta^*)=0$; because weight decay is coupled inside $\nabla\Ls$, stationary points satisfy \eqref{eq:stat-deep} with the unchanged parameter $\lambda$, continuous updates preserve the measurability condition of \cref{as:stationary}, and under anchored weight decay (or without weight decay) $\mathrm{row}(\Delta\mW_1^{(s)})\subseteq\Sp\{\vx_i\}$ holds at every step (\cref{prop:twolayer}).

\section{Two-layer networks}
\label{sec:twolayer}

The short-time, density and null-space results of this section extend to $L\ge3$ and the neuron count extends to the first layer (\cref{sec:depth,app:deep-stat,app:depth}), whilst the deep identifiability analogue is \cref{thm:zeros} and the infinite-width mean-field results are specific to two layers.

\subsection{Training without weight decay}
\label{sec:noreg}

Under unregularised gradient flow, $\Delta\vtheta(t)\coloneqq\vtheta(t)-\vtheta_0$ integrates gradients along the trajectory, so when their span changes (as occurs for order-one neuron displacements), $\Delta\vtheta(t)$ need not lie in the span of the final per-example gradients. With $\thref=\vtheta_0$, let $\varepsilon_m(t)\coloneqq\|(\mI-\mP_t)\Delta\vtheta(t)\|^2/\|\Delta\vtheta(t)\|^2$, where $\mP_t$ projects onto the span of the per-example gradients at $\vtheta(t)$. The following theorem, the proof of which is given in \cref{app:proof-short}, shows that $\varepsilon_m(t)$ is positive at short times.

\begin{theorem}\label{thm:short}
Consider a two-layer network \eqref{eq:net} satisfying \cref{as:sigma}, trained by preconditioned gradient flow $\dot\vtheta=-P\nabla\Ls$ on the squared loss without weight decay ($\lambda=0$). Let the inputs $\vx_1,\dots,\vx_n$ be distinct and let $\vtheta_0$ have a joint density. Then, almost surely, as $t\downarrow0$,
\begin{equation*}
\varepsilon_m(t)=\kappa_m\,s_m^2\,t^2+O(t^3),
\end{equation*}
where $s_m\coloneqq Pc_m$ ($s_m=1$ under feature learning and $s_m=m^{-1/2}$ in the NTK regime) and $\kappa_m$ depends only on $\vtheta_0$, $c_m$, $\sigma$ and $(\vx_i,y_i)_{i\le n}$ (not on $P$ or $t$). If moreover $m>2n$, then $\kappa_m>0$ almost surely.
\end{theorem}

\begin{figure}[t]
\centering
\includegraphics[width=\textwidth]{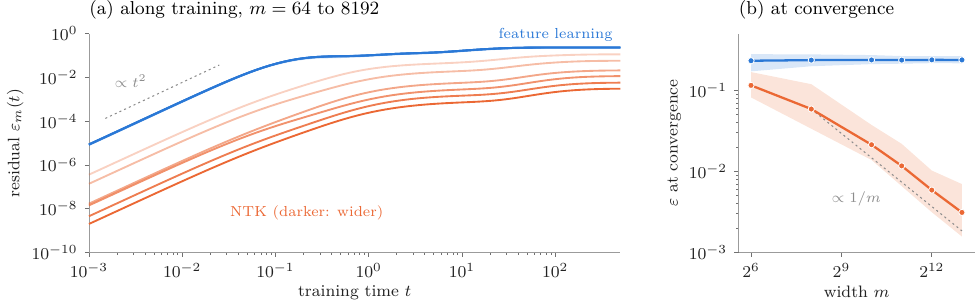}
\caption{Projected residual $\varepsilon_m(t)$ for unregularised two-layer gradient flow ($n=20$, $d=10$, $m\in\{64,256,1024,2048,4096,8192\}$; geometric mean over 3 datasets $\times$ 5 seeds). (a) Short-time scaling $\kappa_ms_m^2t^2$ (\cref{thm:short}): feature-learning curves ($s_m=1$) coincide and plateau at $O(1)$, while NTK curves ($s_m^2=1/m$) drop with $m$. (b) At convergence, $\varepsilon_m$ remains near $0.24$ under feature learning and decreases approximately as $1/m$ in NTK (shading: range).}
\label{fig:twolayer}
\end{figure}

Thus, under feature learning ($s_m=1$), the leading coefficient is positive at each admissible width, whereas in the NTK regime the leading term carries the factor $s_m^2=1/m$. Under feature learning, for i.i.d.\ initial neurons whose law has a density, is invariant under $(a,\vw,b)\mapsto(-a,\vw,b)$, and has finite moments, and under conditions on the activation satisfied by tanh and the logistic sigmoid (\cref{as:symmetric}), if $\vy\neq0$ then $\kappa_m$ converges almost surely to a positive limit as $m\to\infty$ (\cref{prop:kappainf}). At convergence (\cref{fig:twolayer}, and \cref{fig:residual}a on CIFAR-10), the residual remains nearly constant in $m$ under feature learning and decreases approximately as $1/m$ in NTK.

\subsection{Weight decay relative to a reference}
\label{sec:standard}

With weight decay relative to a reference $\bar\vtheta$, \eqref{eq:stat} defines the map $\Psi:\vtheta\mapsto(\nabla h_{\mu(\vtheta)}(\vu_j))_j$ sending trained weights to $\bar\vtheta$. The following theorem, the proof of which is given in \cref{app:proof-wd}, shows that $\vtheta$ inherits a joint density from $\bar\vtheta$, and conversely.

\Needspace{10\baselineskip}
\begin{theorem}\label{thm:wd}
Consider a two-layer network \eqref{eq:net} satisfying \cref{as:sigma} with $\lambda>0$ and distinct inputs $\vx_1,\dots,\vx_n$. Let $\vtheta$ be a stationary point of \eqref{eq:objective} for a random reference $\bar\vtheta$, obtained by a standard training procedure (in the sense of the footnote to \cref{as:stationary}). Then $\vtheta$ has a joint density if and only if $\bar\vtheta$ has one. In particular, under standard weight decay ($\bar\vtheta=0$), every stationary point lies in a fixed Lebesgue-null set, independently of the initialisation.
\end{theorem}

The map $\Psi$ is locally Lipschitz, so a reference with a density gives trained weights with a density. Its Jacobian is invertible outside a null set, which gives the converse. \Cref{thm:wd} holds in both the NTK and \muP{} regimes.

In the two-layer mean-field limit of \muP{} \citep{mei2018mean,chizat2018global,yang2021tensor}, both $f_\vtheta=\frac1m\sum_j\phi(\vu_j;\cdot)$ and $\frac{\lambda}{2m}\sum_j\|\vu_j-\bar\vu_j\|^2$ are averages over neurons. For reference law $\rref$ and $\lambda>0$, we define the infinite-width problem as minimising $J(\rho)\coloneqq F(\rho)+\frac\lambda2W_2^2(\rho,\rref)$ over trained laws $\rho$ (\cref{app:proof-wd}), where $F$ is the training loss and $W_2$ the Wasserstein distance (one implicit Euler step of length $1/\lambda$ from $\rref$; \citealp{jordan1998variational}). Writing $\mu^*\coloneqq\sum_i\alpha_i^*\delta_{\vx_i}$ with $\alpha_i^*\coloneqq-\ell'(f_{\rho^*}(\vx_i),y_i)/\lambda$ at a minimiser $\rho^*$, we prove the following theorem in \cref{app:proof-wd}.

\Needspace{10\baselineskip}
\begin{theorem}\label{thm:wd-inf}
In the feature-learning mean-field problem of minimising $J(\rho)=F(\rho)+\frac\lambda2W_2^2(\rho,\rref)$ ($\lambda>0$) over probability laws with finite second moment, let \cref{as:sigma} hold, let $\sigma$ be bounded, and let $\rref$ have finite second moment. Then a minimiser $\rho^*$ exists, and at any minimiser every optimal coupling $\pi^*$ of $\rref$ and $\rho^*$ satisfies, for $\pi^*$-almost every $(\bar\vu,\vu)$,
\[
\vu\in\mathop{\rm argmin}_{\vu'\in\R^{d+2}}\Big\{\tfrac12\|\vu'-\bar\vu\|^2-G_{\mu^*}(\vu')\Big\},\qquad
\nabla h_{\mu^*}(\vu)=\bar\vu.
\]
The law $\rho^*$ has a density if and only if $\rref$ does. If $\rref$ has a density, then $\rho^*=(\nabla h^\star_{\mu^*})\pf\rref$, where $h^\star_{\mu^*}$ is the convex conjugate of $h_{\mu^*}$ and $\nabla h^\star_{\mu^*}$ is the optimal transport map. If $\rref=\delta_0$, then $\rho^*$ is supported on $\mathop{\rm argmin}h_{\mu^*}$, a set of zero volume.
\end{theorem}

\Cref{thm:wd,thm:wd-inf} therefore distinguish standard and anchored weight decay through a single property of the reference, namely whether it has a density. Under standard weight decay the reference is a point, so the trained neurons are supported on a Lebesgue-null set: the global minimisers of $h_{\mu^*}$ at infinite width, and the critical points of $h_\mu$ at finite width (\cref{fig:neurons}b). Under anchored weight decay the trained weights retain a joint density at finite width, and at infinite-width global minimisers the neuron law is the pushforward of $\rref$ by an optimal transport map (\cref{fig:neurons}c), coinciding with one implicit Euler (JKO) step of length $1/\lambda$ inverted exactly by \eqref{eq:stat}. A pretrained model reached by finitely many analytic gradient steps at non-exceptional step sizes retains a joint density, whereas one at an exact standard-decayed stationary point does not (\cref{cor:ft}).

We now consider standard weight decay in more detail. Its reference is $0$, so setting $\bar\vu=0$ in \eqref{eq:stat} shows that every neuron at a stationary point is a critical point of $h_\mu$. Let $K$ be the number of distinct neurons, counted up to the sign symmetry $\vu\mapsto-\vu$ when $\sigma$ is odd, with the zero neuron omitted in the odd-activation case because its stationarity equations vanish for every candidate dataset. This leads to the following proposition, which is proved in \cref{app:proof-standard}.

\begin{proposition}\label{prop:fix}
Consider a two-layer network \eqref{eq:net} satisfying \cref{as:sigma} with distinct inputs $\vx_1,\dots,\vx_n$ at a stationary point $\vtheta$ of \eqref{eq:objective} under standard weight decay ($\bar\vtheta=0$, $\lambda>0$).
\begin{enumerate}[label=(\roman*)]
\item If the critical points of $h_\mu$ occupied by the neurons are non-degenerate, the number of distinct neurons is at most a finite constant depending only on $n,d,\sigma$, independently of the width.
\item Let $M\le K(d+2)$ be the number of reduced equations after omitting the $d+1$ identically zero input-weight equations at the zero neuron when it is occupied (and its output-weight equation whenever $\sigma(0)=0$). The Jacobian of \eqref{eq:stat} with respect to $(\mX,\vbeta)$ at the true dataset has a null space of dimension at least $n(d+1)-M\ge n(d+1)-K(d+2)$. For the squared loss, if $n(d+1)>M$ and the $M$-row reduced Jacobian has full row rank, the real-labelled datasets in a neighbourhood of $(\mX,\vy)$ for which $\vtheta$ is stationary form a manifold of dimension $n(d+1)-M$.
\end{enumerate}
\end{proposition}

Hence, under non-degeneracy, standard weight decay yields at most finitely many distinct neurons independently of $m$, and a positive-dimensional manifold of datasets whenever $K(d+2)<n(d+1)$ and the rank condition holds (though some singular cases remain identifiable, e.g.\ $n=1$ in \cref{rem:counterexample}). In small networks $K(d+2)\ll n(d+1)$ and the attack achieves near-zero residual at non-training datasets, whereas in larger networks $K(d+2)$ can exceed $n(d+1)$ and the Jacobian can be well conditioned, yet blind search still recovers no point (\cref{sec:exp-two,app:twolayer}).

\subsection{Identifiability under anchored weight decay}
\label{sec:anchored}

When $\bar\vtheta$ has a joint density (e.g.\ random initialisation or \cref{cor:ft}(a)), so does $\vtheta$ (\cref{thm:wd}), allowing us to adapt the counting argument of \citet{barzilai2025querying} to the \emph{output-weight equations} $a_j-\bar a_j=g_\mu(\vw_j,b_j)$ ($j\le m$). Using \cref{thm:wd,thm:wd-inf}, we prove the following theorem in \cref{app:proof-full}.

\begin{theorem}\label{thm:full} Consider a two-layer network \eqref{eq:net} satisfying \cref{as:sigma} with $\lambda>0$.
\leavevmode
\begin{enumerate}[label=(\roman*)]
\item Under \cref{as:stationary}, if $k\ge n$ and $m>n+k(d+1)$, then almost surely $\mu$ is the only canonical signed measure with at most $k$ atoms that satisfies the output-weight equations.
\item Under the conditions of \cref{thm:wd-inf}, at a global minimiser of the infinite-width mean-field problem, if $\rref$ has a density, the joint law of the reference and trained neurons determines $\mu^*$.
\end{enumerate}
\end{theorem}

Part (i) determines the active points, their coefficients, and (for squared loss) labels in both regimes by a dimension count: another $k$-atom measure has only $n+k(d+1)$ degrees of freedom to match $m$ equations at generic neurons (\cref{thm:wd}). Part (ii) holds for any $n,d$: $\nabla G_{\mu^*}=\id-\nabla h_{\mu^*}$ is analytic and known $\rho^*$-almost everywhere (on a set of positive volume), hence everywhere, and its first coordinate $g_{\mu^*}$ determines $\mu^*$ since $\sigma$ is non-polynomial; in the NTK regime, by contrast, the unscaled infinite-width joint law is data-independent for trained weights that do not increase the objective, such as global minimisers (\cref{rem:ntk}), though rescaled displacements can still depend on the data. When all $n$ points are active, local identifiability among $n$-atom datasets from the output-weight equations alone holds if and only if $m\ge n(d+1)$ (\cref{prop:localread}); combining them with the first-layer equations gives almost-sure local identifiability of \eqref{eq:stat} among $n$-atom datasets whenever $m\ge n(\min\{d,n-1\}+1)$ (\cref{cor:localfull}), which equals $n^2$ when $d\ge n-1$.
\section{Deep neural networks}
\label{sec:depth}

We now consider deep networks ($L\ge3$) with anchored weight decay. The results of this section hold at every finite width for any fixed positive scalings, and so for \muP{} and the NTK scaling. The second-layer change gives an objective that targets one training point at a time. Each such search has $d$ unknowns, whereas the joint stationarity formulation has $k(d+1)$, or $kd$ after eliminating its coefficients.

Let $\ve_\ell(\vx)\coloneqq\nabla_{\vz_\ell}f_\vtheta(\vx)$ be the backward signal at hidden layer $\ell$, including derivatives through all subsequent layers. Its recursion is given in \cref{app:deep-stat}. Since $\partial f/\partial \mW_2=c_1\,\ve_2(\vx)\vh_1(\vx)^\top$, every per-example gradient with respect to $\mW_2$ is an outer product of a backward signal and the example's features. Let $q\coloneqq\#\{i:\beta_i\neq0\}$ be the number of active training points. At an anchored stationary point, \eqref{eq:stat-deep} gives
\begin{equation*}
\Delta\mW_2=P_{\mW_2}c_1\sum_i\beta_i\,\ve_2(\vx_i)\vh_1(\vx_i)^\top,
\end{equation*}
so the change in $\mW_2$ has rank at most $q$. The following proposition, the proof of which is given in \cref{app:proof-rank}, shows that equality holds and identifies the row space.

\begin{proposition}\label{prop:rank}
Consider \eqref{eq:net-deep} at a fixed finite depth $L\ge3$, with fixed positive scaling factors and tensor multipliers satisfying $P_{\mW_1}=P_{\vb_1}$. Let \cref{as:sigma,as:stationary} hold with anchored weight decay. Then, almost surely on the event $\{m_1,m_2\ge q\}$,
\begin{enumerate}[label=(\roman*)]
\item $\Delta\mW_2$ has rank $q$, with row space $\Sp\{\vh_1(\vx_i):\beta_i\neq0\}$ and column space $\Sp\{\ve_2(\vx_i):\beta_i\neq0\}$;
\item $\Delta\mW_1$ has row space $\Sp\{\vx_i:\beta_i\neq0\}$, and $[\Delta\mW_1,\ \Delta\vb_1]$ has row space $\Sp\{\xh_i:\beta_i\neq0\}$.
\end{enumerate}
\end{proposition}

As in \citet{tansley2026efficient}, we use the first-layer change to restrict the search to the input span. The second-layer change gives a pointwise constraint: a candidate's nonlinear features must lie in the span of the active training features.

\paragraph{A test for training points.}
For a subspace $S\subseteq\R^{m_1}$ (taking $S\coloneqq\mathrm{row}(\Delta\mW_2)$ below), define, for $\vx$ with $\vh_1(\vx)\neq0$ and for each active point $\vx_i$ (with $\sigma_{\min}$ the $d$-th singular value, zero if rank $<d$),
\begin{equation*}
D_S(\vx)\coloneqq\frac{\|(\mI-\mPi_S)\vh_1(\vx)\|^2}{\|\vh_1(\vx)\|^2},\qquad s_{\mathrm{loc},i}\coloneqq\frac{\sigma_{\min}\big((\mI-\mPi_S)D\vh_1(\vx_i)\big)}{\|\vh_1(\vx_i)\|},
\end{equation*}
so $D_S(\vx)=0$ iff $\vh_1(\vx)\in S$, and $s_{\mathrm{loc},i}$ measures the local sensitivity of $D_S^{1/2}$ near $\vx_i$. Using \cref{prop:rank}, the following theorem (proved in \cref{app:proof-zeros}) shows that the zeros of $D_S$ are exactly the active training points.

\begin{theorem}\label{thm:zeros}
Consider \eqref{eq:net-deep} at a fixed finite depth $L\ge3$, with fixed positive scaling factors and tensor multipliers satisfying $P_{\mW_1}=P_{\vb_1}$. Let \cref{as:sigma,as:stationary} hold with anchored weight decay. Then, almost surely on the event $\{m_2\ge q,\ m_1\ge q+d+1\}$, the zeros of $D_S$ are exactly the active training points, and $s_{\mathrm{loc},i}>0$ for each of them.
\end{theorem}

Only $m_1,m_2$ appear because the backward-rank argument in \cref{app:proof-rank} requires only positive widths above layer two. The proof applies the dimension count of \cref{thm:full}(i) to $\vh_1$: outside the training set, $d+q$ unknowns cannot satisfy $m_1\ge q+d+1$ generic feature-span equations. When $m_1<q+d$, the proof shows that $s_{\mathrm{loc},i}=0$, so the zeros of $D_S$ in $\R^d$ need not be isolated. Restricting $\vx$ to $V\coloneqq\mathrm{row}(\Delta\mW_1)$, of dimension $r\le\min\{d,q\}$ (\cref{prop:rank}(ii)), replaces $d$ by $r$: on $\{m_2\ge q,\ m_1\ge q+r+1\}$ the zeros of $D_S$ in $V$ are almost surely the active training points, with positive restricted sensitivity (\cref{cor:zeros-span}). Isolated zeros permit separate local searches, though reaching them depends on initialisation.

With approximate stationarity or imprecise weights, the attacker has an estimate $S'$ of $S$ with error $\eta\coloneqq\|\mPi_{S'}-\mPi_S\|_2$, and we set $\miss_i\coloneqq\mathrm{dist}(\vh_1(\vx_i),S')/\|\vh_1(\vx_i)\|\le\eta$. \Cref{prop:stab,thm:accept} (proved in \cref{app:proof-stab-deep,app:proof-accept}) show that each active point remains near a local minimiser of $D_{S'}$ and that any point accepted below a small threshold lies near an active point.

\Needspace{10\baselineskip}
\begin{proposition}\label{prop:stab}
Let $\vx_i$ be an active training point with $\vh_1(\vx_i)\neq0$ and $s_{\mathrm{loc},i}>0$. Assume $\vh_1(\vx_i)\in S$ and that $\vh_1$ is $C^3$ on a neighbourhood of $\vx_i$. There are $r,\eta_0,C>0$, depending only on $s_{\mathrm{loc},i}$, a neighbourhood radius $r_0$ on which a lower bound on $\|\vh_1\|$ and bounds on the first three derivatives of $\vh_1$ hold, such that for any subspace $S'\subseteq\R^{m_1}$ with $\eta=\|\mPi_{S'}-\mPi_S\|_2\le\eta_0$, the objective $D_{S'}$ has a unique minimiser $\hat \vx_i$ within distance $r$ of $\vx_i$, and
\begin{equation*}
\|\hat \vx_i-\vx_i\|\ \le\ \frac{\miss_i}{s_{\mathrm{loc},i}}+C\eta^2.
\end{equation*}
\end{proposition}

The factor $1/s_{\mathrm{loc},i}$ explains why a small subspace error can give a large input error when the features vary slowly near a training point.

\begin{theorem}[informal]\label{thm:accept}
Under assumptions on the regularity of $\vh_1$, positive local sensitivities $s_{\mathrm{loc},i}$ and a positive exterior margin $\gamma$ on a compact search domain $K$, let $S'\subseteq\R^{m_1}$ satisfy $\|\mPi_{S'}-\mPi_S\|_2\le\eta$, let $\tau\ge0$, and suppose $\eta+\tau<\gamma$. Then every $\vx\in K$ with $D_{S'}(\vx)\le\tau^2$ satisfies
\[
\|\vx-\vx_i\|\le\frac{2(\tau+\eta)}{s_{\mathrm{loc},i}}
\]
for some active training point $\vx_i$. The \hyperref[thm:accept-general]{full formal statement is given in the appendix}.
\end{theorem}
Both results apply unchanged to $\vz\mapsto\vh_1(\mU_V\vz)$ on $\R^r$ with the restricted sensitivity of \cref{cor:zeros-span} when $V$ is exact (errors in $\hat V$ or $\vh_1$ are not covered).

\begin{algorithm}[t]
\caption{Reconstruction from the second layer}
\label{alg:subspace}
\begin{algorithmic}[1]
\Require trained weights $\vtheta$, anchor $\vtheta_0$ ($m_1,m_2\ge n$ for rank; $m_1\ge n+r+1$ for \cref{cor:zeros-span}); $n$; $r$; $k_S$; starts $R$; tolerances $\tau,\tau_{\mathrm{sup}}$
\State $\hat\mU\gets$ leading $r$ right singular vectors of $\Delta\mW_1$ \Comment{data span, \cref{prop:rank}(ii)}
\State $\Delta\mW_2=\mQ\mSigma \mZ^\top$ (SVD); $\hat q\gets n$ (or $\arg\max_{j\le n}s_j/s_{j+1}$ if points may be inactive)
\State $Q_{\hat q}\gets\Sp(\mQ_{:,1:\hat q})$, \;$S_{\hat q}\gets\Sp(\mZ_{:,1:\hat q})$, \;$S_{k_S}\gets\Sp(\mZ_{:,1:k_S})$ ($k_S\ge\hat q$)
\For{$j=1,\dots,R$}
  \State draw $\vz_0$; \;$\vx_j\gets \hat\mU \vz_j$, where $\vz_j$ locally minimises $D_{S_{k_S}}(\hat\mU \vz)$ from $\vz_0$
\EndFor
\State merge nearby $\vx_j$; for $\mB_j\coloneqq\ve_2(\vx_j)\vh_1(\vx_j)^\top$, accept if $\|\mB_j\|>0$, $D_{S_{\hat q}}(\vx_j)\le\tau^2$, and $\|\mB_j-\mPi_{Q_{\hat q}}\mB_j\mPi_{S_{\hat q}}\|<\tau_{\mathrm{sup}}\|\mB_j\|$
\State $\hat\vbeta\gets$ least-squares fit of \eqref{eq:stat-deep}; for squared loss, $\hat y_i=f_\vtheta(\hat \vx_i)+\lambda\hat\beta_i$
\State \emph{continuation and refinement:} increase $k_S$ and repeat, keeping accepted points fixed; rank remaining candidates by $D_{S_{\hat q}}$ and jointly refine with \eqref{eq:attack}
\end{algorithmic}
\end{algorithm}

\begin{figure}[t]
\centering
\includegraphics{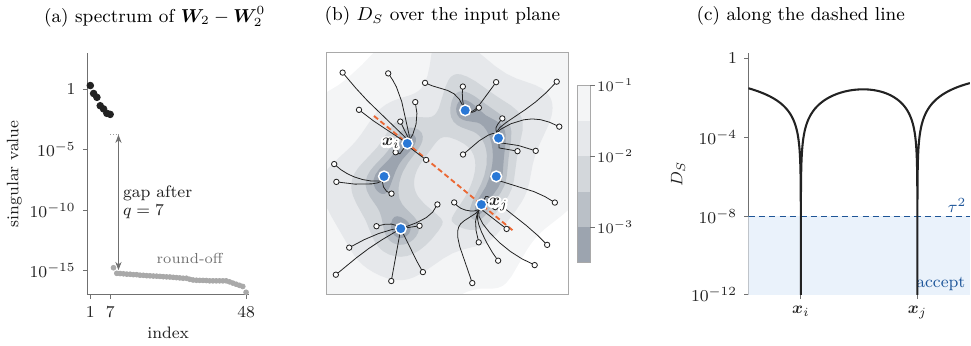}
\caption{The second-layer attack on a three-layer network ($m_1=m_2=48$, feature learning) at an anchored stationary point on $n=7$ points in $\R^2$. (a) $\Delta\mW_2$ has seven nonzero singular values (\cref{prop:rank}). (b) $D_S$ on a logarithmic scale (darker is smaller). Each of 36 local searches (lines) from a grid of starts (circles) ends at a training point (blue). (c) Along the dashed line in (b), $D_S$ vanishes only at the training points (\cref{thm:zeros}), and the threshold $\tau^2$ accepts only their neighbourhoods (\cref{thm:accept}).}
\label{fig:schematic}
\end{figure}

\paragraph{The two-layer results at depth.}
Without weight decay, the short-time residual is positive almost surely when $m_1\ge n$ and $m_\ell\ge2$ for $\ell\ge2$ (\cref{prop:short-deep}), while in the NTK regime a $\tilde O(1/m)$ high-probability upper bound follows for bias-free networks with Gaussian initialisation and smooth Lipschitz $\sigma$ from \citet[Thm.~3.2]{liu2020linearity}. With weight decay, a stationary point has a joint density if and only if the reference does (\cref{lem:density-deep}), duplicated neurons give the null-space bound of \cref{prop:fix}(ii) summed over layers (\cref{prop:fix-deep}), and the width-independent neuron count of \cref{prop:fix}(i) holds for the first layer (\cref{app:deep-stat,app:depth}). The infinite-width mean-field results (\cref{prop:kappainf,thm:wd-inf}, \cref{thm:full}(ii)) rely on neurons lying in a fixed space $\R^{d+2}$ and are proved only for two layers.

\paragraph{Comparison with two-layer networks.}
For two-layer networks, the output-weight equations identify the active set at sufficient width (\cref{thm:full}), whereas the bias-augmented first-layer span $\mathrm{row}([\Delta\mW_1,\Delta\vb_1])$ constrains inputs only to their affine hull (and $\mathrm{row}(\Delta\mW_1)$ to their linear span) and cannot isolate a point when at least two inputs are distinct (\cref{prop:twolayer}). The second-layer objective instead permits separate searches over $d$ input coordinates (reduced to at most $n$ inside the first-layer span under \cref{prop:rank}(ii)), with each candidate checked against the feature span (\cref{alg:subspace,fig:schematic}). The sufficient zero-set bound $q+d+1\le m_1$ is additive in $q$ and $d$, whereas the two-layer bound of \cref{thm:full}(i) grows with their product; once $q\ge m_1$, generic active features span the whole feature space and the test is uninformative.

\paragraph{Other training methods.}
Under standard weight decay, $\mW_2$ has the same outer-product form, so $\mathrm{rank}(\mW_2)\le K_2$ for $K_2$ distinct rows and its row space misses active features whenever $K_2$ is smaller than their span; without weight decay, the accumulated change need not factor through the final features (\cref{app:cifar-deep}). With anchored weight decay under minibatch SGD, $\mathrm{row}(\Delta\mW_1)$ remains in the input span (\cref{prop:twolayer}), while in our experiments minibatch noise leaves a positive residual, at which the blind attack still recovers 58--100\% of fine-tuning examples (\cref{app:ablations}).
\section{Experiments}
\label{sec:experiments}

We next compare equation validity, local recovery and blind search across regimes, references and depths. Whereas \cref{sec:twolayer,sec:depth} assume continuous gradient flow or exact stationarity and global-uniqueness widths, we test discrete gradient descent (with heavy-ball momentum, and minibatch SGD with momentum in \cref{app:ablations}) at finite tolerance, float32 checkpoints, and widths below \cref{thm:full}(i). Float64 runs with $n<d$ train the first layer in coordinates of the input span, which gives the same iterates as training in $\R^d$ in exact arithmetic (details in \cref{app:details,app:twolayer,app:results,app:precision-results,app:ablations}).

\paragraph{Setting.}
Our main experiments use $n=20$ binary-labelled examples from \emph{private} CIFAR-10 classes 5--9 \citep{krizhevsky2009learning}, trained either \emph{from initialisation} or \emph{fine-tuned} from a model pretrained on \emph{public} classes 0--4. From each starting point we train in NTK and feature learning with anchored ($\bar\vtheta=\vtheta_0$), standard ($\bar\vtheta=0$), or no weight decay across five seeds, using float64 gradient descent (with heavy-ball momentum $\gamma=0.9$ at fixed step size $\eta=5\times10^{-4}$) until $\varepsilon\le10^{-8}$ or the step limit (\cref{app:details}). Widths are $m\in\{2^{10},2^{12},2^{14}\}$ (two layers) and $m_1=m_2=1024$ (three layers, scalings of \cref{sec:setup}); recovery means relative error $\le5\%$. On held-out private-class images, anchored fine-tuning preserves the public model's balanced test accuracy (0.80--0.82), whereas standard weight decay yields the from-initialisation level (0.75; \cref{app:ablations}, which also covers MNIST and synthetic data \citealp{lecun1998gradient}).

\subsection{Two-layer networks}
\label{sec:exp-two}

\begin{figure}[t]
\centering
\includegraphics[width=\textwidth]{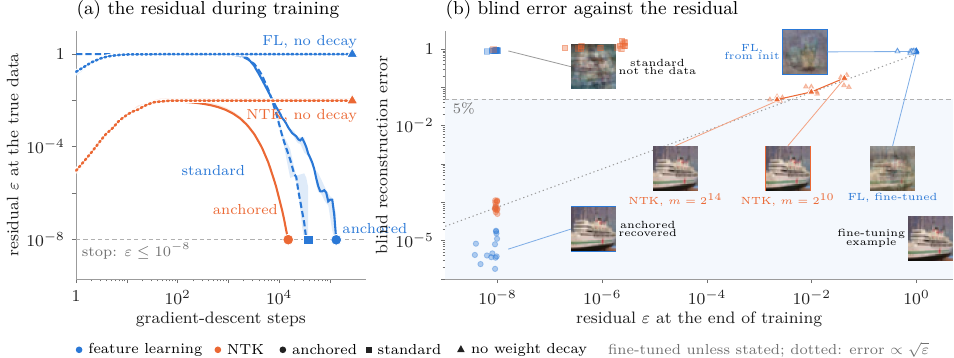}
\caption{CIFAR-10, two layers, $n=20$. (a) The residual $\varepsilon$ at the true data during training, for fine-tuned networks with $m=2^{12}$ (median and interquartile range over five seeds). Colour marks the regime and line style the procedure. (b) Median blind reconstruction error against the final residual, one point per network ($m=2^{10},2^{12},2^{14}$, five seeds, fine-tuned unless marked from initialisation; without weight decay at $T$). Insets: the reconstruction of one training example (seed 0). Dotted line: error $\propto\varepsilon^{1/2}$.}
\label{fig:residual}
\end{figure}

\emph{Without weight decay} (\cref{fig:residual}a), once the training loss is minimised the projected residual plateaus at an order-one value under feature learning (1.0 fine-tuned and 0.7 from initialisation at $m=2^{12}$, \cref{tab:cifar}) across all widths and starting points, whereas in NTK it decreases approximately as $1/m$ ($4.3\times10^{-2}$, $1.0\times10^{-2}$ and $2.2\times10^{-3}$ at $m=2^{10},2^{12},2^{14}$ after fine-tuning). For anchored and unregularised NTK networks, blind error scales as $\varepsilon^{1/2}$ (\cref{fig:residual}b), so NTK recovery increases with width (20\% fine-tuned and 0\% from initialisation at $m=2^{12}$, rising to 53\% and 10\% at $m=2^{14}$), while feature-learning recovery remains 0\%.

The \emph{starting point} does not change this outcome under feature learning. Without weight decay, every gradient step (with or without momentum) changes the first layer by outer products with the training inputs, so the row space of $\Delta\mW_1$ lies in their span and the attack searches only within this at-most-$n$-dimensional subspace (\citealp{tansley2026efficient}; \cref{app:details}). Within this subspace, the blind attack returns reconstructions with median relative error 0.9 both after fine-tuning and from initialisation, and none has SSIM at least 0.9 (\cref{fig:images,tab:cifar}). This holds although the first-layer weight matrix undergoes a smaller relative change during fine-tuning ($\|\Delta\mW_1\|/\|\mW_{1,0}\|=0.22$, compared with $1.08$ from initialisation).

\emph{With weight decay}, \eqref{eq:stat} holds to the stopping tolerance and the outcome depends on the reference. Under anchored weight decay, the blind attack recovers 95--100\% of examples in both regimes and from both starting points (median relative error below $10^{-4}$ under feature learning and at most $2.2\times10^{-4}$ in NTK, \cref{tab:cifar}).

Under standard weight decay, the attack searches the same input span, yet blind recovery is 0\%. Blind attacks fit \eqref{eq:attack} at non-training images (median relative error 0.9 under feature learning and 1.2--1.3 in NTK), with a normalised objective below $\varepsilon$ in 57 of the 60 two-layer CIFAR-10 runs. An attack initialised 1\% from the true inputs ends at median relative error 0.040--0.041 under feature learning (0.11--0.15 in NTK) instead of converging back. From a 10\% perturbation it recovers 1.00 under anchored fine-tuning (returning even from 25\%, 0.98) against 0.00--0.02 under standard decay (\cref{app:cifar}). These results are consistent with the nonuniqueness of \cref{prop:fix}, which holds among real-labelled datasets, and the attack does not restrict the labels to $\pm1$. In larger two-layer networks (MNIST-50, $n=100$), standard weight decay leaves enough distinct neurons for a well-conditioned Jacobian, yet blind search still recovers no point (\cref{app:twolayer}).

\subsection{Three-layer networks}
\label{sec:exp-depth}

We evaluate the second-layer attack on three-layer networks. On CIFAR-10, fine-tuned anchored $\Delta\mW_2$ exhibits the rank-$n$ structure of \cref{prop:rank} with geometric mean ratio $s_n/s_{n+1}=9.0\times10^4$ (33 from initialisation, where training stops at $T$ with $\varepsilon=8.2\times10^{-7}$), versus 1.0--1.1 without weight decay. \Cref{alg:subspace} recovers all 20 fine-tuned examples in every seed with precision 1 on accepted candidates, and 0.54 from initialisation. On matched two-layer networks the blind attack recovers 99\% and 87\%.

Joint optimisation of \eqref{eq:attack} on the three-layer networks inside the same input span recovers 0.90 fine-tuned at $n=20$ and 0.76 against 1.00 for \cref{alg:subspace} at $n=50$ at matched wall-clock time, and 1.00 and 0.97 at the matched iteration budget (\cref{app:cifar-deep}). On CIFAR-10, searching the full input space ($m_1=1024<q+d$) recovers 0.00, also after joint refinement, whereas inside $\mathrm{row}(\Delta\mW_1)$ we have $m_1\ge q+r+1=41$ (\cref{cor:zeros-span}). On synthetic data, full-space search recovers 0.96--1.00 at $d\le200$, and at $d=784$ it recovers 0.75 under feature learning and 0.05 in NTK (\cref{app:results}). Four-layer networks give the same 100\% fine-tuned CIFAR-10 recovery (gap $3.5\times10^5$).

In float32 training (\cref{app:single}), small updates to $\mW_2=\mW_{2,0}+\Delta\mW_2$ stall before creating a gap at $n$ (gaps 1.0--1.1), yet $D_{S_n}$-ranked candidates warm-start joint refinement to recover 0.92 (\muP{}) and 0.94 (NTK) on MNIST and 0.96 (fine-tuned \muP{}), 0.79 (from-initialisation \muP{}), and 0.94--0.96 (NTK) on CIFAR-10. In a diagnostic control that stores $\Delta\vtheta$ separately, the gap is 89. Without weight decay, three-layer blind recovery is 0\% on CIFAR-10 and MNIST (\cref{app:cifar-deep}).

On synthetic data and MNIST-50 (\cref{app:id-vs-search}), three-layer blind recovery at $m=256$ stays at 0.90--1.00 (synthetic) and 0.85--1.00 (MNIST-50) up to $n=100$, and at 0.83--0.99 on synthetic data up to $n=600$ at $m=1024$, even where runs from initialisation stop at $T=3\times10^{5}$ before reaching $\varepsilon\le10^{-8}$. On two-layer networks of matched size, the blind attack recovers 0.98--1.00 (synthetic) and 0.77--1.00 (MNIST-50) up to $n=150$ (\cref{app:id-vs-search}).

\subsection{Fine-tuning examples}
\label{sec:images}

\begin{figure}[t]
\centering
\includegraphics[width=\textwidth]{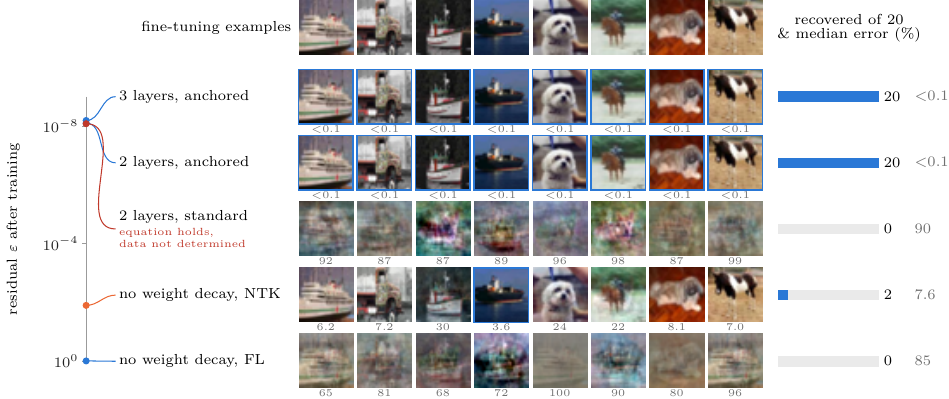}
\caption{Reconstructions of eight of the $n=20$ CIFAR-10 fine-tuning examples (seed 0), from three-layer ($m_1=m_2=1024$) and two-layer ($m=2^{12}$) networks, under feature learning unless marked NTK. Each row gives the residual at the end of training. Under each image is its relative error in percent, and blue frames mark errors below 5\%. Right: examples recovered out of 20, and the median error.}
\label{fig:images}
\end{figure}

\Cref{fig:images} illustrates these regimes on CIFAR-10 fine-tuning: anchored training recovers the examples at both depths, whereas under standard weight decay the attack returns non-training images that fit the stationarity equation better than the true data ($6\times10^{-10}$ against $\varepsilon=8\times10^{-9}$ in seed 0). Thus a small residual does not guarantee recovery (for example, under standard weight decay). Without weight decay, the attack on the NTK network returns reconstructions whose errors decrease with width (seed-median 0.18, 0.076 and 0.048 at $m=2^{10},2^{12},2^{14}$, \cref{fig:residual}b), whereas the reconstructions from the fine-tuned feature-learning network have median relative error 0.9 and do not resemble the training images.

\section{Conclusion}
\label{sec:discussion}

The stationarity equation evaluates a gradient field at the trained neurons, so the attack can identify the data only when the trained neurons are sufficiently non-degenerate to determine $\mu$. Without weight decay, we prove a positive short-time residual under feature learning and an extra $1/m$ NTK factor, and observe the same contrast at convergence. With weight decay, the reference changes the inverse problem: standard weight decay can concentrate neurons on too few distinct parameter vectors to determine the dataset, whereas a reference with a joint density preserves the genericity needed to identify the active training set at sufficient width. In deep anchored networks, the change between the first two hidden layers gives a feature-span test whose zeros are the active training points under our assumptions, permitting separate per-point searches (though finding those zeros remains an optimisation problem).

Across our experiments, anchored training permits accurate reconstruction of most training examples, both after fine-tuning and from initialisation on CIFAR-10. This holds in single precision as well: two-layer networks are recovered directly, whereas three-layer networks stall before forming a second-layer spectral gap and rely on joint refinement. The same contrast holds under the logistic loss, where finite weights keep all examples active, whilst minibatch SGD preserves the first-layer input-span inclusion and leaves a positive stationarity residual in our experiments, at which the attack still recovers most fine-tuning examples (\cref{app:ablations}).

\subsubsection*{AI disclosure}
Large language models (Claude Opus 5.5, GPT-6.2 Sol and Gemini 4 Neon) were used as part of the research process: to help prove theoretical results, to identify relevant literature, and to assist in implementing, debugging and running the numerical experiments, to produce figures, and to assist with drafting and editing the text. The authors reviewed and revised all AI-assisted material and take full responsibility for the correctness and content of the paper.

\subsubsection*{Acknowledgements}
ET's work was supported by the EPSRC Centre for Doctoral Training in Mathematics of Random Systems: Analysis, Modelling and Simulation (EP/S023925/1). CC's work was supported by the Hong Kong Innovation and Technology Commission (InnoHK Project CIMDA) and by the EPSRC grant EP/Y028872/1, Mathematical Foundations of Intelligence: An ``Erlangen Programme'' for AI.

\bibliography{refs}
\bibliographystyle{plainnat}

\clearpage
\appendix

\section{Related work}
\label{app:related}

\paragraph{Reconstruction from trained weights.}
\citet{haim2022reconstructing} introduced reconstruction from the stationarity conditions of homogeneous classifiers, based on the implicit bias of gradient descent towards margin maximisation \citep{lyu2020gradient,ji2020directional}. \citet{buzaglo2023deconstructing} extended it to multi-class problems, general losses and weight decay. \citet{loo2024understanding} analysed the NTK regime and related the attack to dataset distillation. \citet{tian2025simulating} reconstruct data by simulating training dynamics, and \citet{balle2022reconstructing} study an adversary who knows all but one training point.

\paragraph{Theory of reconstruction.}
Recent theory gives finite-width guarantees for random-feature and other linear-in-parameters models \citep{iurada2026law,tansley2026efficient}. \citet{shen2026identifiability} prove uniqueness for two-layer networks with polynomial activations of degree at least three, under interpolation and sample assumptions, and propose a splitting heuristic for the attack. Non-polynomial activations are a sufficient condition in our analysis, rather than a necessary one.

\citet{wynne2025reconstructing} shows that, at a stationary point, the attack objective is a kernel discrepancy between the true and candidate training sets, with a kernel built from gradients at the trained parameters. For two-layer networks our results say when this kernel separates finite atomic candidates: under anchored weight decay and $m>n+k(d+1)$ it separates the true measure from every signed measure with at most $k$ atoms, while under standard weight decay the candidate Jacobian has rank at most $K(d+2)$.

\citet{barzilai2025querying} show that a kernel machine's training set is identified by its values at about $n(d+1)$ points drawn from a density. We adapt their counting argument. Our new ingredient is that the trained neurons, although they depend on the data and on each other, still have a joint density whenever the reference does (\cref{thm:wd}), so they can play the role of the random query points.

The uniqueness of finite sums $\sum_i\alpha_i\sigma(\vw^\top \vx_i+b)$ is classical for $\tanh$ \citep{sussmann1992uniqueness,fefferman1994reconstructing} and for general non-polynomial activations \citep{pinkus2015ridge}.

\paragraph{Other attacks.}
Gradient-inversion attacks in federated learning observe gradients rather than final weights \citep{zhu2019deep,geiping2020inverting}. \citet{wang2023reconstructing} prove that a single gradient at random parameters determines the training set and recover it by tensor decomposition. One explicit gradient step from $\vtheta_0$ gives the corresponding exact gradient equation. Extraction attacks on language and diffusion models query the model's outputs \citep{carlini2021extracting,carlini2023extracting}.

\paragraph{Rank and span structure.}
A layer's gradient for a batch is a sum of one rank-one term per example, a backward signal times the layer's input. Federated-learning attacks use this structure for a single gradient: recursively and in closed form \citep{zhu2021rgap}, by separating the inputs of a linear layer with independent component analysis \citep{kariyappa2023cocktail}, or by tensor decomposition for two-layer networks \citep{wang2023reconstructing}. Several local steps can be handled by simulating them \citep{dimitrov2022data}.

\citet{tansley2026efficient} read the span of the training inputs from the change in the first layer, and then reconstruct from the last layer inside that span, with finite-width guarantees for random features. A first layer's input never changes, so under the update rules of \cref{prop:twolayer} its change lies in the input span. \Cref{prop:rank}(ii) shows that at an anchored stationary point it spans exactly that space.

\Cref{sec:depth} applies the same structure one layer up, at a stationary point of anchored training, and \cref{app:cifar-deep} discusses the corresponding trajectory-span inclusion without weight decay.

\paragraph{Wide networks.}
The NTK regime was introduced by \citet{jacot2018neural}, with convergence and linearisation results by \citet{du2019gradient} and \citet{lee2019wide}. \citet{chizat2019lazy} showed that lazy training arises from scaling rather than width as such. The mean-field description of two-layer networks is due to \citet{mei2018mean}, \citet{chizat2018global}, \citet{rotskoff2018neural} and \citet{sirignano2020mean}. \citet{nguyen2020rigorous} give a mean-field limit for multilayer networks, and \citet{yang2021tensor,yang2021tensorV} extended the feature-learning scaling to deep networks and to hyperparameter transfer.

Collapse of neurons onto a few directions has been documented at small initialisation \citep{luo2021phase}. Weight-decayed infinite-width two-layer networks have sparse minimisers through their convex formulation \citep{bach2017breaking}.

\citet{whittle2026canonical} study the regulariser implied by gradient-flow training of feature-learning networks. They state that, as the strength of an anchored ridge penalty tends to zero, its minimisers converge to a point other than the limit of gradient flow \citep[Thm.~3.1]{whittle2026canonical}. The proof uses that the weight change at convergence has, generically, a component outside the span of the final gradients. The relative size of this component is the residual of the stationarity attack at the true data. Our \cref{thm:short} proves that the corresponding residual at time $t$ is positive at short times.

\paragraph{Mean-field dynamics and implicit steps.}
Mean-field training of two-layer networks is a gradient flow of the neuron distribution in the Wasserstein geometry \citep{mei2018mean,chizat2018global}. Its implicit time discretisation is the scheme of \citet{jordan1998variational}; see \citet{ambrosio2008gradient} for the general theory and \citet{lascu2024linear} for convergence of proximal schemes of this kind. \Cref{thm:wd-inf} observes that weight decay relative to a reference is exactly one such step, started at the reference.

\citet{acciaio2026implicit} describe early stopping in the mean-field limit as selecting a trajectory with a transport-like cost, and \citet{xodarev2026feature} studies when the neuron distribution of a $\mu$P network is determined by the function it computes. Neither addresses the training data.

\paragraph{Regularisation relative to a reference point.}
Penalising the distance to a pretrained model is standard in transfer learning \citep{li2018explicit}, where preserving pretrained features is important for out-of-distribution generalisation \citep{kumar2022finetuning}, and in continual learning, in a weighted form \citep{kirkpatrick2017overcoming}. Penalising the distance to the initialisation improves robustness to label noise \citep{hu2020simple}. Anchored ensembles regularise each member towards its own random anchor \citep{pearce2020uncertainty}.
\section{Results from the literature}
\label{app:literature}

The proofs in the following appendices use the results below, and we state each in the form in which we use it. We use Wedin's theorem to bound the error of a subspace estimated from a perturbed matrix (in the remark after \cref{thm:accept}), the Birkhoff--von Neumann theorem in the finite-width remark for \cref{thm:wd-inf}, and Brenier's theorem in the proof of \cref{thm:wd-inf}.

\begin{theorem}[Wedin's $\sin\Theta$ theorem, \citealp{wedin1972perturbation}]\label{thm:wedin}
Let $\mA$ and $\tilde\mA=\mA+\mE$ be real matrices of the same size, let $1\le q\le\min\{\text{number of rows},\text{number of columns}\}$, with missing tail singular values taken to be zero, and let $S$ and $\tilde S$ be the spans of their top-$q$ right singular vectors. Suppose there are $\alpha\ge0$ and $\delta>0$ with $s_q(\tilde\mA)\ge\alpha+\delta$ and $s_{q+1}(\mA)\le\alpha$. Then the largest principal angle $\Theta_{\max}$ between $S$ and $\tilde S$ satisfies
\begin{equation*}
\sin\Theta_{\max}\le\frac{\|\mE\|_2}{\delta}.
\end{equation*}
\end{theorem}
\begin{proof}
Let $\mU_1,\mV_1$ be top-$q$ singular-vector bases for $\mA$, with full orthogonal complements $\mU_2,\mV_2$, and let $\tilde\mU_1,\tilde\mV_1,\tilde\mSigma_1$ be the corresponding top blocks for $\tilde\mA$. Set $\mSigma_2\coloneqq\mU_2^\top\mA\mV_2$, $\mM\coloneqq\mU_2^\top\tilde\mU_1$, $\mN\coloneqq\mV_2^\top\tilde\mV_1$, and $\beta\coloneqq s_q(\tilde\mA)$. The singular-vector equations give
\begin{equation*}
\mM\tilde\mSigma_1=\mSigma_2\mN+\mU_2^\top\mE\tilde\mV_1,\qquad
\mN\tilde\mSigma_1=\mSigma_2^\top\mM+\mV_2^\top\mE^\top\tilde\mU_1.
\end{equation*}
Since $\|\mSigma_2\|_2\le\alpha$ and $\beta\ge\alpha+\delta$,
\begin{equation*}
\beta\|\mM\|_2\le\alpha\|\mN\|_2+\|\mE\|_2,\qquad
\beta\|\mN\|_2\le\alpha\|\mM\|_2+\|\mE\|_2.
\end{equation*}
Thus $\max\{\|\mM\|_2,\|\mN\|_2\}\le\|\mE\|_2/(\beta-\alpha)\le\|\mE\|_2/\delta$. The norm $\|\mN\|_2$ is the sine of the largest right principal angle. This proves the stated form directly, including rectangular matrices.
\end{proof}
Since $S$ and $\tilde S$ have the same dimension, $\sin\Theta_{\max}=\|\mPi_S-\mPi_{\tilde S}\|_2$. We use the theorem when $\mA$ has rank $q$ and $\|\mE\|_2<s_q(\mA)$. Then $s_{q+1}(\mA)=0$, and Weyl's inequality gives $s_q(\tilde\mA)\ge s_q(\mA)-\|\mE\|_2$, so we may take $\alpha=0$ and $\delta=s_q(\mA)-\|\mE\|_2$.

\begin{theorem}[Birkhoff--von Neumann, \citealp{birkhoff1946tres}]\label{thm:birkhoff}
Every doubly stochastic $m\times m$ matrix is a convex combination of permutation matrices. Consequently, for any cost, an optimal plan between two uniform $m$-point laws can be taken to be a permutation.
\end{theorem}

\begin{theorem}[Brenier's theorem, \citealp{brenier1991polar}; see \citealp{villani2003topics}, Thm.~2.12(ii)]\label{thm:brenier}
Let $\nu_0$ and $\nu_1$ be probability measures on $\R^N$ with finite second moments, and let $\nu_0$ have a density. For the quadratic cost there is a unique optimal coupling of $\nu_0$ and $\nu_1$. It is supported on the graph of $\nabla\psi$ for a convex function $\psi$, and $\nabla\psi$, which is unique $\nu_0$-almost everywhere, is the optimal transport map from $\nu_0$ to $\nu_1$.
\end{theorem}

\section{Proofs for two-layer networks}
\label{app:proofs2}

In this appendix, we prove the results of \cref{sec:twolayer}, together with further results on two-layer networks. We first collect notation and the facts that we use (\cref{app:tools}), and then give the proofs.

\subsection{Notation, assumptions and tools}
\label{app:tools}

Throughout Appendices C--E, $\sigma$ and $\ell$ satisfy \cref{as:sigma}. Recall $\beta_i=-\ell'(f_\vtheta(\vx_i),y_i)/\lambda$, $s_m=Pc_m$ and $\alpha_i=s_m\beta_i$. A set of points with coefficients is identified with the signed measure $\mu=\sum_i\alpha_i\delta_{\vx_i}$. Throughout, we work with the \emph{canonical} measure, in which equal points are merged and zero coefficients dropped. As in \eqref{eq:gamma},
\begin{equation*}
g_\mu(\vw,b)=\sum_i\alpha_i\sigma(\vw^\top \vx_i+b),\qquad \Gamma_\mu(\vu)\coloneqq\nabla G_\mu(\vu)=\sum_i\alpha_i\nabla_\vu\phi(\vu;\vx_i)=\big(g_\mu(\vw,b),\,a\nabla g_\mu(\vw,b)\big).
\end{equation*}
When $\mu$ is built from a vector $\vr$ of coefficients we write $\Gamma_\vr$ and $g_\vr$. We write $\vv=(\vw,b)\in\R^{d+1}$ and $\xh=(\vx,1)$, so that $\vw^\top \vx+b=\langle \vv,\xh\rangle$. The matrix $\mF(\vtheta;Z)$, with $N_\vtheta\coloneqq m(d+2)$ rows, has as columns the stacked per-neuron gradients $\big(\nabla_\vu\phi(\vu_j;\vz)\big)_j$ for $\vz\in Z$; $\mP_\vtheta$ is the orthogonal projector onto the range of $\mF(\vtheta;\mX)$, and $\mF_t=\mF(\vtheta(t);\mX)$ along a trajectory.

\paragraph{Assumption details.}
Tanh, the logistic sigmoid and softplus are definable in $\R_{\exp}$ \citep{wilkie1996model,vandendries1998tame}. In the infinite-width results, where $\sigma$ is bounded, $h_\mu$ is coercive:
\begin{equation*}
h_\mu(\vu)\ge\tfrac12\|\vu\|^2-|a|\,\|\mu\|_{\rm TV}\|\sigma\|_\infty.
\end{equation*}

Almost-sure statements are conditional on the fixed training data and concern the joint law of the full parameter vector. The measurable selection in \cref{as:stationary} makes the trained weights a random variable even when there are several stationary points. A density of each neuron's marginal is not enough: copying one random neuron into every slot gives marginals with densities but only one distinct neuron.

We use four facts about definable sets \citep[Chs.~3--4]{vandendries1998tame}:
\begin{itemize}
\item[(O1)] For a definable family $E\subseteq\R^N\times\R^M$ with fibres $E_p$, $\dim E\le\dim\pi_2(E)+\max_p\dim E_p$.
\item[(O2)] Projections do not increase dimension.
\item[(O3)] A definable subset of $\R^N$ of dimension less than $N$ has Lebesgue measure zero.
\item[(O4)] The zero set of an analytic definable function on $\R^N$ that is not identically zero has dimension at most $N-1$.
\end{itemize}
We also use that locally Lipschitz maps send Lebesgue-null sets to null sets, that the zero set of an analytic function that is not identically zero is null \citep{mityagin2020zero}, and that a convex function is differentiable almost everywhere.

\paragraph{Averages of polynomial fields.}
The width limit of \cref{prop:kappainf} concerns averages over i.i.d.\ neurons $\vu_1,\vu_2,\dots$ of functions $H(\vu;\vr)=\sum_{l=1}^Nh_l(\vu)\pi_l(\vr)$, where $\pi_1,\dots,\pi_N$ are monomials in a vector $\vr\in\R^n$. For a bounded set $\mathcal R\subset\R^n$,
\begin{equation*}
\sup_{\vr\in\mathcal R}\Big|\frac1m\sum_{j=1}^mH(\vu_j;\vr)-\E H(\vu;\vr)\Big|\le\sum_{l=1}^N\sup_{\vr\in\mathcal R}|\pi_l(\vr)|\,\Big|\frac1m\sum_{j=1}^mh_l(\vu_j)-\E h_l(\vu)\Big|.
\end{equation*}
If every $h_l$ is integrable, the right-hand side tends to zero almost surely by the strong law of large numbers. If every $h_l$ is square-integrable, it is $O_P(m^{-1/2})$ by Chebyshev's inequality. Under \cref{as:symmetric}, every coefficient function that appears below is a polynomial in $(a,\vw,b)$ times a product of $\sigma,\sigma',\sigma''$ evaluated at points $\vw^\top\vx_i+b$, and so has finite moments of all orders.

\paragraph{Gradient and residual identities.}
The gradient of \eqref{eq:objective} with respect to the stacked neurons is $\nabla\Ls=c_m\mF\vell'+\frac\lambda P\Delta\vtheta$, where $\vell'$ is the vector of loss derivatives. Projecting with $\mI-\mP_\vtheta$ gives
\begin{equation*}
\|(\mI-\mP_\vtheta)\Delta\vtheta\|\le\tfrac P\lambda\|\nabla\Ls\|.
\end{equation*}
For $\Delta\vtheta\ne0$, we call
\begin{equation*}
\rho\coloneqq\frac{\|\frac P\lambda\nabla\Ls\|}{\|\Delta\vtheta\|}\qquad\text{and}\qquad\varepsilon\coloneqq\frac{\|(\mI-\mP_\vtheta)\Delta\vtheta\|^2}{\|\Delta\vtheta\|^2}
\end{equation*}
the relative stationarity residual and the projected residual, respectively. The projected residual is the normalised attack objective minimised over $\hat\vbeta$ at the true inputs. If the stacked equation holds exactly, the attack objective for a candidate $\hat\mu$ equals
\begin{equation*}
c_m^{-2}\sum_{a,b}\gamma_a\gamma_bK_\vtheta(\vz_a,\vz_b),\qquad K_\vtheta(\vx,\vz)\coloneqq\langle\nabla_\vtheta f_\vtheta(\vx),\nabla_\vtheta f_\vtheta(\vz)\rangle,
\end{equation*}
where $K_\vtheta$ is the tangent kernel at the trained weights and $\mu-\hat\mu=\sum_a\gamma_a\delta_{\vz_a}$ \citep{wynne2025reconstructing}.

\subsection{\texorpdfstring{Proof of \cref{thm:short}}{Proof of the short-time residual theorem}}
\label{app:proof-short}

Under gradient flow on the squared loss, the weights satisfy
\begin{equation*}
\dot\vtheta=s_m\mF(\vtheta)\vr(t),
\end{equation*}
where $\vr(t)\coloneqq\vy-f_{\vtheta(t)}(\mX)$ is the vector of training errors. Write $\Gamma_0\coloneqq\mF_0\vr^0$, and let $\mQ$ be the second-order field
\begin{equation*}
\mQ=\big(D\Gamma_{\vr^0}(\vu_j^0)\,\Gamma_{\vr^0}(\vu^0_j)\big)_{j\le m}.
\end{equation*}
\paragraph{Generic regularity at initialisation.}
The matrix $\mF(\vtheta)$ is analytic. Let $r_*$ be its maximum rank over parameter space. If $r_*>0$, choose an $r_*\times r_*$ minor that is non-zero somewhere. Its determinant is a non-zero analytic function, so the initial weights avoid its zero set almost surely. Near such an initialisation the rank is constantly $r_*$. If $\mC(\vtheta)$ consists of the $r_*$ columns involved in that minor, then
\begin{equation*}
\mP_\vtheta=\mC(\vtheta)\big(\mC(\vtheta)^\top\mC(\vtheta)\big)^{-1}\mC(\vtheta)^\top
\end{equation*}
is analytic on this neighbourhood. If $r_*=0$, the projector is constant. Thus $\mP_t=\mP_0+O(t)$ almost surely, without requiring full column rank of $\mF_0$ or an additional width restriction.

The unregularised squared loss is a non-constant analytic function: fixing one neuron's input weights with a non-zero feature vector and varying its output weight gives a non-constant quadratic. At least one partial derivative of the loss is therefore a non-zero analytic function. The stationary set is null, and $\Gamma_0\neq0$ almost surely.

This step is needed because the expansion below fails when $\Gamma_0=0$. In particular, if the network fits the data at initialisation, then $\vr^0=0$, the flow stays at $\vtheta_0$, and both $\varepsilon_m(t)$ and $\kappa_m$ are undefined. This event is null, so the theorem does not need to assume it away.

The constant of \cref{thm:short} is
\begin{equation}\label{eq:short-kappa}
\kappa_m\coloneqq\frac{\big\|(\mI-\mP_{\vtheta_0})\tfrac12\mQ\big\|^2}{\|\Gamma_0\|^2}.
\end{equation}

\paragraph{Expansion.}
The vector field is analytic, so $\vtheta(t)$ is analytic in $t$. Let $\mD(t)\coloneqq\Delta\vtheta(t)=\vtheta(t)-\vtheta_0$, write $\mP_t\coloneqq\mP_{\vtheta(t)}$, and let $\mE\coloneqq s_m\,D\mF(\vtheta_0)[\Gamma_0]$. Since $\dot\vtheta(0)=s_m\Gamma_0$, the gradients change to first order as
\begin{equation}\label{eq:short-Ft}
\mF_t=\mF_0+t\mE+O(t^2).
\end{equation}
Differentiating the product $\mF_t\vr(t)$ at $t=0$ gives
\begin{equation*}
\tfrac{d}{dt}(\mF_t\vr(t))\big|_0=\mE \vr^0+\mF_0\dot \vr^0.
\end{equation*}
Block $j$ of $D\mF(\vtheta_0)[\Gamma_0]\vr^0$ is the derivative of $\Gamma_{\vr^0}$ at $\vu_j^0$ in the direction $\Gamma_{\vr^0}(\vu_j^0)$, so
\begin{equation}\label{eq:short-EQ}
\mE \vr^0=s_m\mQ.
\end{equation}
Integrating $\dot\vtheta=s_m\mF_t\vr(t)$ to second order in $t$ therefore gives
\begin{equation}\label{eq:short-D}
\mD(t)=s_mt\Gamma_0+\tfrac{t^2}2\big(s_m^2\mQ+s_m\mF_0\dot \vr^0\big)+O(t^3).
\end{equation}
We compare this with the combination $\mF_t(s_mt\vr^0)$ of the gradients at time $t$. By \eqref{eq:short-Ft} and \eqref{eq:short-EQ},
\begin{equation}\label{eq:short-Fr}
\mF_t(s_mt\vr^0)=s_mt\Gamma_0+s_m^2t^2\mQ+O(t^3).
\end{equation}
Subtracting \eqref{eq:short-Fr} from \eqref{eq:short-D} cancels the first-order term and leaves
\begin{equation*}
\mD-\mF_t(s_mt\vr^0)=t^2\big(-\tfrac{s_m^2}{2}\mQ+\tfrac{s_m}2\mF_0\dot \vr^0\big)+O(t^3).
\end{equation*}
Now apply $\mI-\mP_t$, which annihilates $\mF_t$. Since $\mF_0=\mF_t+O(t)$, we have $(\mI-\mP_t)\mF_0=O(t)$, so the term in $\mF_0\dot\vr^0$ contributes only at order $t^3$. Since $\mP_t=\mP_0+O(t)$ by the generic local constant-rank argument above,
\begin{equation}\label{eq:short-proj}
(\mI-\mP_t)\mD=-\tfrac{s_m^2t^2}{2}(\mI-\mP_0)\mQ+O(t^3).
\end{equation}
The first-order term of $\mD$ gives the denominator
\begin{equation*}
\|\mD\|^2=s_m^2t^2\|\Gamma_0\|^2(1+O(t)).
\end{equation*}
Dividing the squared norm of \eqref{eq:short-proj} by this, and using the definition \eqref{eq:short-kappa} of $\kappa_m$, gives the expansion
\begin{equation}\label{eq:short-eps}
\varepsilon_m(t)=\frac{\|(\mI-\mP_t)\mD\|^2}{\|\mD\|^2}=\kappa_m\,s_m^2\,t^2+O(t^3).
\end{equation}
The remainder is uniform on a neighbourhood of $t=0$ that may depend on $m$, so this is a short-time statement at each fixed width.

\paragraph{$\kappa_m>0$ almost surely.}
We have $\kappa_m=0$ if and only if $\tfrac12\mQ=\mF_0\vgamma$ for some $\vgamma\in\R^n$. We compare output-weight coordinates. Let $g\coloneqq g_{\vr^0}$. Since $\Gamma_{\vr^0}=(g,a\nabla g)$, the output-weight coordinate of the second-order field is
\begin{equation*}
(D\Gamma\,\Gamma)^a=\langle\nabla g,a\nabla g\rangle=a\|\nabla g\|^2.
\end{equation*}
The output-weight coordinate of $\mF_0\vgamma$ is $g_\vgamma(\vv)$, which does not depend on $a$. So $\kappa_m=0$ forces
\begin{equation*}
\tfrac12a_j^0\|\nabla g(\vv_j^0)\|^2=g_\vgamma(\vv^0_j)\qquad\text{for all }j.
\end{equation*}
It remains to show that this has probability zero. Fix $(\vr,\vgamma)$ with $\vr\neq0$ and let
\begin{equation*}
S=\big\{(a,\vv):\tfrac12a\|\nabla g_\vr(\vv)\|^2=g_\vgamma(\vv)\big\}.
\end{equation*}
We bound the dimension of $S$ on two pieces.
\begin{itemize}
\item Where $\nabla g_\vr(\vv)\neq0$, the coordinate $a$ is determined by $\vv$, so this piece has dimension at most $d+1$.
\item The set $\{\nabla g_\vr=0\}$ has dimension at most $d$: its last coordinate $\sum_ir_i\sigma'(\langle \vv,\xh_i\rangle)$ is analytic and not identically zero by \cref{lem:ridge} applied to $\sigma'$, so (O4) applies. With $a$ free, this piece also has dimension at most $d+1$.
\end{itemize}
Hence $\dim S\le d+1$. The bad initialisations lie in the projection onto $\vtheta_0$ of
\begin{equation*}
\big\{(\vtheta_0,\vr,\vgamma):(a^0_j,\vv^0_j)\in S\ \forall j\big\}.
\end{equation*}
Each of the $m$ neurons contributes at most $d+1$ dimensions and $(\vr,\vgamma)$ contributes $2n$, so by (O1)--(O2) this projection has dimension at most
\begin{equation*}
2n+m(d+1)<m(d+2)\qquad\text{when }m>2n.
\end{equation*}
By (O3) it is null. The event $\vr^0=0$ is contained in the null event $\Gamma_0=0$ excluded above. \qed

For the positive width limit, we use the following symmetric initialisation, which includes the Gaussian default.

\begin{assumption}\label{as:symmetric}
The initial neurons are i.i.d.\ with a law $\rho_0$ that is invariant under $(a,\vw,b)\mapsto(-a,\vw,b)$ and satisfies $\E_{\rho_0}\|\vu\|^p<\infty$ for every $p\ge1$. There is $C<\infty$ such that $|\sigma^{(k)}(z)|\le C(1+|z|)^C$ for $k=0,1,2$ and all $z\in\R$.
\end{assumption}

The Gaussian initialisation of our experiments satisfies \cref{as:symmetric}, as do uniform and truncated Gaussian laws symmetric in $a$, and tanh, the sigmoid and softplus satisfy the growth condition. Symmetry gives zero mean initial outputs and the orthogonality of odd and even fields in \cref{lem:parity}. The moment and growth conditions make the averages over neurons below integrable (see the averaging argument in \cref{app:tools}). We now prove the positive width limit under feature learning, using the following symmetry lemma.

\begin{lemma}\label{lem:parity}
Let $\mR(a,\vw,b)\coloneqq(-a,\vw,b)$ and let $\nu$ be a law of neurons with $\mR\pf\nu=\nu$. For every signed measure $\mu$, $\Gamma_\mu(\mR \vu)=-\mR\,\Gamma_\mu(\vu)$. Hence the fields $\nabla_\vu\phi(\cdot;\vx_i)$ and $\nabla_\vu\partial_\vx\phi(\cdot;\vx_i)\ve$ are ``odd'', every second-order field $\mQ=D\Gamma_\mu\,\Gamma_{\mu'}$ is ``even'' ($\mQ(\mR \vu)=\mR \mQ(\vu)$), and square-integrable odd and even fields are orthogonal in $L^2(\nu)$.
\end{lemma}
\begin{proof}
\emph{Odd fields.} The function $G_\mu(\vu)=a\,g_\mu(\vw,b)$ is odd in $a$, that is $G_\mu(\mR\vu)=-G_\mu(\vu)$. Differentiating in $\vu$, and using that $\mR$ is symmetric,
\begin{equation*}
\mR\nabla G_\mu(\mR \vu)=-\nabla G_\mu(\vu).
\end{equation*}
Since $\mR^2=\mI$ and $\Gamma_\mu=\nabla G_\mu$, this is
\begin{equation}\label{eq:parity-odd}
\Gamma_\mu(\mR \vu)=-\mR\,\Gamma_\mu(\vu).
\end{equation}
Taking $\mu=\delta_{\vx_i}$ shows that $\nabla_\vu\phi(\cdot;\vx_i)$ is odd, and differentiating in $\vx_i$ along $\ve$ shows the same for $\nabla_\vu\partial_\vx\phi(\cdot;\vx_i)\ve$.

\emph{Even fields.} Differentiating \eqref{eq:parity-odd} in $\vu$ gives
\begin{equation*}
D\Gamma_\mu(\mR \vu)=-\mR\,D\Gamma_\mu(\vu)\,\mR.
\end{equation*}
Combining this with \eqref{eq:parity-odd} for $\mu'$, for $\mQ\coloneqq D\Gamma_\mu\,\Gamma_{\mu'}$ we obtain
\begin{equation*}
\mQ(\mR \vu)=\big(-\mR\,D\Gamma_\mu(\vu)\,\mR\big)\big(-\mR\,\Gamma_{\mu'}(\vu)\big)=\mR \mQ(\vu).
\end{equation*}

\emph{Orthogonality.} Let $\mT$ be odd and $\mQ$ even, both square-integrable. Since $\nu$ is invariant under $\mR$ and $\mR$ is orthogonal,
\begin{equation*}
\int \mT\cdot \mQ\,d\nu=\int(-\mR \mT)\cdot(\mR \mQ)\,d\nu=-\int \mT\cdot \mQ\,d\nu,
\end{equation*}
so the integral vanishes.
\end{proof}

\begin{proposition}\label{prop:kappainf}
In the unregularised squared-loss setting of \cref{thm:short}, with distinct fixed inputs, use feature-learning scaling and let \cref{as:symmetric} hold with a law that has a density. Suppose $\vy\neq0$, and couple widths by one infinite i.i.d.\ sequence of initial neurons. Let $\mR(a,\vv)\coloneqq(-a,\vv)$. Write $\mB(\vu)\coloneqq[\nabla_\vu\phi(\vu;\vx_i)]_{i\le n}$, $\Gamma_\vy=\mB \vy$ and $\mQ_\vy=D\Gamma_\vy\Gamma_\vy$. Then, almost surely,
\begin{equation*}
\kappa_m\longrightarrow\kappa_\infty=\frac{\E\|\mQ_\vy(\vu)\|^2}{4\,\E\|\Gamma_\vy(\vu)\|^2}>0 .
\end{equation*}
\end{proposition}
\begin{proof}
\emph{The initial residuals.} Symmetry gives $\E\phi(\vu;\vx_i)=0$, so $f_{\vtheta_0}(\mX)\to0$ and
\begin{equation*}
\vr^0\to \vy\qquad\text{almost surely.}
\end{equation*}
The entries of $\mB^\top\mB$, $\mB^\top\mQ_\vr$, $\|\Gamma_\vr\|^2$ and $\|\mQ_\vr\|^2$ are polynomials in $\vr$, so by the averaging argument of \cref{app:tools} their averages over neurons converge almost surely, uniformly for $\vr$ in a bounded neighbourhood of $\vy$.

\emph{The projection term vanishes.} The population Gram matrix $\E[\mB^\top \mB]$ is positive definite: a null vector would make $g_\vgamma$ vanish on a set of positive measure, contradicting \cref{lem:ridge}. Hence
\begin{equation*}
\mF_0^\top \mF_0/m\to\E[\mB^\top \mB]\succ0.
\end{equation*}
By \cref{lem:parity}, $\mB$ is odd and $\mQ_\vy$ is even, so $\E[\mB^\top \mQ_\vy]=0$. Hence
\begin{equation*}
\mF_0^\top \mQ_{\vr^0}/m\to0.
\end{equation*}
Writing the projector in terms of $\mF_0$ and combining these two limits gives
\begin{equation}\label{eq:kappainf-proj}
\frac{\|\mP_{\vtheta_0}\mQ_{\vr^0}\|^2}{m}=\Big(\frac{\mF_0^\top\mQ_{\vr^0}}{m}\Big)^{\!\top}\Big(\frac{\mF_0^\top\mF_0}{m}\Big)^{-1}\frac{\mF_0^\top\mQ_{\vr^0}}{m}\to0.
\end{equation}

\emph{The limit.} The uniform law of large numbers also gives
\begin{equation*}
\|\mQ_{\vr^0}\|^2/m\to\E\|\mQ_\vy\|^2,
\end{equation*}
and
\begin{equation*}
\|\Gamma_0\|^2/m\to\E\|\Gamma_\vy\|^2>0,
\end{equation*}
where positivity holds because $\E\|\Gamma_\vy\|^2=\vy^\top\E[\mB^\top\mB]\vy$ and $\vy\neq0$. Substituting these two limits and \eqref{eq:kappainf-proj} into \eqref{eq:short-kappa},
\begin{equation*}
\kappa_m=\frac{\|\mQ_{\vr^0}\|^2/m-\|\mP_{\vtheta_0}\mQ_{\vr^0}\|^2/m}{4\,\|\Gamma_0\|^2/m}\longrightarrow\frac{\E\|\mQ_\vy\|^2}{4\,\E\|\Gamma_\vy\|^2}.
\end{equation*}
The limit is positive because the output-weight coordinate of $\mQ_\vy$ is $a\|\nabla g_\vy(\vv)\|^2$, which vanishes only on a null set (by \cref{lem:ridge} for $\sigma'$).
\end{proof}

The assumption $\vy\neq0$ is needed: when $\vy=0$, $\vr^0=O_P(m^{-1/2})$ and $\kappa_m=O_P(m^{-1})$. The proposition gives a positive width limit for the short-time coefficient. The remainder in \eqref{eq:short-eps} is controlled only at each fixed width, however, so the proposition does not give a width-uniform time interval.

\subsection{\texorpdfstring{Proof of \cref{thm:wd,thm:wd-inf}}{Proof of the weight-decay theorems}}
\label{app:proof-wd}

\paragraph{The map from trained weights to the reference.}
Write $\mu(\vtheta)\coloneqq\sum_i\alpha_i(\vtheta)\delta_{\vx_i}$ with $\alpha_i(\vtheta)\coloneqq-s_m\ell'(f_\vtheta(\vx_i),y_i)/\lambda$, and
\begin{equation*}
\Psi(\vtheta)=\big(\nabla h_{\mu(\vtheta)}(\vu_j)\big)_{j\le m}=\big(\vu_j-\Gamma_{\mu(\vtheta)}(\vu_j)\big)_{j\le m}.
\end{equation*}
By \eqref{eq:stat}, $\vtheta$ is stationary for the reference $\bar\vtheta$ if and only if $\Psi(\vtheta)=\bar\vtheta$. Since $\sigma$ and $\ell(\cdot,y)$ are analytic, $\Psi$ is analytic on all of $\R^{N_\vtheta}$.

To prove \cref{thm:wd}, we first show that the Jacobian of $\Psi$ is not identically singular.

\begin{lemma}\label{lem:jacpsi}
$\det D\Psi\not\equiv0$ on $\R^{N_\vtheta}$. Likewise, for every finitely supported $\mu$, $\det\nabla^2h_\mu\not\equiv0$ on $\R^{d+2}$.
\end{lemma}
\begin{proof}
\emph{Structure of $D\Psi$.} Separating the dependence on the neuron positions from the dependence of the coefficients on $\vtheta$,
\begin{equation*}
D\Psi(\vtheta)=\mI-\mB(\vtheta)+\mC(\vtheta),
\end{equation*}
where $\mB\coloneqq\mathrm{blockdiag}_j\big(\nabla^2G_{\mu(\vtheta)}(\vu_j)\big)$ holds the coefficients fixed and $\mC$ comes from their dependence on $\vtheta$. With $\mF_i=(\nabla_\vu\phi(\vu_j;\vx_i))_j$ and $\nabla_\vtheta f_\vtheta(\vx_i)=c_m\mF_i$, we have
\begin{equation*}
\nabla_\vtheta\alpha_i=-\frac{s_mc_m}{\lambda}\,\ell''_i\mF_i,
\end{equation*}
with $\ell''_i\ge0$ by convexity. The coefficients enter $\Psi$ through $-\sum_i\alpha_i\mF_i$, so
\begin{equation*}
\mC=\frac{s_mc_m}{\lambda}\sum_i\ell''_i\,\mF_i\mF_i^\top\succeq0 .
\end{equation*}

\emph{A point where $D\Psi$ is invertible.} Set every $a_j=0$ and every $\vv_j=(0,T)$, with $T\to+\infty$ or $-\infty$ according to the direction in which $\sigma'$ vanishes. Then $f_\vtheta\equiv0$, so the coefficients do not depend on $T$. Since $G_\mu(\vu)=a\,g_\mu(\vv)$,
\begin{equation*}
\nabla^2G_\mu(\vu)=\begin{pmatrix}0&\nabla g_\mu(\vv)^\top\\ \nabla g_\mu(\vv)&a\,\nabla^2g_\mu(\vv)\end{pmatrix}.
\end{equation*}
At $a=0$ this matrix has eigenvalues $\pm\|\nabla g_\mu(\vv)\|$ and $0$. At $\vv=(0,T)$,
\begin{equation*}
\nabla g_\mu(\vv)=\sigma'(T)\sum_i\alpha_i\xh_i\to0.
\end{equation*}
So $\|\mB\|_2<1$ for large $|T|$, and since $\mC\succeq0$,
\begin{equation*}
D\Psi=(\mI-\mB)+\mC\succ0.
\end{equation*}

\emph{The Hessian of $h_\mu$.} With $\mu$ fixed, the same computation gives
\begin{equation*}
\nabla^2h_\mu(\vu)=\mI-\nabla^2G_\mu(\vu)\succ0\qquad\text{at }\vu=(0,0,T).
\end{equation*}
\end{proof}

\paragraph{\texorpdfstring{Proof of \cref{thm:wd}.}{Proof of the finite-width theorem.}}
\emph{If the reference has a density, so does $\vtheta$.} The map $\Psi$ is locally Lipschitz, so it maps null sets into null sets. Let $N$ be a null set. Then $\Psi(N)$ lies in a null Borel set $N'$. If $\vtheta\in N$, stationarity gives $\bar\vtheta=\Psi(\vtheta)\in N'$. Hence
\begin{equation*}
\prob(\vtheta\in N)\le\prob(\bar\vtheta\in N')=0.
\end{equation*}
This direction needs only that $\ell'$ is locally Lipschitz.

\emph{If $\vtheta$ has a density, so does the reference.} By \cref{lem:jacpsi}, $Z=\{\det D\Psi=0\}$ is null. Around each point outside $Z$, $\Psi$ is a diffeomorphism onto an open set, and countably many such neighbourhoods $U_k$ cover $\R^{N_\vtheta}\setminus Z$. For a null set $N$,
\begin{equation*}
\Psi^{-1}(N)\subseteq Z\cup\bigcup_k(\Psi|_{U_k})^{-1}(N).
\end{equation*}
Each local inverse is locally Lipschitz, so $\Psi^{-1}(N)$ is null. Therefore
\begin{equation*}
\prob(\bar\vtheta\in N)=\prob(\vtheta\in\Psi^{-1}(N))=0.
\end{equation*}

\emph{Standard weight decay.} Every stationary point satisfies $\Psi(\vtheta)=0$, and $\Psi^{-1}(\{0\})$ is null by the same covering. \qed

A checkpoint stored in finite precision has a discrete law, which we treat as an approximation to a continuous one, so our single-precision experiments test the stability of the conclusions rather than the density hypothesis itself.

\phantomsection\label{app:statement-wd-inf}
\begin{wdinfstatement}
In the feature-learning mean-field problem, minimise $J(\rho)$ of \eqref{eq:wd-J} ($\lambda>0$) over probability laws with finite second moment. Let \cref{as:sigma} hold, let $\sigma$ be bounded, and let $\rref$ have finite second moment. Then:
\begin{enumerate}[label=(\roman*)]
\item a minimiser $\rho^*$ exists;
\item at any minimiser, every optimal coupling of $\rref$ and $\rho^*$ is concentrated on pairs $(\bar\vu,\vu)$ such that $\vu$ minimises the function $\vu'\mapsto\frac12\|\vu'-\bar \vu\|^2-G_{\mu^*}(\vu')$ on $\R^{d+2}$, and in particular $\nabla h_{\mu^*}(\vu)=\bar \vu$;
\item $\rho^*$ has a density if and only if $\rref$ does;
\item if $\rref$ has a density, then $\rho^*=(\nabla h^\star_{\mu^*})\pf\rref$, and $\nabla h^\star_{\mu^*}$, the gradient of the convex conjugate, is the optimal transport map;
\item if $\rref=\delta_0$, then $\rho^*$ is supported on the global minimisers of $h_{\mu^*}$, a set of zero volume.
\end{enumerate}
\end{wdinfstatement}

\paragraph{\texorpdfstring{Proof of \cref{thm:wd-inf}: the coupling formulation and existence.}{Proof of the infinite-width theorem: the coupling formulation and existence.}}
At infinite width each neuron is paired with its reference neuron, and the state is a law $\pi$ of pairs $(\bar \vu,\vu)$ with first marginal $\rref$. Let $F$ be the training loss as a function of the neuron law,
\begin{equation*}
F(\rho)\coloneqq\sum_i\ell\Big(\int\phi(\vu;\vx_i)\,\rho(d\vu),\ y_i\Big).
\end{equation*}
The objective becomes
\begin{equation*}
\gE(\pi)\coloneqq F(\pi_2)+\tfrac\lambda2\int\|\vu-\bar \vu\|^2\,d\pi.
\end{equation*}
For fixed second marginal $\rho$, the smallest penalty over pairings is $\frac\lambda2W_2^2(\rho,\rref)$. So $\pi^*$ minimises $\gE$ if and only if $\pi^*$ is an optimal coupling and $\rho^*=\pi^*_2$ minimises
\begin{equation}\label{eq:wd-J}
J(\rho)\coloneqq F(\rho)+\tfrac\lambda2W_2^2(\rho,\rref).
\end{equation}
For $\rref=\delta_0$ the coupling is forced and $W_2^2(\rho,\delta_0)=\int\|\vu\|^2d\rho$, which is standard weight decay. At finite width an optimal plan between two uniform $m$-point laws can be taken to be a permutation (\cref{thm:birkhoff}), so at a global minimiser of \eqref{eq:objective} the identity pairing is optimal.

\emph{Existence.} Supporting lines of the convex losses at prediction zero give
\begin{equation*}
F(\rho)\ge C_0-C_1\int|a|\,d\rho.
\end{equation*}
Moreover $\int|a|\,d\rho\le W_2(\rho,\rref)+C_2$, so
\begin{equation*}
F(\rho)\ge C_0-C_1\big(W_2(\rho,\rref)+C_2\big).
\end{equation*}
Substituting into \eqref{eq:wd-J} gives
\begin{equation*}
J\ge\tfrac\lambda2W_2^2(\cdot,\rref)-C_1W_2(\cdot,\rref)-C_3,
\end{equation*}
so minimising sequences have bounded second moments and are tight. Along a weakly convergent subsequence, the predictions $\int\phi(\vu;\vx_i)\,d\rho_k$ converge, because $|\phi(\vu;\vx)|\le\|\sigma\|_\infty|a|$ is uniformly integrable under bounded second moments. Thus $F$ is continuous along the sequence, and $W_2^2(\cdot,\rref)$ is weakly lower semicontinuous, so a minimiser exists.

\emph{Interpretation as one implicit step.} $J$ is one step, of length $1/\lambda$, of the scheme of \citet{jordan1998variational} for the flow
\begin{equation*}
\partial_t\rho_t=\nabla\cdot\Big(\rho_t\nabla_\vu\frac{\delta F}{\delta\rho}(\rho_t)\Big)
\end{equation*}
started at $\rref$, with $\frac{\delta F}{\delta\rho}(\vu)=\sum_i\ell'_i\phi(\vu;\vx_i)$. This flow is the mean-field limit of neuron-level gradient descent \citep{mei2018mean,chizat2018global}.

\paragraph{\texorpdfstring{Proof of \cref{thm:wd-inf}: pointwise optimality along the coupling.}{Proof of the infinite-width theorem: pointwise optimality along the coupling.}}
Let $\pi^*$ be an optimal coupling at a minimiser, with coefficients $\alpha^*_i\coloneqq-\ell'_i/\lambda$ and $\mu^*\coloneqq\sum_i\alpha^*_i\delta_{\vx_i}$, and define
\begin{equation*}
P(\vu';\bar \vu)\coloneqq\tfrac12\|\vu'-\bar \vu\|^2-G_{\mu^*}(\vu').
\end{equation*}

\emph{First-order condition.} The admissible couplings form a convex set and $\gE$ is convex on it, because the predictions are linear in the second marginal and $\ell$ is convex. For another finite-cost coupling $\pi'$ with the same first marginal,
\begin{equation}\label{eq:wd-foc}
\frac{d}{dt}\gE\big((1-t)\pi^*+t\pi'\big)\Big|_{t=0^+}=\lambda\int P(\vu;\bar \vu)\,(\pi'-\pi^*)(d\bar \vu,d\vu)\ \ge\ 0 .
\end{equation}

\emph{Almost every neuron minimises $P$.} Suppose that on a set of positive $\pi^*$-mass, $\vu$ is not a global minimiser of $P(\cdot;\bar \vu)$. By continuity of $P$ and a countable dense set of replacement points, there are a bounded set $A$ with $\pi^*(A)>0$, a point $\vu'$ and $\delta>0$ with
\begin{equation*}
P(\vu';\bar \vu)\le P(\vu;\bar \vu)-\delta\qquad\text{on }A.
\end{equation*}
Let $\pi'$ move the mass of $A$ to $(\bar \vu,\vu')$. It has the same first marginal and finite cost. The derivative in \eqref{eq:wd-foc} is then at most $-\lambda\delta\pi^*(A)<0$, a contradiction. (Mixing a fraction $t$ of the mass is feasible even when $\pi^*$ has atoms, which is why we use mixtures rather than moving a small subset.)

\emph{Consequences.} Expanding the square in $P$ shows that minimising $P(\cdot;\bar\vu)$ is the same as maximising $\langle\vu',\bar\vu\rangle-h_{\mu^*}(\vu')$. Hence, for $\pi^*$-almost every pair,
\begin{equation*}
\vu\in\argmin P(\cdot;\bar \vu)=\argmax_{\vu'}\{\langle \vu',\bar \vu\rangle-h_{\mu^*}(\vu')\}.
\end{equation*}
In particular,
\begin{equation}\label{eq:wd-grad}
\nabla h_{\mu^*}(\vu)=\bar \vu.
\end{equation}
The maximum is attained because $h_{\mu^*}$ has a quadratic lower bound up to a linear term, and every maximiser lies in the subdifferential $\partial h^\star_{\mu^*}(\bar \vu)$ of the convex conjugate.

Conversely, if a coupling, with $\mu$ computed from its own predictions, is concentrated on global minimisers of $P(\cdot;\bar\vu)$, its first variation against every admissible coupling is nonnegative. Convexity of $\gE$ then gives global optimality. Gradient stationarity or membership in $\partial h^\star_\mu$ alone is not the condition used here.

\paragraph{\texorpdfstring{Proof of \cref{thm:wd-inf}: densities, transport map and the point reference.}{Proof of the infinite-width theorem: densities, transport map and the point reference.}}
\emph{If $\rref$ has a density, so does $\rho^*$.} Let $N$ be null. Then $\nabla h_{\mu^*}(N)$ is null (as $\nabla h_{\mu^*}$ is locally Lipschitz), so it is contained in a Borel null set $B$. Since \eqref{eq:wd-grad} holds for $\pi^*$-almost every pair,
\begin{equation*}
\rho^*(N)=\pi^*(\{\vu\in N\})\le\rref(B)=0.
\end{equation*}

\emph{If $\rho^*$ has a density, so does $\rref$.} We have
\begin{equation*}
\rref=(\nabla h_{\mu^*})\pf\rho^*.
\end{equation*}
By \cref{lem:jacpsi} the analytic map $\nabla h_{\mu^*}$ has a Jacobian that is invertible off a null set, and the covering argument in the proof of \cref{thm:wd} shows that preimages of null sets are null.

\emph{Transport map.} If $\rref$ has a density, $h^\star_{\mu^*}$ is differentiable $\rref$-almost everywhere, with subdifferential $\{\nabla h^\star_{\mu^*}(\bar \vu)\}$. So, for $\pi^*$-almost every pair,
\begin{equation*}
\vu=\nabla h^\star_{\mu^*}(\bar \vu).
\end{equation*}
The coupling is therefore induced by this gradient map. Its optimality for its fixed marginals already follows from the coupling formulation above, and \cref{thm:brenier} identifies it as the unique optimal transport map. Note that $\nabla h^\star_{\mu^*}$ maps reference to trained neurons, whereas its partial inverse $\nabla h_{\mu^*}$ need not be globally invertible.

\emph{Point reference.} If $\rref=\delta_0$, $\rho^*$-almost every $\vu$ minimises $P(\vu;0)=h_{\mu^*}(\vu)$. The set $\argmin h_{\mu^*}$ is compact by coercivity and is a level set of the non-constant analytic function $h_{\mu^*}$, hence null. \qed

\subsection{Standard weight decay}
\label{app:proof-standard}

We prove \cref{prop:fix} using the reduced stationarity equations. Let the trained neurons take $K$ distinct values, counted up to the sign symmetry $\vu\sim-\vu$ when $\sigma$ is odd. The number $M$ of reduced equations depends on how the zero neuron $\vu=0$ is treated.
\begin{itemize}
\item If $\sigma$ is odd, the zero neuron is omitted from $K$ and from the reduced equations.
\item If $\sigma$ is not odd and $\vu=0$ is occupied, its $d+1$ input-weight equations $0\cdot\nabla g_{\hat\mu}(0)=0$ vanish identically for every candidate. Only its output-weight equation $\sigma(0)\sum_l\hat\alpha_l=0$ remains. If $\sigma(0)=0$, this equation also vanishes and the zero neuron is omitted from $K$ and from the reduced equations. If $\sigma(0)\neq0$, omitting the $d+1$ vanishing equations gives $M=(K-1)(d+2)+1$.
\end{itemize}
In every other case $M=K(d+2)$. Let $\Phi$ map candidate data and coefficients ($N=n(d+1)$ numbers) to these $M\le K(d+2)$ reduced components of $\Gamma_{\hat\mu}$.

\begin{proof}[Proof of \cref{prop:fix}]
\emph{\Cref{prop:fix}(i).} Stationarity gives $\nabla h_\mu(\vu_j)=0$. The family
\begin{equation*}
\big\{(\valpha,\mX,\vu):\nabla h_{\valpha,\mX}(\vu)=0,\quad\det\nabla^2h_{\valpha,\mX}(\vu)\neq0\big\}
\end{equation*}
is definable, since derivatives of smooth definable functions are definable. Every point of each fibre in $\vu$ is isolated by the inverse function theorem. A discrete definable set is zero-dimensional and finite by cell decomposition. Uniform finiteness for definable families \citep[Ch.~3]{vandendries1998tame} bounds all these fibres by one finite constant depending only on $n,d,\sigma$. Each occupied non-degenerate critical point belongs to such a fibre. This gives a global bound, without excluding degenerate critical points elsewhere.

\emph{Rank bound.} For odd $\sigma$ we have $\phi(-\vu;\vx)=\phi(\vu;\vx)$. Hence, for every candidate measure $\nu$,
\begin{equation*}
\Gamma_\nu(-\vu)=-\Gamma_\nu(\vu),\qquad\Gamma_\nu(0)=0.
\end{equation*}
The attack residual therefore depends on the candidate $\vz=(\hat\mX,\hat\valpha)$ only through $\Phi(\vz)$. Its Jacobian is
\begin{equation*}
\mA\,D\Phi(\vz)
\end{equation*}
for a fixed matrix $\mA$ that copies each block, with a sign, to every neuron in its class. Hence its rank is at most $M$.

\emph{Manifold.} Suppose $D\Phi(\vz^*)$ has full row rank $M<N$. The submersion theorem makes
\begin{equation*}
\{\vz:\Phi(\vz)=\Phi(\vz^*)\}
\end{equation*}
a smooth manifold of dimension $N-M$ near $\vz^*$, and every point on it gives the same attack residual. For the squared loss choose labels
\begin{equation*}
\hat y_l=f_\vtheta(\hat \vx_l)+\lambda\hat\alpha_l/s_m.
\end{equation*}
Then
\begin{equation*}
-\ell'(f_\vtheta(\hat \vx_l),\hat y_l)/\lambda=\hat\alpha_l/s_m,
\end{equation*}
so the stationarity condition of this dataset is exactly $\Phi(\hat \vz)=\Phi(\vz^*)$. The map $(\hat\mX,\hat\valpha)\mapsto(\hat\mX,\hat\vy)$ is a local diffeomorphism, so the labelled datasets form a manifold of the same dimension. For fixed discrete labels this conclusion need not hold.
\end{proof}

A rank-deficient Jacobian at one point does not by itself give a family (the zero set of $x^2+y^2$ is a point), which is why \cref{prop:fix}(ii) assumes the rank condition.

In practice neurons are counted by clustering at a cosine threshold, and clusters are only approximately equal. Suppose every neuron lies within $\delta$ of one of $K$ representatives and the candidate-Jacobian blocks are $\Lambda$-Lipschitz. Replacing each block by its representative's then changes the Jacobian by at most $\Lambda\sqrt m\,\delta$ in operator norm, so
\begin{equation*}
\sigma_{K(d+2)+1}(\mJ)\le \Lambda\sqrt m\,\delta.
\end{equation*}
Near-duplicate clusters therefore make the Jacobian ill-conditioned without forcing an exact null space.

The density assumption is sufficient for identifiability but not necessary, as the following example shows.

\begin{remark}\label{rem:counterexample}
Take $n=m=1$, $\sigma=\tanh$, standard weight decay, the squared loss and $\vx_1=0$. Set
\begin{gather*}
b=1,\qquad\vw=0,\qquad\alpha=(\tanh(1)\,\mathrm{sech}^2(1))^{-1/2},\\
a=\alpha\tanh(1),\qquad y=a\tanh(1)+\lambda\alpha.
\end{gather*}
Then the stationarity equations
\begin{equation*}
a=\alpha\tanh(b),\qquad\vw=a\alpha\,\mathrm{sech}^2(b)\,\vx,\qquad b=a\alpha\,\mathrm{sech}^2(b)
\end{equation*}
hold. For any one-point candidate satisfying the same equations, dividing the $\vw$-equation by the (non-zero) $b$-equation gives $\hat \vx=\vw/b=0$, and then $\hat\alpha$ and the label follow. So the single example is identifiable within the one-point class, although the reference is deterministic and the trained weights have no density.
\end{remark}

\subsection{Two lemmas on sums of activations}
\label{app:lemmas}

We now prove two lemmas on sums of activations, which we use throughout this appendix. The first is classical for non-polynomial activations, and the second extends it to include first derivatives.

\begin{lemma}\label{lem:ridge}
If $\mu\neq0$ is a finitely supported canonical signed measure on $\R^d$, then $g_\mu\not\equiv0$ on $\R^{d+1}$. The same holds with $\sigma'$ in place of $\sigma$.
\end{lemma}
\begin{proof}
Write
\begin{equation*}
g_\mu(\vv)=\sum_{k=1}^Kc_k\sigma(\langle \vv,\vzeta_k\rangle)
\end{equation*}
with distinct $\vzeta_k\coloneqq(\vz_k,1)$ and all $c_k\neq0$. These vectors are pairwise linearly independent. Fix $k_0$ and, for $k\neq k_0$, choose $\veta_k\perp\vzeta_k$ with $\langle\veta_k,\vzeta_{k_0}\rangle\neq0$. Differentiating along $\veta_k$ annihilates $\sigma(\langle \vv,\vzeta_k\rangle)$. So applying $\prod_{k\neq k_0}\langle\veta_k,\nabla_\vv\rangle$ to $g_\mu$ leaves only
\begin{equation*}
c_{k_0}\prod_{k\neq k_0}\langle\veta_k,\vzeta_{k_0}\rangle\,\sigma^{(K-1)}(\langle \vv,\vzeta_{k_0}\rangle),
\end{equation*}
which is not identically zero because $\sigma$ is not a polynomial. Hence $g_\mu\not\equiv0$. The same argument applies to $\sigma'$.
\end{proof}

\begin{lemma}\label{lem:hermite}
For distinct inputs, the $n(d+1)$ functions $\sigma(\langle \vv,\xh_i\rangle)$ and $w_k\sigma'(\langle \vv,\xh_i\rangle)$, $i\le n$, $k\le d$, are linearly independent on every set of positive measure in $\R^{d+1}$.
\end{lemma}
\begin{proof}
By analyticity it suffices to work on all of $\R^{d+1}$. Suppose that, with $t_i\coloneqq\langle \vv,\xh_i\rangle$,
\begin{equation*}
S(\vv)=\sum_i\big[c_i\sigma(t_i)+\langle \ve_i,\vw\rangle\sigma'(t_i)\big]\equiv0.
\end{equation*}
Fix $i_0$ and, for $i\neq i_0$, choose $\veta_i\perp\xh_i$ with $\gamma_i\coloneqq\langle\veta_i,\xh_{i_0}\rangle\neq0$, and let $D_i\coloneqq\langle\veta_i,\nabla_\vv\rangle$.

\emph{Removing the other points.} Since $D_it_i=0$, for affine $p(\vw)$ we have
\begin{equation*}
D_i[p(\vw)\psi(t_i)]=\langle\nabla p,\veta_i^\vw\rangle\psi(t_i).
\end{equation*}
The affine prefactor on the right-hand side is constant in $\vw$, while $D_it_i=0$ still holds. Hence $D_i^2$ annihilates the $i$-th term. The class of functions affine in $\vw$ times a function of $t_i$ is preserved by every $D_k$, so this remains true after the other operators have been applied.

\emph{What remains.} After applying $\prod_{i\neq i_0}D_i^2$, only the $i_0$ term survives. With $t=t_{i_0}$, it equals
\begin{equation}\label{eq:hermite-rem}
\Gamma^2\big[(c_{i_0}+c)\sigma^{(2n-2)}(t)+\langle \ve_{i_0},\vw\rangle\sigma^{(2n-1)}(t)\big],
\end{equation}
with $\Gamma\coloneqq\prod_{i\ne i_0}\gamma_i\ne0$ and $c\coloneqq\sum_{i\ne i_0}2\langle\ve_{i_0},\veta_i^\vw\rangle/\gamma_i$, which is independent of $\vw,b$ and linear in $\ve_{i_0}$.

\emph{Conclusion.} Since $\sigma$ is analytic and not a polynomial, $\sigma^{(2n-2)}$ and $\sigma^{(2n-1)}$ are non-zero analytic functions, so their zeros are isolated. Fix $t$ with $\sigma^{(2n-2)}(t)\neq0$ and $\sigma^{(2n-1)}(t)\neq0$. Vary $\vw$ and set $b=t-\vw^\top \vx_{i_0}$, so that $t_{i_0}=t$ is fixed. The expression \eqref{eq:hermite-rem} is then affine in $\vw$ and vanishes identically. Its linear part forces $\ve_{i_0}=0$. Since $c$ is linear in $\ve_{i_0}$, this gives $c=0$, and the constant part then forces $c_{i_0}=0$.
\end{proof}

\subsection{\texorpdfstring{Proof of \cref{thm:full}}{Proof of the identifiability theorem}}
\label{app:proof-full}

\paragraph{(i), finite width.}
The output-weight component of \eqref{eq:stat} reads, in either regime,
\begin{equation}\label{eq:readout}
a_j-\bar a_j=g_\mu(\vw_j,b_j)=\sum_{i=1}^n\alpha_i\,\sigma(\vw_j^\top \vx_i+b_j),\qquad j=1,\dots,m .
\end{equation}
Because the true coefficients are random and depend on the neurons, we quantify over them. Let
\begin{equation*}
\gP\coloneqq\{(\valpha',\nu):\valpha'\in\R^n,\ \nu\text{ a canonical signed measure with at most }k\text{ atoms},\ \nu\neq\mu_{\valpha'}\},
\end{equation*}
which is parametrised by at most $n+k(d+1)$ numbers, and let
\begin{equation*}
E\coloneqq\{(\vv_1,\dots,\vv_m,p):p\in\gP,\ g_{\nu-\mu_{\valpha'}}(\vv_j)=0\ \forall j\}.
\end{equation*}
Fix $p\in\gP$. By \cref{lem:ridge} and (O4), the zero set of $g_{\nu-\mu_{\valpha'}}$ has dimension at most $d$, so the fibre $E_p$ has dimension at most $md$. By (O1)--(O2), the projection $B$ of $E$ onto $(\vv_1,\dots,\vv_m)$ has dimension at most
\begin{equation*}
md+n+k(d+1)<m(d+1),
\end{equation*}
where the inequality is the assumption $m>n+k(d+1)$. By (O3), $B$ is null.

By \cref{thm:wd} the trained input weights have a joint density, so they avoid $B$ almost surely. Taking $\valpha'$ equal to the true coefficients, no other canonical measure with at most $k$ atoms satisfies \eqref{eq:readout}. For the squared loss the labels are $y_i=f_\vtheta(\vx_i)+\lambda\alpha_i/s_m$, and for another loss they are determined when $y\mapsto\ell'(f,y)$ is injective on the label set. \qed

\paragraph{(ii), infinite width.}
By \cref{thm:wd-inf}, the field
\begin{equation*}
\nabla G_{\mu^*}(\vu)=\vu-\nabla h_{\mu^*}(\vu)
\end{equation*}
is known $\rho^*$-almost everywhere, hence on a set of positive Lebesgue measure. It is analytic, so it is known everywhere, and its first coordinate is $g_{\mu^*}$.

It remains to show that $g_{\mu^*}$ determines $\mu^*$. Suppose $g_\nu\equiv0$ for a compactly supported signed measure $\nu$. Differentiating $k$ times in $\vw$ at $\vw=0$ along a direction $\ve$ gives, for all $b$,
\begin{equation*}
\sigma^{(k)}(b)\int(\ve^\top \vx)^k\,d\nu=0.
\end{equation*}
For each $k\ge0$, non-polynomiality makes $\sigma^{(k)}$ nonzero somewhere. Varying $\ve$ therefore makes every degree-$k$ mixed moment vanish, including total mass at $k=0$. Polynomials are uniformly dense in the continuous functions on a compact set containing the support by Stone--Weierstrass. Thus $\nu$ annihilates every continuous function and $\nu=0$. \qed

In contrast, in the NTK regime the limiting joint law of the initial and trained neurons does not depend on the data.

\begin{remark}\label{rem:ntk}
Consider the NTK regime with the squared loss and anchored weight decay, so that the penalty is $\frac\lambda2\|\vtheta-\vtheta_0\|^2$, and let \cref{as:symmetric} hold. Suppose that the selected trained weights satisfy $\Ls(\vtheta)\le\Ls(\vtheta_0)$. This holds at a global minimiser and after training by any method that never increases the objective, but it does not follow from stationarity alone.

Each initial prediction $f_{\vtheta_0}(\vx_i)=m^{-1/2}\sum_j\phi(\vu^0_j;\vx_i)$ is a normalised sum of centred terms with finite variance. Hence
\begin{equation*}
\tfrac12\|\vy-f_\vtheta(\mX)\|^2+\tfrac\lambda2\|\vtheta-\vtheta_0\|^2\le\tfrac12\|\vy-f_{\vtheta_0}(\mX)\|^2=O_P(1).
\end{equation*}
The coefficients $\alpha_i=(y_i-f_\vtheta(\vx_i))/(\lambda\sqrt m)$ therefore satisfy $\|\valpha\|_1=O_P(m^{-1/2})$, and the neurons satisfy
\begin{equation*}
\frac1m\sum_{j=1}^m\|\vu_j-\vu_j^0\|^2=O_P(m^{-1}).
\end{equation*}

Coupling equal indices, the joint empirical law of $(\vu_j^0,\vu_j)$ is within $O_P(m^{-1/2})$ in the Wasserstein distance $W_2$ of the empirical law of $(\vu_j^0,\vu_j^0)$. The latter converges almost surely to $(\id,\id)\pf\rho_0$. The joint empirical law therefore converges in probability to $(\id,\id)\pf\rho_0$, which does not depend on the data. Only the rescaled displacements $\sqrt m(\vu_j-\vu^0_j)$ can depend on the data.
\end{remark}

\paragraph{Local counts.}
We next give a local version of \cref{thm:full}(i), which counts equations near $(\mX,\valpha)$.

\begin{proposition}\label{prop:localread}
For a two-layer network \eqref{eq:net} satisfying \cref{as:sigma} with $\lambda>0$, let the training inputs be distinct and let the trained input weights have a joint density. Almost surely on the event $\{\text{all }\alpha_i\neq0\}$, the Jacobian of \eqref{eq:readout} with respect to $(\hat\mX,\hat\valpha)$ at $(\mX,\valpha)$ has rank $\min\{m,n(d+1)\}$. Moreover:
\begin{enumerate}[label=(\roman*)]
\item if $m<n(d+1)$, its $n$-atom level set near $(\mX,\valpha)$ is a manifold of dimension $n(d+1)-m$;
\item if $m\ge n(d+1)$, $(\mX,\valpha)$ is locally unique among $n$-atom datasets.
\end{enumerate}
\end{proposition}
\begin{proof}
Row $j$ of the Jacobian is $\mR(\vv_j)\mD_\valpha$, where $\mR(\vv)$ lists the functions of \cref{lem:hermite} and $\mD_\valpha$ is diagonal and invertible (1 on coefficient columns, $\alpha_i$ on the columns of $\vx_i$).

By \cref{lem:hermite} the evaluation vectors span $\R^{n(d+1)}$. So, for $r=\min\{m,n(d+1)\}$, some $r$ evaluation points and $r$ columns give a non-zero minor. As a function of the neuron locations this minor is analytic and not identically zero, so its zero set is null and the joint density avoids it. Hence the Jacobian has rank $r$ almost surely.

If $m<n(d+1)$, the submersion theorem gives the manifold of dimension $n(d+1)-m$. If $m\ge n(d+1)$, the inverse function theorem, applied to $n(d+1)$ rows with a non-zero minor, gives local uniqueness.
\end{proof}

Combining \eqref{eq:readout} with the first-layer equations reduces the ambient dimension $d$ in \cref{prop:localread} to the affine dimension of the training inputs, covering high-dimensional settings with $d\ge n$.

\begin{corollary}\label{cor:localfull}
Under \cref{as:sigma,as:stationary} for a two-layer network \eqref{eq:net} with $\lambda>0$, let $d_A\coloneqq\dim\mathrm{aff}\{\vx_1,\dots,\vx_n\}\le\min\{d,n-1\}$. If $m\ge n(d_A+1)$, then almost surely on the event $\{\text{all }\alpha_i\neq0\}$, the Jacobian of \eqref{eq:stat} with respect to $(\hat\mX,\hat\valpha)$ at $(\mX,\valpha)$ has full column rank $n(d+1)$, and $(\mX,\valpha)$ is locally unique among $n$-atom datasets.
\end{corollary}
\begin{proof}
\emph{The first-layer block.} Write $\tilde\mX\coloneqq[\xh_1,\dots,\xh_n]\in\R^{(d+1)\times n}$ and $\Delta\mV\coloneqq[(\vw_j-\bar\vw_j,b_j-\bar b_j)]_{j\le m}$. For a candidate $(\hat\mX,\hat\valpha)$, let
\begin{equation*}
M_{jl}(\hat\mX,\hat\valpha)\coloneqq a_j\hat\alpha_l\,\sigma'(\langle\vv_j,\tilde{\hat\vx}_l\rangle).
\end{equation*}
The $(\vw,b)$-block of \eqref{eq:stat} is then
\begin{equation}\label{eq:localfull-block}
\mM(\hat\mX,\hat\valpha)\,\tilde{\hat\mX}^\top=\Delta\mV.
\end{equation}

\emph{A left inverse.} Since $m\ge n(d_A+1)\ge n$, we can set $a_1=\dots=a_n=1$. Applying \cref{lem:ridge} to $\sigma'$ then shows that the top $n\times n$ minor of $[a_j\sigma'(\langle\vv_j,\xh_i\rangle)]_{j,i\le n}$ is a non-zero analytic function of $(\vu_1,\dots,\vu_n)$. By \cref{thm:wd}, the trained weights avoid its zero set almost surely. On the event that all $\alpha_i\neq0$, $\mM(\mX,\valpha)$ therefore has a left inverse $\mM^+$.

\emph{Kernel vectors stay in the affine hull.} Let $(\dot\mX,\dot\valpha)$, with $\dot\mX=[\dot\vx_1,\dots,\dot\vx_n]^\top\in\R^{n\times d}$, be a kernel vector of the full Jacobian. Differentiating \eqref{eq:localfull-block} at $(\mX,\valpha)$ along it and applying $\mM^+$ gives
\begin{equation}\label{eq:localfull-N}
[\dot\mX,\vzero]=\mN\tilde\mX^\top,\qquad\mN\coloneqq-\mM^+D\mM[\dot\mX,\dot\valpha]\in\R^{n\times n}.
\end{equation}
The last column of $\tilde\mX^\top$ is the all-ones vector, so the last column of \eqref{eq:localfull-N} forces the rows of $\mN$ to sum to zero. The other columns give $\dot\vx_l=\sum_iN_{li}\vx_i$. Hence
\begin{equation*}
\dot\vx_l\in\Sp\{\vx_i-\vx_1:i\le n\}\qquad\text{for each }l.
\end{equation*}

\emph{Reduction to $\R^{d_A}$.} For $d_A=0$, we have $n=1$ and $\dot\vx_1=0$ directly. Otherwise, choose an orthonormal basis $\mU_A\in\R^{d\times d_A}$ of $\Sp\{\vx_i-\vx_1\}$. The map
\begin{equation*}
(\vw,b)\mapsto(\mU_A^\top\vw,\,b+\vw^\top\vx_1)
\end{equation*}
is linear and surjective, so its image across the $m$ neurons has a joint density on $\R^{m(d_A+1)}$. Applying \cref{prop:localread} in the coordinates $\vx=\vx_1+\mU_A\vz$ on $\R^{d_A}$ therefore gives $\dot\vx_l=0$ and $\dot\alpha_l=0$ almost surely when $m\ge n(d_A+1)$.

\emph{Conclusion.} The full Jacobian has trivial kernel, so it has full column rank $n(d+1)$. Local uniqueness follows by the inverse function theorem.
\end{proof}

Using all $d+2$ components suggests the still smaller equation count $m(d+2)\ge n(d+1)$. Whether this suffices for almost-sure local uniqueness remains open, and the numerical Jacobian evidence in \cref{app:twolayer} does not prove it.

\subsection{Anchors produced by training}
\label{app:proof-ft}

The following corollary gives conditions under which a pretrained model can serve as the anchor for \cref{thm:wd,thm:full} in the two-layer case and for \cref{lem:density-deep} at arbitrary finite depth. Part (a) is independent of depth, whereas part (b) concerns two-layer networks.

\begin{corollary}\label{cor:ft}
\leavevmode
\begin{enumerate}[label=(\alph*)]
\item Let $\vtheta_{\rm init}$ have a density, and let $\{\Phi_j\}$ be a countable collection of analytic finite-step maps on $\vtheta$, each generated by gradient descent or heavy-ball momentum (from zero initial velocity) on analytic (minibatch) losses. Call $\Phi_j$ \emph{admissible} if $\det D\Phi_j\not\equiv0$. If $\vtheta_{\rm pre}$ is obtained by a measurable selection and composition of an almost surely finite number of admissible maps, then it has a density. For any fixed countable collection of losses, momentum coefficients $\gamma\in[0,1)$ and step multipliers, the resulting maps are admissible for all base step sizes outside a countable exceptional set.
\item For a two-layer network \eqref{eq:net} with $\lambda>0$, if the anchor has $N$ distinct neurons (counted without sign symmetry), fine-tuning starts at that anchor with identical optimiser states for identical neurons, and the update rule treats identical neurons identically, every exact stationary point of \eqref{eq:objective} reached has exactly $N$ distinct neurons. The attack's null space has dimension at least $n(d+1)-N(d+2)$.
\end{enumerate}
\end{corollary}
\begin{proof}
(a) \emph{One fixed map.} For a fixed analytic map $\Phi$ with $\det D\Phi\not\equiv0$, preimages of null sets are null (covering argument of \cref{app:proof-wd}).

\emph{Gradient and heavy-ball steps.} Fix $S\ge1$ analytic losses $L_1,\dots,L_S$, multipliers $c_s>0$, and $\gamma\in[0,1)$. From $\vv^{(0)}=0$ and $\vtheta^{(0)}=\vtheta$, iterate
\begin{equation*}
\vv^{(s)}=\gamma\vv^{(s-1)}+c_s\mathcal P\nabla L_s(\vtheta^{(s-1)}),\qquad\vtheta^{(s)}=\vtheta^{(s-1)}-\eta\vv^{(s)},
\end{equation*}
and write $\Phi_\eta(\vtheta)\coloneqq\vtheta^{(S)}$. By induction on $s$, the map $(\vtheta,\eta)\mapsto(\vv^{(s)},\vtheta^{(s)})$ is real-analytic on $\R^{N_\vtheta}\times\R$. At $\eta=0$, $\Phi_0$ is the identity, so $D\Phi_0=\mI$.

Fix any deterministic probe $\vtheta_\star$. The function
\begin{equation*}
\eta\mapsto\det D\Phi_\eta(\vtheta_\star)
\end{equation*}
is real-analytic on $\R$ and equals $1$ at $\eta=0$. Its real zeros are therefore isolated, and so at most countable. For every other $\eta$, $\det D\Phi_\eta(\vtheta_\star)\neq0$, and hence $\det D\Phi_\eta\not\equiv0$. Taking the countable union over finite schedules, losses, $\gamma$ and multipliers leaves a countable exceptional set of base step sizes.

\emph{Selection among countably many maps.} A measurable selection among countably many such maps satisfies
\begin{equation*}
\{\vtheta:\Phi_{j(\vtheta)}(\vtheta)\in N\}\subseteq\bigcup_j\Phi_j^{-1}(N),
\end{equation*}
which is null. Iterate over steps, and partition by the realised number of steps. For dyadic backtracking from a base step $\eta_0$, the exceptional base steps form a countable set.

(b) Neurons with equal anchors start equal and receive equal updates. Neurons with different anchors end different because $\bar \vu=\nabla h_\mu(\vu)$. For any candidate, the stationarity equations repeat at equal trained neurons. Thus the candidate Jacobian has rank at most $N(d+2)$ by the copying argument of \cref{prop:fix}, giving the claimed nullity bound also for a nonzero anchor.
\end{proof}

Part (a) also covers a random but almost surely finite number of steps and a data-dependent choice among countably many step sizes, as in dyadic backtracking. In particular, \cref{thm:wd,thm:full} apply to two-layer anchored fine-tuning from $\vtheta_{\rm pre}$, and \cref{lem:density-deep} supplies the trained-weight density for the deep-network results.

Note, however, that for two layers a checkpoint trained to exact stationarity with standard weight decay has a singular parameter law (\cref{thm:wd}), so the density guarantee in (a) does not apply. Singular configurations can still be identifiable in special cases, as in \cref{rem:counterexample}.

\section{Proofs for deep neural networks}
\label{app:proofs-deep}

In this appendix, we prove the results of \cref{sec:depth} for the recursive network \eqref{eq:net-deep}.

For the active points $\vx_1,\dots,\vx_q$, write $\vv_j=(\vw_j,b_j)$ for the incoming weights of first-layer neuron $j$, $\xh=(\vx,1)$, and
\begin{equation*}
\mH=[\vh_1(\vx_1),\dots,\vh_1(\vx_q)],\qquad
\mU=[\ve_2(\vx_1),\dots,\ve_2(\vx_q)],\qquad
\gE_{ji}=(\ve_1(\vx_i))_j.
\end{equation*}
For $S\subseteq\R^{m_1}$, let $D_S(\vx)=\|(\mI-\mPi_S)\vh_1(\vx)\|^2/\|\vh_1(\vx)\|^2$ and $Z(S)=\{\vx:\vh_1(\vx)\in S\}$. Throughout the appendix, $L$ is any fixed finite depth at least three, and all subsequent hidden widths can be any positive integers.

\subsection{Stationarity conditions}
\label{app:deep-stat}

Write $\ve_\ell(\vx)\coloneqq\nabla_{\vz_\ell}f_\vtheta(\vx)$ for the preactivation derivatives. Their recursion is
\begin{equation*}
\begin{aligned}
\ve_{L-1}(\vx)&=c_{L-1}\va\odot\sigma'(\vz_{L-1}(\vx)),\\
\ve_\ell(\vx)&=c_\ell\big(\mW_{\ell+1}^\top\ve_{\ell+1}(\vx)\big)
                    \odot\sigma'(\vz_\ell(\vx)),\qquad 1\le\ell\le L-2.
\end{aligned}
\end{equation*}
These derivatives include the architecture scaling factors.

Since $\partial f/\partial \mW_2=c_1\,\ve_2(\vx)\vh_1(\vx)^\top$, the second-layer block of \eqref{eq:stat-deep} is
\begin{equation}\label{eq:middle}
\Delta\mW_2=P_{\mW_2}c_1\sum_{i=1}^n\beta_i\,\ve_2(\vx_i)\vh_1(\vx_i)^\top=P_{\mW_2}c_1\,\mU\,\mathrm{diag}(\vbeta_{\mathrm{act}})\,\mH^\top ,
\end{equation}
At an approximate stationary point the difference is exactly $(P_{\mW_2}/\lambda)\nabla_{\mW_2}\Ls$. For the first layer, $\partial f/\partial\vw_j=(\ve_1(\vx))_j\vx^\top$ and $\partial f/\partial b_j=(\ve_1(\vx))_j$, so
\begin{equation}\label{eq:first}
[\Delta\mW_1,\ \Delta\vb_1]=P_{\mW_1}\,\gE\,\mathrm{diag}(\vbeta)\,\tilde\mX^\top,\qquad \gE_{ji}\coloneqq(\ve_1(\vx_i))_j,\quad \tilde\mX\coloneqq[\xh_1,\dots,\xh_q].
\end{equation}

We first extend \cref{thm:wd} to arbitrary finite depth and record the first-layer input-span inclusion.

\begin{proposition}\label{lem:density-deep}
Consider \eqref{eq:net-deep} at a fixed depth $L\ge3$ under \cref{as:sigma} with $\lambda>0$ and distinct inputs $\vx_1,\dots,\vx_n$. Let $\vtheta$ be a stationary point of \eqref{eq:objective}, obtained from a random reference $\bar\vtheta$ by a standard training procedure (in the sense of the footnote to \cref{as:stationary}).
\begin{enumerate}[label=(\roman*)]
\item $\vtheta$ has a joint density if and only if $\bar\vtheta$ does.
\item Under standard weight decay ($\bar\vtheta=0$), every stationary point lies in a fixed Lebesgue-null set.
\end{enumerate}
\end{proposition}
\begin{proof}
\emph{The map to the reference.} Let
\begin{equation*}
\Psi(\vtheta)\coloneqq\vtheta-\mathcal P\sum_{i=1}^n\beta_i(\vtheta)\nabla_\vtheta f_\vtheta(\vx_i).
\end{equation*}
By \eqref{eq:stat-deep}, $\Psi(\vtheta)=\bar\vtheta$ at every stationary point. The map $\Psi$ is analytic, hence locally Lipschitz. As in the proof of \cref{thm:wd}, a density of $\bar\vtheta$ therefore gives a density of $\vtheta$. In particular, the first-layer weights have a marginal density.

\emph{Structure of the Jacobian.} For the converse, it suffices to show that $\det D\Psi\not\equiv0$. Conjugating by $\mathcal P^{1/2}$,
\begin{equation*}
\mathcal P^{-1/2}D\Psi\,\mathcal P^{1/2}=\mI-\mE+\mS,
\end{equation*}
where
\begin{equation*}
\mE\coloneqq\mathcal P^{1/2}\Big(\sum_i\beta_i\nabla^2f(\vx_i)\Big)\mathcal P^{1/2},\qquad\mS\coloneqq\frac1\lambda\mathcal P^{1/2}\Big(\sum_i\ell''_i\nabla f(\vx_i)\nabla f(\vx_i)^\top\Big)\mathcal P^{1/2}\succeq0.
\end{equation*}

\emph{A point where the Jacobian is invertible.} Set $\va=0$. Then $f\equiv0$, so each $\beta_i=-\ell'(0,y_i)/\lambda$ is constant. The blocks of $\nabla^2f(\vx_i)$ involving only $\va$, or only the lower parameters $\vtheta_<$, vanish. The remaining mixed block is
\begin{equation*}
\frac{\partial^2f}{\partial a_k\,\partial\vtheta_<}=c_{L-1}\sigma'(z_{L-1,k})\nabla_{\vtheta_<}z_{L-1,k}.
\end{equation*}
Set $\vb_{L-1}=T\vone$. By \cref{as:sigma}, this block tends to zero as $T\to+\infty$ or $T\to-\infty$. Hence $\|\mE\|_2<1$ for large $|T|$. Since $\mS\succeq0$, $D\Psi$ is invertible there.

\emph{Conclusion.} Hence $\det D\Psi\not\equiv0$. The covering argument in the proof of \cref{thm:wd} then gives the converse in (i), and shows that $\Psi^{-1}(\{0\})$ is null, which is (ii).
\end{proof}

\begin{proposition}\label{prop:twolayer}
Consider \eqref{eq:net-deep} at any fixed depth $L\ge2$ with $P_{\mW_1}=P_{\vb_1}$. Train from $\vtheta_0$ by gradient descent, minibatch SGD or heavy-ball momentum (with $\vv^{(0)}=0$ and a common scalar step size on $\mW_1,\vb_1$), either without weight decay or with weight decay anchored at $\bar\vtheta=\vtheta_0$. Let $\Delta\vtheta\coloneqq\vtheta-\vtheta_0$ and $A\coloneqq\Sp\{\xh_i:i\le n\}$. Then
\begin{enumerate}[label=(\roman*)]
\item $\mathrm{row}([\Delta\mW_1,\ \Delta\vb_1])\subseteq A$;
\item $\mathrm{row}(\Delta\mW_1)\subseteq\Sp\{\vx_i:i\le n\}$;
\item $\{\vx\in\R^d:(\vx,1)\in A\}=\mathrm{aff}\{\vx_1,\dots,\vx_n\}$.
\end{enumerate}
\end{proposition}
\begin{proof}
\emph{Per-example gradients.} For each input,
\begin{equation*}
\frac{\partial f_\vtheta(\vx_i)}{\partial[\mW_1,\vb_1]}=\ve_1(\vx_i)\,\xh_i^\top,
\end{equation*}
so every row of this gradient is a multiple of $\xh_i^\top$. Since $P_{\mW_1}=P_{\vb_1}$, preconditioning multiplies the whole block by one scalar.

\emph{Induction over steps.} Each velocity update adds to $\gamma$ times the previous velocity a combination of these per-example gradients and, under anchored weight decay, a multiple of the current change $[\Delta\mW_1,\ \Delta\vb_1]$. Each weight update subtracts a scalar multiple of the velocity. Both start at zero. By induction, the rows of the velocity and of $[\Delta\mW_1,\ \Delta\vb_1]$ stay in $A$ after every step, which is (i). Dropping the bias column gives (ii).

\emph{The affine hull.} For (iii), $(\vx,1)=\sum_i\gamma_i(\vx_i,1)$ holds if and only if $\vx=\sum_i\gamma_i\vx_i$ with $\sum_i\gamma_i=1$.
\end{proof}

\paragraph{Heavy-ball stationarity versus adaptive preconditioning.}
Full-batch heavy-ball momentum on \eqref{eq:objective}, with $\gamma\in[0,1)$ and $\eta>0$, iterates
\begin{equation*}
\vv^{(s+1)}=\gamma\vv^{(s)}+\mathcal P\nabla\Ls(\vtheta^{(s)}),\qquad\vtheta^{(s+1)}=\vtheta^{(s)}-\eta\vv^{(s+1)}.
\end{equation*}
A state $(\vtheta^*,\vv^*)$ is fixed if and only if
\begin{equation*}
\eta\vv^*=0\qquad\text{and}\qquad(1-\gamma)\vv^*=\mathcal P\nabla\Ls(\vtheta^*).
\end{equation*}
Since $\eta>0$, $\gamma<1$ and $\mathcal P$ is invertible, this is equivalent to $\vv^*=0$ and $\nabla\Ls(\vtheta^*)=0$, that is, to \eqref{eq:stat-deep}.

If weight decay is instead decoupled outside the velocity buffer, the iteration is
\begin{equation*}
\vv^{(s+1)}=\gamma\vv^{(s)}+\mathcal P\nabla\Ltrain(\vtheta^{(s)}),\qquad\vtheta^{(s+1)}=\vtheta^{(s)}-\eta\vv^{(s+1)}-\eta\lambda_{\mathrm{dec}}(\vtheta^{(s)}-\bar\vtheta).
\end{equation*}
At a fixed point, $\vv^*=(1-\gamma)^{-1}\mathcal P\nabla\Ltrain(\vtheta^*)$ and $\vv^*=-\lambda_{\mathrm{dec}}(\vtheta^*-\bar\vtheta)$. So \eqref{eq:stat-deep} still holds, with $\lambda=(1-\gamma)\lambda_{\mathrm{dec}}$.

By contrast, entrywise adaptive preconditioning such as AdamW multiplies each coordinate of $\nabla_{\mW_1}\Ltrain$ by a factor that depends on the neuron and the input coordinate. Away from $\nabla\Ltrain=0$, this breaks the inclusion $\mathrm{row}(\Delta\mW_1^{(s)})\subseteq\Sp\{\vx_i\}$ of \cref{prop:twolayer}. When weight decay is decoupled, it also changes the stationarity condition.
\subsection{\texorpdfstring{Proof of \cref{prop:rank}}{Proof of the second-layer rank proposition}}
\label{app:proof-rank}

The proof of \cref{prop:rank} relies on the following lemma, which shows that the relevant matrices generically have full column rank.

\begin{lemma}\label{lem:indep-deep}
For \eqref{eq:net-deep} at any fixed finite $L\ge3$ satisfying \cref{as:sigma}, let $\vx_1,\dots,\vx_q$ be distinct and $m_1,m_2\ge q$, with arbitrary positive later hidden widths. The parameters for which the columns of $\mH$, the columns of $\mU$, or the columns of $\gE$ are linearly dependent form a null set.
\end{lemma}
\begin{proof}
In each case a $q\times q$ minor is an analytic function of the parameters, so it suffices to exhibit one parameter value where it is non-zero.

\emph{The matrix $\mH$.} The functions $\vv\mapsto\sigma(\langle \vv,\xh_i\rangle)$ are linearly independent by \cref{lem:ridge}, so there are $q$ points $\vv_1,\dots,\vv_q$ at which the matrix $[\sigma(\langle \vv_j,\xh_i\rangle)]_{j,i}$ is non-singular.

\emph{The matrix $\mU$.} Choose first-layer weights with $\mH$ of full column rank. For the first $q$ second-layer neurons, choose rows of $\mW_2$ so that
\begin{equation*}
z_{2,k}(\vx_i)=
\begin{cases}
t_1,&i=k,\\
t_0,&i\ne k,
\end{cases}
\qquad k,i\le q.
\end{equation*}
This is possible because $\mH^\top$ has full row rank. Give all remaining second-layer neurons constant preactivations on these inputs. Choose $t_0,t_1$ so that
\begin{equation*}
\mM\coloneqq[\sigma'(z_{2,k}(\vx_i))]_{k,i\le q}
=\sigma'(t_0)\vone\vone^\top+
  \big(\sigma'(t_1)-\sigma'(t_0)\big)\mI
\end{equation*}
is nonsingular. For $q>1$ its eigenvalues are $\sigma'(t_1)-\sigma'(t_0)$ and $\sigma'(t_1)+(q-1)\sigma'(t_0)$. Since $\sigma'$ is nonconstant and continuous, its range is an interval with more than one point, so these two forbidden values can be avoided. For $q=1$, take $\sigma'(t_1)\ne0$.

The sums $s_i=\sum_k h_{2,k}(\vx_i)$ all equal a common value $s_0$, because the first $q$ features are permutations of the same list. Choose the network above the second hidden layer to have the form $R(\sum_k h_{2,k})$ with $R'(s_0)\ne0$.
\begin{itemize}
\item For $L=3$, take $\va=\vone$, so $R(s)=c_2s$.
\item For $L>3$, give a single neuron in the third hidden layer incoming weights all equal to one from the second hidden layer, and connect it to one neuron in each remaining hidden layer and to the readout using nonzero weights. Choose the path biases recursively so each activation derivative at the common sample value is nonzero, and disconnect all other output paths. This construction works even when each subsequent hidden width is one.
\end{itemize}
Then
\begin{equation*}
e_{2,k}(\vx_i)=R'(s_0)\sigma'(z_{2,k}(\vx_i)),
\end{equation*}
so the first $q$ rows of $\mU$ form a nonsingular matrix.

\emph{The matrix $\gE$.} By \cref{lem:ridge} for $\sigma'$, choose first-layer locations so $[\sigma'(\langle\vv_j,\xh_i\rangle)]_{j,i\le q}$ is nonsingular. Let the first row of $\mW_2$ be $\eps(1,\dots,1)$ and all other rows be zero. Connect only the first second-layer neuron to the output through a single path. At $\eps=0$, choose its bias and all subsequent path biases at points where the activation derivative is nonzero, with nonzero path weights and readout. For sufficiently small nonzero $\eps$, $e_{2,1}(\vx_i)\ne0$ at every input by continuity, and
\begin{equation*}
\gE_{ji}=c_1\eps\,e_{2,1}(\vx_i)\sigma'(\langle\vv_j,\xh_i\rangle).
\end{equation*}
The first $q$ rows therefore give a nonsingular minor. For $q=0$, full column rank is vacuous.
\end{proof}

\begin{proof}[Proof of \cref{prop:rank}]
(i) By \eqref{eq:middle} with the inactive points removed,
\begin{equation*}
\Delta\mW_2=P_{\mW_2}c_1\mU\,\mathrm{diag}(\vbeta)\mH^\top,
\end{equation*}
with all $\beta_i\neq0$. If $\mU$ and $\mH$ have full column rank, so do $\mU\mathrm{diag}(\vbeta)$ and $\mH\mathrm{diag}(\vbeta)$. Hence $\mathrm{rank}(\Delta\mW_2)=q$, with row space equal to $\mathrm{col}(\mH)$ and column space equal to $\mathrm{col}(\mU)$.

(ii) By \eqref{eq:first}, if $\gE$ has full column rank then $\gE\,\mathrm{diag}(\vbeta)$ has a left inverse. Thus $\Delta\mW_1$ has row space $\Sp\{\vx_i:\beta_i\neq0\}$, and $[\Delta\mW_1,\ \Delta\vb_1]$ has row space $\mathrm{col}(\tilde\mX)=\Sp\{(\vx_i,1):\beta_i\neq0\}$.

\emph{Almost-sure statement.} By \cref{lem:indep-deep} the exceptional parameters are null, and the trained weights avoid them by \cref{lem:density-deep}. Taking the finite union over all possible active subsets of the fixed training set handles an active set selected by training, without conditioning on that set.
\end{proof}

Without the rank condition, only the inclusion $\mathrm{row}\subseteq\Sp\{(\vx_i,1)\}$ holds, and searching in a strictly smaller row space could exclude training points. This is why we state (ii) at anchored stationary points, and why at approximate stationarity the spectral gap of the first-layer change should be checked before restricting the search.

\subsection{\texorpdfstring{Proof of \cref{thm:zeros}}{Proof of the isolated-zero theorem}}
\label{app:proof-zeros}

\emph{Zeros.} Fix an index set $I$ of active points with $|I|=q$ and $m_1\ge q+d+1$. Let $\Omega\coloneqq(\R^d\setminus\{\vx_i\}_{i\in I})\times\R^q$ and
\begin{equation*}
E=\Big\{(\vv_1,\dots,\vv_{m_1},\vx,\vgamma):(\vx,\vgamma)\in\Omega,\ \sigma(\langle \vv_j,\xh\rangle)=\sum_{i\in I}\gamma_i\sigma(\langle \vv_j,\xh_i\rangle)\ \forall j\le m_1\Big\}.
\end{equation*}
If $\vx\notin\{\vx_i\}_{i\in I}$ and $\vh_1(\vx)\in\Sp\{\vh_1(\vx_i):i\in I\}$, some $\vgamma$ puts $(\vv,\vx,\vgamma)$ in $E$. So it suffices to show that the first-layer weights avoid the projection of $E$.

For fixed $(\vx,\vgamma)$, each neuron's defining function is $g_\mu$ with
\begin{equation*}
\mu=\delta_\vx-\sum_i\gamma_i\delta_{\vx_i}\neq0,
\end{equation*}
which is not identically zero (\cref{lem:ridge}). Its zero set has dimension at most $d$ (O4), so the fibre has dimension at most $m_1d$. By (O1)--(O2), the projection onto the first-layer weights has dimension at most
\begin{equation*}
m_1d+d+q<m_1(d+1),
\end{equation*}
and it is null (O3). The trained first-layer weights avoid this null set by \cref{lem:density-deep}. With $S=\mathrm{row}(\Delta\mW_2)=\Sp\{\vh_1(\vx_i):i\in I\}$ (\cref{prop:rank}), this gives
\begin{equation*}
Z(S)=\{\vx_i:i\in I\}.
\end{equation*}
The active features are nonzero because $\mH$ has full column rank. A zero feature vector at any other input would lie in $S$, contradicting the zero-set equality. Thus $D_S$ is defined everywhere on this almost-sure event. For $q=0$, the same incidence count excludes any zero feature vector when $m_1>d$.

\emph{Non-degeneracy.} The $q+d$ functions $\sigma(\langle \vv,\xh_l\rangle)$, $l\le q$, and $w_k\sigma'(\langle \vv,\xh_i\rangle)$, $k\le d$, are a subfamily of those in \cref{lem:hermite}, hence linearly independent. So their evaluation matrix at $m_1\ge q+d$ generic neurons has full column rank almost surely (analytic minor). Its columns are $\mH$ and $D\vh_1(\vx_i)$, so
\begin{equation*}
\mathrm{rank}[\mH,D\vh_1(\vx_i)]=q+d.
\end{equation*}
Projecting out the $q$ columns of $\mH$ gives
\begin{equation*}
\mathrm{rank}((\mI-\mPi_\mH)D\vh_1(\vx_i))=d,
\end{equation*}
which gives $s_{\mathrm{loc},i}>0$. A finite union over $i$ and over subsets of the fixed training set completes the proof. Conversely, if $m_1<q+d$ this full local rank is impossible. \qed

Restricting the search to the first-layer input span $V\coloneqq\mathrm{row}(\Delta\mW_1)$ replaces the ambient dimension $d$ by $r\coloneqq\dim\Sp\{\vx_i:\beta_i\neq0\}\le\min\{d,q\}$.

\begin{corollary}\label{cor:zeros-span}
Consider \eqref{eq:net-deep} at a fixed finite depth $L\ge3$, with fixed positive scaling factors and tensor multipliers satisfying $P_{\mW_1}=P_{\vb_1}$, under \cref{as:sigma,as:stationary} with anchored weight decay. Let $S\coloneqq\mathrm{row}(\Delta\mW_2)$, $V\coloneqq\mathrm{row}(\Delta\mW_1)$ and $r\coloneqq\dim\Sp\{\vx_i:\beta_i\neq0\}$. Almost surely on $\{m_2\ge q,\ m_1\ge q+r+1\}$:
\begin{enumerate}[label=(\roman*)]
\item $V=\Sp\{\vx_i:\beta_i\neq0\}$;
\item $\{\vx\in V:D_S(\vx)=0\}=\{\vx_i:\beta_i\neq0\}$;
\item if $r\ge1$, then for each active point $\vx_i$ and any orthonormal basis $\mU_V\in\R^{d\times r}$ of $V$,
\begin{equation*}
\sigma_{\min}\big((\mI-\mPi_S)D\vh_1(\vx_i)\mU_V\big)/\|\vh_1(\vx_i)\|>0.
\end{equation*}
\end{enumerate}
\end{corollary}
\begin{proof}
\emph{One active set.} Fix an active index set $I\subseteq\{1,\dots,n\}$ with $|I|=q$. Let $V_I\coloneqq\Sp\{\vx_i:i\in I\}$ have dimension $r_I\le\min\{d,q\}$. When $r_I\ge1$, choose an orthonormal basis $\mU_I\in\R^{d\times r_I}$ of $V_I$.

\emph{Density in reduced coordinates.} By \cref{lem:density-deep}, the first-layer weights have a joint density. The linear map
\begin{equation*}
(\vw_j,b_j)_{j\le m_1}\mapsto(\mU_I^\top\vw_j,b_j)_{j\le m_1}
\end{equation*}
is surjective, so the projected first-layer weights have a joint density on $\R^{m_1(r_I+1)}$.

\emph{Zeros and local rank.} Applying the proof of \cref{thm:zeros} to $\vz\mapsto\vh_1(\mU_I\vz)$ on $\R^{r_I}$ gives (ii) and (iii) with $V_I$ in place of $V$. The case $r_I=0$, where $V_I=\{0\}$, is handled directly.

\emph{The realised active set.} By \cref{prop:rank}(ii), $V=V_I$ almost surely when $I$ is the realised active set. Taking the union over all $2^n$ subsets $I$ gives the claim.
\end{proof}

The proof establishes $s_{\mathrm{loc},i}>0$ without a quantitative lower bound: $s_{\mathrm{loc},i}$ can be small for nearby inputs or saturated features, and in our experiments it decreases approximately as $1/d$.

Extra directions taken from a trained spectrum are not independent of the feature map, so the zero-set argument does not justify arbitrary oversized search subspaces. \Cref{alg:subspace} therefore accepts candidates against the leading $\hat q$ singular directions.

\subsection{\texorpdfstring{Proof of \cref{prop:stab}}{Proof of the stability proposition}}
\label{app:proof-stab-deep}

Throughout, $\vx_i$ is a fixed active point. Let $\mP\coloneqq\mI-\mPi_S$ and $\mP'\coloneqq\mI-\mPi_{S'}$, and define
\begin{equation*}
q(\vx;\mP')\coloneqq\frac{\|\mP'\vh_1(\vx)\|^2}{\|\vh_1(\vx)\|^2},
\end{equation*}
so that $q(\cdot;\mP')=D_{S'}$. Write
\begin{equation*}
\vh_{1,i}\coloneqq\vh_1(\vx_i),\qquad\mJ\coloneqq D\vh_1(\vx_i),\qquad s=\sigma_{\min}(\mP \mJ),
\end{equation*}
so that $s_{\mathrm{loc},i}=s/\|\vh_{1,i}\|$. We use repeatedly that
\begin{equation*}
\mP\vh_{1,i}=0\quad(\text{because }\vh_{1,i}\in S)\qquad\text{and}\qquad\|\mP'-\mP\|_2=\|\mPi_{S'}-\mPi_S\|_2=\eta.
\end{equation*}
Fix $r_0$ such that on the closed ball $B_0$ of radius $r_0$ around $\vx_i$, $\|\vh_1\|\ge h_{\min}>0$ and the first three derivatives of $\vh_1$ are bounded by $L_1,L_2,L_3$.

\emph{Step 1: strong convexity.} Consider first the exact subspace, $\mP'=\mP$. Both $\|\mP\vh_1\|^2$ and its gradient vanish at $\vx_i$, because $\mP \vh_{1,i}=0$. In the quotient rule only one term therefore survives at $\vx_i$, and
\begin{equation*}
\nabla_\vx^2q(\vx_i;\mP)=\frac{2\mJ^\top \mP \mJ}{\|\vh_{1,i}\|^2}.
\end{equation*}
By the definition of $s$ and $s_{\mathrm{loc},i}$,
\begin{equation*}
\frac{2\mJ^\top \mP \mJ}{\|\vh_{1,i}\|^2}\succeq 2s_{\mathrm{loc},i}^2\mI.
\end{equation*}
The Hessian is Lipschitz in $\vx$ and in $\mP'$, so half of this margin survives nearby: there are $r\le r_0$ and $\eta_1>0$ such that, on the ball $B$ of radius $r$ around $\vx_i$,
\begin{equation}\label{eq:stab-convex}
\nabla_\vx^2q(\vx;\mP')\succeq s_{\mathrm{loc},i}^2\mI\qquad\text{whenever }\|\mP'-\mP\|_2\le\eta_1.
\end{equation}

\emph{Step 2: existence and uniqueness.} The quotient rule gives the gradient at the centre of $B$,
\begin{equation}\label{eq:stab-g}
\vg\coloneqq\nabla_\vx q(\vx_i;\mP')=\frac{2\mJ^\top \mP'\vh_{1,i}}{\|\vh_{1,i}\|^2}-\frac{2q(\vx_i;\mP')\mJ^\top \vh_{1,i}}{\|\vh_{1,i}\|^2}.
\end{equation}
Since $\mP\vh_{1,i}=0$,
\begin{equation}\label{eq:stab-miss}
\|\mP'\vh_{1,i}\|=\|(\mP'-\mP)\vh_{1,i}\|\le\eta\|\vh_{1,i}\|.
\end{equation}
Dividing \eqref{eq:stab-miss} by $\|\vh_{1,i}\|$ gives $\miss_i\le\eta$ and $q(\vx_i;\mP')\le\eta^2$. Both terms of \eqref{eq:stab-g} are therefore controlled, and
\begin{equation*}
\|\vg\|\le C_1\eta.
\end{equation*}
By \eqref{eq:stab-convex}, $q(\cdot;\mP')$ is strongly convex on $B$ with modulus $s_{\mathrm{loc},i}^2$. A strongly convex function on $B$ whose gradient at the centre is below $s_{\mathrm{loc},i}^2r$ has a unique minimiser in $B$, within $\|\vg\|/s_{\mathrm{loc},i}^2$ of the centre. We take
\begin{equation*}
\eta_0\coloneqq\min\{\eta_1,\ s_{\mathrm{loc},i}^2r/(2C_1)\}.
\end{equation*}
Then for $\eta\le\eta_0$, $D_{S'}$ has a unique minimiser $\hat\vx_i$ in $B$, and $\|\hat\vx_i-\vx_i\|=O(\eta)$.

\emph{Step 3: first-order term.} Expand the condition $\nabla_\vx q(\hat \vx_i;\mP')=0$ around $\vx_i$. By Step 2, the displacement is $O(\eta)$, the Hessian at $(\vx_i,\mP')$ differs from that at $(\vx_i,\mP)$ by $O(\eta)$, and the second term of \eqref{eq:stab-g} is $O(\eta^2)$. Hence
\begin{equation}\label{eq:stab-first}
\hat \vx_i-\vx_i=-(\mJ^\top \mP \mJ)^{-1}\mJ^\top \mP'\vh_{1,i}+O(\eta^2).
\end{equation}
Split $\mP'\vh_{1,i}$ into its components outside and inside $S$:
\begin{equation*}
\mP'\vh_{1,i}=\mP(\mP'\vh_{1,i})+(\mI-\mP)\mP'\vh_{1,i}.
\end{equation*}
We treat the second part first. Since $\mI-\mP=\mPi_S$ and $\vh_{1,i}=\mPi_S\vh_{1,i}$,
\begin{equation*}
(\mI-\mP)\mP'\vh_{1,i}=\mPi_S\mP'\mPi_S\vh_{1,i}.
\end{equation*}
This part is second order in $\eta$. Indeed, $\mPi_S\mP'\mPi_S=(\mP'\mPi_S)^\top(\mP'\mPi_S)$ and $\mP'\mPi_S=(\mP'-\mP)\mPi_S$, so
\begin{equation}\label{eq:stab-second}
\|\mPi_S\mP'\mPi_S\|_2\le\|(\mI-\mPi_{S'})\mPi_S\|_2^2\le\eta^2.
\end{equation}
On the first part, since $\mP^2=\mP$,
\begin{equation}\label{eq:stab-pinv}
(\mJ^\top \mP \mJ)^{-1}\mJ^\top \mP=(\mP \mJ)^+,
\end{equation}
which has norm $1/s$. Substituting the split into \eqref{eq:stab-first}, the part inside $S$ contributes $O(\eta^2)$ by \eqref{eq:stab-second}, and by \eqref{eq:stab-pinv} the part outside $S$ contributes at most $\|\mP\mP'\vh_{1,i}\|/s$. Since $\|\mP\mP'\vh_{1,i}\|\le\|\mP'\vh_{1,i}\|$,
\begin{equation*}
\|\hat \vx_i-\vx_i\|\le\frac{\|\mP'\vh_{1,i}\|}{s}+C\eta^2.
\end{equation*}
Finally, $\|\mP'\vh_{1,i}\|=\miss_i\|\vh_{1,i}\|$ and $\|\vh_{1,i}\|/s=1/s_{\mathrm{loc},i}$, so
\begin{equation*}
\|\hat \vx_i-\vx_i\|\le\frac{\miss_i}{s_{\mathrm{loc},i}}+C\eta^2.
\end{equation*}
This is the claimed bound. \qed

\subsection{\texorpdfstring{Proof of \cref{thm:accept}}{Proof of the acceptance theorem}}
\label{app:proof-accept}

Write $\vpsi(\vx)\coloneqq\vh_1(\vx)/\|\vh_1(\vx)\|$, so that $D_{S'}(\vx)=\|(\mI-\mPi_{S'})\vpsi(\vx)\|^2$. Since $\vpsi(\vx_i)\in S$ at each active point,
\begin{equation*}
(\mI-\mPi_S)D\vpsi(\vx_i)=\frac{(\mI-\mPi_S)D\vh_1(\vx_i)}{\|\vh_1(\vx_i)\|},
\end{equation*}
and hence $\sigma_{\min}((\mI-\mPi_S)D\vpsi(\vx_i))=s_{\mathrm{loc},i}$.

\phantomsection\label{thm:accept-general}
\begin{acceptstatement}
Let $K\subset\R^d$ be compact and let $\vpsi=\vh_1/\|\vh_1\|$ be continuous on $K$, with
\begin{equation*}
\{\vx\in K:(\mI-\mPi_S)\vpsi(\vx)=0\}=X_+\coloneqq\{\vx_1,\dots,\vx_q\}\subseteq K
\end{equation*}
and $s_{\mathrm{loc},i}>0$ for each $i\le q$. Choose disjoint open balls $B_i\coloneqq B(\vx_i,r_i)$ such that
\begin{enumerate}[label=(\roman*)]
\item $\vpsi$ is $C^2$ on a neighbourhood of each $B_i$;
\item the second derivative of $(\mI-\mPi_S)\vpsi$ on $B_i$ is bounded by $M_i$, with $M_ir_i\le s_{\mathrm{loc},i}$.
\end{enumerate}
Let
\begin{equation*}
\gamma\coloneqq\min_{\vx\in K\setminus\cup_iB_i}\|(\mI-\mPi_S)\vpsi(\vx)\|>0,
\end{equation*}
with $\gamma=+\infty$ if $K\subseteq\cup_iB_i$. If $\|\mPi_{S'}-\mPi_S\|_2\le\eta$, $\tau\ge0$ and $\tau+\eta<\gamma$, then every $\vx\in K$ with $D_{S'}(\vx)\le\tau^2$ lies in some $B_i$ and satisfies
\begin{equation*}
\|\vx-\vx_i\|\le\frac{2(\tau+\eta)}{s_{\mathrm{loc},i}}.
\end{equation*}
\end{acceptstatement}
\begin{proof}
If $D_{S'}(\vx)\le\tau^2$, then $\|\vpsi(\vx)\|=1$ and the triangle inequality give
\begin{equation*}
\|(\mI-\mPi_S)\vpsi(\vx)\|\le\|(\mI-\mPi_{S'})\vpsi(\vx)\|+\|(\mPi_{S'}-\mPi_S)\vpsi(\vx)\|\le\tau+\eta<\gamma,
\end{equation*}
so $\vx\in B_i$ for some $i$. Writing $\vv\coloneqq\vx-\vx_i$, Taylor expansion around $(\mI-\mPi_S)\vpsi(\vx_i)=0$ with $\|\vv\|<r_i$ and $M_ir_i\le s_{\mathrm{loc},i}$ gives
\begin{equation*}
\tau+\eta\ge\|(\mI-\mPi_S)\vpsi(\vx)\|\ge s_{\mathrm{loc},i}\|\vv\|-\tfrac12M_i\|\vv\|^2\ge\tfrac12s_{\mathrm{loc},i}\|\vv\|,
\end{equation*}
which yields $\|\vx-\vx_i\|\le2(\tau+\eta)/s_{\mathrm{loc},i}$.
\end{proof}

For $q\ge1$, write the observed matrix as $\Delta\mW_2=\mA+\mE$, where
\begin{equation*}
\mA\coloneqq P_{\mW_2}c_1\sum_i\beta_i\ve_2(\vx_i)\vh_1(\vx_i)^\top
\end{equation*}
has rank $q$ (almost surely when $\vtheta$ has a density, by \cref{lem:indep-deep}), and $\mE$ collects stationarity and arithmetic error. At approximate stationarity without rounding, $\mE=(P_{\mW_2}/\lambda)\nabla_{\mW_2}\Ls$. When $\|\mE\|_2<s_q(\mA)/2$, Weyl's inequality and \cref{thm:wedin} give
\begin{equation*}
\eta=\|\mPi_{S'}-\mPi_S\|_2\le\frac{\|\mE\|_2}{s_q(\mA)-\|\mE\|_2}\le\frac{2\|\mE\|_2}{s_q(\mA)}.
\end{equation*}
Because $\gamma$, $r_i$ and $M_i$ depend on the true data, in practice $\tau$ and the input-span rank $r$ are calibrated from the observed spectrum.
\raggedbottom
\section{From two layers to deeper networks}
\label{app:depth}

This appendix extends the remaining finite-width results of \cref{sec:twolayer} (\cref{thm:short,prop:fix}) to \eqref{eq:net-deep} at a fixed depth $L\ge3$, for any positive scalings and multipliers with $P_{\mW_1}=P_{\vb_1}$ (\cref{lem:density-deep,prop:twolayer} and \cref{cor:ft}(a) already cover arbitrary depth). In the whitened variables $\vu_\iota\coloneqq\vtheta_\iota/\sqrt{P_\iota}$, preconditioned gradient flow is standard gradient flow and the penalty in \eqref{eq:objective} is isotropic.

\subsection{Training without weight decay}

In whitened variables, the short-time expansion of \cref{thm:short} applies at any depth without a common factor $s_m^2$. Exhibiting one parameter point where $\mQ$ lies outside the gradient span proves $\kappa>0$ almost surely for $m_1\ge n$ and $m_\ell\ge2$ ($\ell\ge2$).

In the NTK scaling, take equal hidden widths $m$, unit-variance Gaussian weights ($1/d$ in $\mW_1$), bounded Lipschitz $\sigma$ with bounded second derivative, and no bias terms. We combine the bound
\begin{equation*}
\kappa\le\tfrac14\|\vr^0\|_1^2\max_i\|\nabla^2_\vu f(\vx_i)\|_2^2
\end{equation*}
with two facts. First, each initial prediction is centred Gaussian with variance at most $\|\sigma\|_\infty^2$ given the hidden weights, so $\|\vr^0\|_1=\tilde O_P(1)$. Second, the per-example Hessian is $\tilde O(m^{-1/2})$ by \citet[Thm.~3.2]{liu2020linearity}. Together these give $\kappa=\tilde O(1/m)$ with high probability.

Let
\begin{equation*}
\mF(\vu)\coloneqq[\nabla_\vu f(\vx_1),\dots,\nabla_\vu f(\vx_n)],\qquad\vr\coloneqq\vy-f(\mX).
\end{equation*}
Preconditioned gradient flow on the squared loss is
\begin{equation}\label{eq:deep-flow}
\dot\vu=\mF(\vu)\vr.
\end{equation}
Let $\mP_t$ project onto the column space of $\mF$ at time $t$, and let
\begin{equation*}
\varepsilon(t)\coloneqq\frac{\|(\mI-\mP_t)\Delta\vu(t)\|^2}{\|\Delta\vu(t)\|^2}.
\end{equation*}
Whenever all multipliers $P_\iota$ are equal (including two layers, NTK and \muP{}), this agrees with the residual of \cref{sec:setup}. For unequal multipliers it is the residual in the $\mathcal P^{-1}$-weighted norm, and positivity of its leading coefficient does not depend on the metric.

\begin{proposition}\label{prop:short-deep}
Consider \eqref{eq:net-deep} at a fixed depth $L\ge3$ satisfying \cref{as:sigma}, trained without weight decay by preconditioned gradient flow on the squared loss. Let the inputs be distinct and the initial weights have a joint density. Then, almost surely, $\varepsilon(t)=\kappa t^2+O(t^3)$ as $t\downarrow0$, where
\begin{equation*}
\kappa\coloneqq\frac{\|(\mI-\mP_0)\tfrac12\mQ\|^2}{\|\Gamma_0\|^2},\qquad\Gamma_0\coloneqq\mF_0\vr^0,\qquad\mQ\coloneqq D\mF(\vu_0)[\Gamma_0]\,\vr^0.
\end{equation*}
If $m_1\ge n$ and $m_\ell\ge2$ for $2\le\ell\le L-1$, then $\kappa>0$ almost surely.
\end{proposition}

\begin{proof}
\emph{Expansion.} The proof of \cref{thm:short} in \cref{app:proof-short} uses three facts, each of which holds here:
\begin{enumerate}[label=(\roman*)]
\item the flow is $\dot\vu=s_m\mF(\vu)\vr$ with $\mF$ analytic, which holds by \eqref{eq:deep-flow} with $s_m=1$;
\item $\mF$ has constant rank near a generic initialisation, which follows from analyticity by the same minor argument;
\item $\Gamma_0\neq0$ almost surely.
\end{enumerate}
For (iii), fix the lower weights and a readout index $k$ with $h_{L-1,k}(\vx_i)\neq0$ for some $i$. Since $f$ is affine in $a_k$, the loss is a non-constant quadratic in $a_k$. So the loss is a non-constant analytic function, and its critical set is null. Hence
\begin{equation*}
\Gamma_0=-\nabla_\vu\Ltrain(\vu_0)\neq0\qquad\text{almost surely.}
\end{equation*}
The expansion and the formula for $\kappa$ then follow line by line, with $\mQ$ written directly as $D\mF(\vu_0)[\Gamma_0]\vr^0$ rather than neuron by neuron.

\emph{Reduction to one parameter value.} By the formula for $\kappa$,
\begin{equation}\label{eq:deep-kappa-pos}
\kappa>0\iff\mQ\notin\mathrm{range}\,\mF_0.
\end{equation}
Let $r_*$ be the maximal rank of $\mF$ over parameter space. Since $\vr^0$ is analytic in $\vu_0$, so is $\mQ$. Suppose that at one parameter value
\begin{equation}\label{eq:deep-witness-cond}
\mathrm{rank}\,\mF=r_*\qquad\text{and}\qquad\mQ\notin\mathrm{range}\,\mF.
\end{equation}
Then $\mathrm{rank}[\mF,\mQ]=r_*+1$ there. The sum of the squares of the $(r_*+1)$-minors of $[\mF,\mQ]$ is therefore an analytic function of $\vu_0$ that is not identically zero, and its zero set is null. Outside this set,
\begin{equation*}
\mathrm{rank}[\mF_0,\mQ]=r_*+1>\mathrm{rank}\,\mF_0,
\end{equation*}
so $\mQ\notin\mathrm{range}\,\mF_0$. By \eqref{eq:deep-kappa-pos}, $\kappa>0$ almost surely. It remains to find a parameter value satisfying \eqref{eq:deep-witness-cond}.

\emph{Two identities.} Hold $\vr$ fixed and let $g\coloneqq\sum_ir_if(\vx_i)$. Then
\begin{equation}\label{eq:deep-g}
\mF\vr=\nabla_\vu g,\qquad\mQ=\nabla^2_\vu g\,\Gamma_0=\nabla_\vu N,\qquad N(\vu)\coloneqq\tfrac12\|\nabla_\vu g\|^2.
\end{equation}

\emph{The parameter value.} Take $\mW_2=0$. Then $\vz_2=\vb_2$, and every layer above the first is constant in the input. Write $\vh\coloneqq\vh_{L-1}$, which is now a constant vector. Let $\mD_\ell$ be the diagonal matrix of $\sigma'(\vz_\ell)$. The backward signal at the second layer is
\begin{equation}\label{eq:deep-B}
\ve_2=\mB\va,\qquad\mB\coloneqq c_2\mD_2\mW_3^\top c_3\mD_3\cdots\mW_{L-1}^\top c_{L-1}\mD_{L-1},
\end{equation}
with $\mB=c_2\mD_2$ for $L=3$.

\emph{The upper layers.} Since $\sigma$ is analytic and not constant, the zeros of $\sigma$ and of $\sigma'$ are isolated. Fix $t\in\R$ with $\sigma(t)\neq0$ and $\sigma'(t)\neq0$. For $3\le\ell\le L-1$, let $\mW_\ell$ have entries $1$ at $(1,1)$ and $(2,2)$ and zeros elsewhere, which needs $m_\ell\ge2$. Choose the biases of layers $2,\dots,L-1$ so that every preactivation in these layers equals $t$. This is possible because these preactivations do not depend on the input. Then
\begin{equation*}
\mD_\ell=\sigma'(t)\mI\quad(2\le\ell\le L-1),\qquad\vh=\sigma(t)\vone\neq0.
\end{equation*}
By \eqref{eq:deep-B}, $\mB$ is a non-zero multiple of $\mW_3^\top\cdots\mW_{L-1}^\top$, whose $(1,1)$ and $(2,2)$ entries are its only non-zero entries. For $L=3$, $\mB=c_2\sigma'(t)\mI$. In both cases, using $m_2\ge2$,
\begin{equation*}
\mathrm{rank}\,\mB\ge2.
\end{equation*}

\emph{Rank of $\mF$.} The first-layer blocks of $\mF$ vanish, because $\ve_1$ is proportional to $\mW_2^\top\ve_2$. By \eqref{eq:deep-B}, the $\mW_2$ block of column $i$ is
\begin{equation*}
\sqrt{P_{\mW_2}}\,c_1(\mB\va)\,\vh_1(\vx_i)^\top.
\end{equation*}
For $m_1\ge n$, choose first-layer weights for which $\vh_1(\vx_1),\dots,\vh_1(\vx_n)$ are linearly independent, which is possible by \cref{lem:ridge}. If $\mB\va\neq0$, these blocks are linearly independent. Hence
\begin{equation*}
\mathrm{rank}\,\mF=n=r_*.
\end{equation*}

\emph{The function $N$.} The first-layer block of $\nabla_\vu g$ has $\mW_2^\top$ as a factor. So it vanishes at $\mW_2=0$, together with its derivative in $\va$. The readout block does not depend on $\va$. Every other block is linear in $\va$, because all backward signals are. Hence
\begin{equation}\label{eq:deep-N}
N=\tfrac12\va^\top\mM\va+\text{const},\qquad\mM\succeq0.
\end{equation}
By \eqref{eq:deep-B}, the $\mW_2$ block alone gives
\begin{equation*}
\mM\succeq P_{\mW_2}c_1^2\,\Big\|\sum_ir_i\vh_1(\vx_i)\Big\|^2\,\mB^\top\mB.
\end{equation*}
If $\vr\neq0$, the linear independence above gives $\sum_ir_i\vh_1(\vx_i)\neq0$. Hence $\mathrm{rank}\,\mM\ge2$.

\emph{Readout blocks.} By \eqref{eq:deep-g} and \eqref{eq:deep-N}, and since $\vh$ is constant,
\begin{equation}\label{eq:deep-readout}
[\mQ]_\va=\sqrt{P_\va}\,\mM\va,\qquad[\mF\vgamma]_\va=\sqrt{P_\va}\,c_{L-1}\Big(\sum_i\gamma_i\Big)\vh\in\Sp\{\vh\}\quad\text{for every }\vgamma.
\end{equation}
By \eqref{eq:deep-readout}, \eqref{eq:deep-witness-cond} holds whenever $\mB\va\neq0$ and $\mM\va\notin\Sp\{\vh\}$.

\emph{Choice of $\va$ when $\vy\neq0$.} Choose $\va\perp\vh$. Then $f\equiv0$ on the inputs, so $\vr=\vy$, and $\mM$ is computed at $\vr=\vy\neq0$. Suppose that $\mM\va\in\Sp\{\vh\}$ for every $\va\perp\vh$. Then
\begin{equation*}
\va^\top\mM\va=0\qquad\text{for every }\va\perp\vh.
\end{equation*}
Since $\mM\succeq0$, this gives $\mM\va=0$ for every $\va\perp\vh$, so $\mathrm{rank}\,\mM\le1$, a contradiction. The set of $\va\perp\vh$ with $\mM\va\notin\Sp\{\vh\}$ is therefore open and non-empty in $\vh^\perp$. The set of $\va\perp\vh$ with $\mB\va=0$ is a proper subspace of $\vh^\perp$, because $\mathrm{rank}\,\mB\ge2$. So some $\va\perp\vh$ satisfies both conditions.

\emph{Choice of $\va$ when $\vy=0$.} Then
\begin{equation*}
\vr=-c_{L-1}(\va^\top\vh)\vone.
\end{equation*}
Since $N$ is quadratic in $\vr$,
\begin{equation*}
\mM=c_{L-1}^2(\va^\top\vh)^2\mM_1,
\end{equation*}
where $\mM_1$ is computed at $\vr=\vone$ and does not depend on $\va$. On the open set $\{\va:\va^\top\vh\neq0\}$, the condition $\mM\va\notin\Sp\{\vh\}$ is equivalent to $\mM_1\va\notin\Sp\{\vh\}$. If this failed on that open set, it would fail everywhere by continuity, and $\mathrm{rank}\,\mM_1\le1$. This contradicts $\mathrm{rank}\,\mM_1\ge2$. As before, some $\va$ in this set also satisfies $\mB\va\neq0$.

In both cases \eqref{eq:deep-witness-cond} holds at the chosen parameter value.
\end{proof}

\subsection{Standard weight decay and duplicated neurons}

The proof of \cref{prop:fix}(ii) uses that duplicated neurons give equal stationarity equations for every candidate. At depth this holds layer by layer, and the count $K(d+2)$ becomes the sum over layers in \eqref{eq:deep-M} below.

Call two neurons of hidden layer $\ell$ duplicates if they have equal incoming weights, bias and outgoing weights, and let $K_\ell$ be the number of distinct neurons in layer $\ell$. When $\sigma$ is odd, neurons are counted up to the sign symmetry that negates all three, and the zero neuron is omitted. Let $K_0\coloneqq d$ and
\begin{equation}\label{eq:deep-M}
M\coloneqq\sum_{\ell=1}^{L-1}K_\ell(K_{\ell-1}+1)+K_{L-1}.
\end{equation}
For two layers, $M=K(d+2)$.

\begin{proposition}\label{prop:fix-deep}
Consider \eqref{eq:net-deep} at a fixed depth $L\ge3$ satisfying \cref{as:sigma} with distinct inputs $\vx_1,\dots,\vx_n$. Let $\vtheta$ be a stationary point of \eqref{eq:objective} for a fixed reference $\bar\vtheta$ and $\lambda>0$, and let $K_\ell$ and $M$ be as in \eqref{eq:deep-M}.
\begin{enumerate}[label=(\roman*)]
\item The Jacobian of \eqref{eq:stat-deep} with respect to $(\hat\mX,\hat\vbeta)$ at $(\mX,\vbeta)$ has a null space of dimension at least $n(d+1)-M$.
\item For the squared loss, suppose that $n(d+1)>M$ and that the Jacobian of the map from $(\hat\mX,\hat\vbeta)$ to the $M$ reduced components of \eqref{eq:deep-M} has full row rank. Then the real-labelled datasets in a neighbourhood of $(\mX,\vy)$ for which $\vtheta$ is stationary form a manifold of dimension $n(d+1)-M$.
\end{enumerate}
\end{proposition}

\begin{proof}
Let neurons $k$ and $k'$ of layer $\ell$ be duplicates. Then, at every input,
\begin{equation*}
z_{\ell,k}=z_{\ell,k'},\qquad h_{\ell,k}=h_{\ell,k'},\qquad e_{\ell,k}=e_{\ell,k'}.
\end{equation*}
The last equality holds because the backward signal of a neuron depends only on its own preactivation, its outgoing weights and the signals of the layer above. If $\sigma$ is odd and $k'$ is the negative of $k$, then
\begin{equation*}
h_{\ell,k'}=-h_{\ell,k},\qquad e_{\ell,k'}=-e_{\ell,k},
\end{equation*}
since $\sigma'$ is even. The gradient entries are
\begin{equation*}
\frac{\partial f}{\partial(\mW_\ell)_{kj}}=c_{\ell-1}e_{\ell,k}h_{\ell-1,j},\qquad\frac{\partial f}{\partial(\vb_\ell)_k}=e_{\ell,k},\qquad\frac{\partial f}{\partial a_k}=c_{L-1}h_{L-1,k},
\end{equation*}
with $h_{0,j}$ the input coordinates. As functions of a candidate input, and up to sign, they take at most $K_\ell K_{\ell-1}$, $K_\ell$ and $K_{L-1}$ distinct values, respectively. When $\sigma$ is odd, the zero neuron contributes only zeros. So the map from candidate inputs and coefficients ($n(d+1)$ numbers) to $\sum_p\hat\beta_p\mathcal P\nabla f(\hat\vx_p)$ factors through the $M$ numbers of \eqref{eq:deep-M}. Its Jacobian therefore has rank at most $M$. The manifold statement follows as in the proof of \cref{prop:fix}(ii), with labels
\begin{equation*}
\hat y_l=f_\vtheta(\hat\vx_l)+\lambda\hat\beta_l.\qedhere
\end{equation*}
\end{proof}

\Cref{cor:ft}(b) extends in the same way. Suppose fine-tuning starts at an anchor with $N_\ell$ distinct neurons in layer $\ell$, counted without the sign symmetry, and treats identical neurons identically. Neurons with equal anchors then stay equal. Neurons with different anchors end different, because the stationarity equation of a neuron in layer $\ell$ expresses its anchor through its own weights and quantities shared by the layer. Hence $K_\ell\le N_\ell$, and the null-space bound holds with $M$ computed from the $N_\ell$.

The width-independent neuron bound of \cref{prop:fix}(i) extends to the first layer of a deep network. Let $\bar\vtheta=0$, write $\vc_j$ for the $j$th column of $\mW_2$, and let
\begin{equation*}
\vzeta_i\coloneqq P_{\mW_2}c_1\beta_i\ve_2(\vx_i).
\end{equation*}
The $\mW_2$ block of \eqref{eq:stat-deep} gives
\begin{equation}\label{eq:deep-cj}
\vc_j=\sum_i\vzeta_i\,\sigma(\langle\vv_j,\xh_i\rangle).
\end{equation}
The first-layer block gives
\begin{equation*}
\vv_j=\frac{P_{\mW_1}}{P_{\mW_2}}\sum_i\langle\vc_j,\vzeta_i\rangle\,\sigma'(\langle\vv_j,\xh_i\rangle)\,\xh_i.
\end{equation*}
Substituting \eqref{eq:deep-cj} shows that $\vv_j$ is a critical point of
\begin{equation*}
H(\vv)\coloneqq\tfrac12\|\vv\|^2-\frac{P_{\mW_1}}{2P_{\mW_2}}\sum_{i,i'}\langle\vzeta_i,\vzeta_{i'}\rangle\,\sigma(\langle\vv,\xh_i\rangle)\,\sigma(\langle\vv,\xh_{i'}\rangle).
\end{equation*}
This family is indexed by the Gram matrix of the $\vzeta_i$, the inputs and the ratio $P_{\mW_1}/P_{\mW_2}$, none of which has a dimension depending on the widths. Suppose the occupied critical points of $H$ are non-degenerate. Then uniform finiteness, as in the proof of \cref{prop:fix}(i), bounds the number of distinct $\vv_j$ by a constant depending only on $n$, $d$ and $\sigma$. By \eqref{eq:deep-cj}, $\vc_j$ is a function of $\vv_j$, so the same bound holds for the first-layer neurons. In deeper layers the inputs $\vh_{\ell-1}(\vx_i)$ depend on the lower weights, and we do not have a width-independent bound there.

\section{Experimental details}
\label{app:details}

Code to train the networks and run the attacks, with the configuration of every reported experiment, will be made publicly available upon acceptance.

\paragraph{CIFAR-10 experiments (\cref{sec:experiments}).}
Images have $d=3072$ and are centred by the mean of the public images, and errors are computed in these centred pixels. Labels are $\pm1$ for vehicles against animals. Held-out utility is measured by balanced accuracy on the 5,000 private-class test images (2,000 vehicles, 3,000 animals). Five seeds fix the private sample, initialisation and attack starts.
\begin{itemize}
\item \emph{Starting points.} Fine-tuned networks start from the random initialisation trained on 5,000 public images of classes 0--4 by minibatch SGD (batch size 100, heavy-ball momentum $\gamma=0.9$, $\eta=5\times10^{-4}$ on the mean loss) until the public loss reaches 0.05, or for at most 3,000 epochs. The CIFAR-10 NTK anchors reach this limit, at public loss 0.05--0.094 and public accuracy 0.97--0.99. \Cref{app:cifar-deep} also tests a weight-decayed SGD public anchor ($\lambda_{\mathrm{pre}}=10^{-3}$, batch size 100, cosine schedule).
\item \emph{Training.} Full-batch runs follow the gradient-descent protocol under \emph{Training} below, with $\lambda=0.1$ unless stated. Unregularised runs are attacked both at their anchored partner's stopping step and at $T$, which give the same results. At $\lambda=0.1$, weight-decayed runs reach $\varepsilon\le10^{-8}$ except the following, which stop at $T$:
\begin{itemize}
\item standard-decay NTK runs ($\varepsilon$ between $1.9\times10^{-7}$ and $2.7\times10^{-6}$);
\item three-layer runs from initialisation (between $2.6\times10^{-8}$ and $1.6\times10^{-5}$), and two two-layer runs from initialisation at $n\ge50$ (at most $8.9\times10^{-8}$);
\item two fine-tuned three-layer runs at $n=100$ trained at $\eta=10^{-4}$ (about $1.3\times10^{-5}$).
\end{itemize}
Most runs at $\lambda\le10^{-2}$ also stop at $T$ (\cref{tab:utility-lam}).
\item \emph{Attacks.} Two-layer blind attacks run variable projection with $k=2n$ candidates restricted to $\mathrm{row}(\Delta\mW_1)$ and eight starts. The restart with the lowest objective \eqref{eq:attack} is kept, so the selection does not use the true data. Near-truth attacks start at $1\%$ perturbation ($5\%,10\%,25\%,50\%$ in \cref{tab:radii}). Three-layer attacks use \cref{alg:subspace}. They are compared with matched-parameter two-layer networks ($m=1365$) and with joint optimisation of \eqref{eq:attack} inside $\mathrm{row}(\Delta\mW_1)$ under two budgets: matched wall-clock time to \cref{alg:subspace} on the same device, and the matched iteration budget of eight restarts of up to $10{,}000$ L-BFGS iterations.
\end{itemize}

\paragraph{Networks.}
Two-layer networks follow \eqref{eq:net} and three-layer networks the case $L=3$ of \eqref{eq:net-deep}, with tanh activations, biases and a scalar output. Initial weights are independent and identical in both regimes: output weights $\gN(0,1)$, first-layer weights $\gN(0,\mI/d)$, biases $\gN(0,1)$, and second-layer weights $\gN(0,1)$. For two-layer networks this initialisation is i.i.d.\ across neurons, symmetric in the output weight, has finite moments of all orders and has a joint density.

Under feature learning each tensor's step is multiplied by $P_\iota$ and its penalty divided by $P_\iota$ (\cref{sec:setup,sec:experiments}). Equivalently, we optimise in the whitened variables $\vu_\iota=\vtheta_\iota/\sqrt{P_\iota}$ with a single step size and an isotropic penalty on $\Delta\vu_\iota=(\vtheta_\iota-\bar\vtheta_\iota)/\sqrt{P_\iota}$.

A three-layer network has
\begin{equation*}
N_{3L}=m_1(d+1)+m_1m_2+2m_2
\end{equation*}
parameters. Its nominal matched two-layer width is $N_{3L}/(d+2)$, and the integer width $m_{2L}$ gives an approximate parameter match.

\paragraph{Data.}
\begin{itemize}
\item \emph{Synthetic:} inputs uniform on the unit sphere in $\R^d$, labels $y=\tanh(3\veta^\top \vx)+0.05\,\xi$ with $\veta$ uniform on the sphere and $\xi$ standard normal.
\item \emph{Images:} MNIST \citep{lecun1998gradient} at full resolution ($d=784$) and projected on 50 principal components fitted on public images (MNIST-50). A model is pretrained on 5,000 public images of classes 0--4 by minibatch SGD, as for CIFAR-10, and serves as the anchor. It is then fine-tuned on $n$ private images of classes 5--9 with binary labels.
\end{itemize}

\paragraph{Training.}
We use the summed half-squared loss $\sum_i\tfrac12(f_\vtheta(\vx_i)-y_i)^2$ unless stated. The same gradient-descent protocol is used across \cref{app:twolayer,app:results,app:precision-results,app:ablations}.
\begin{itemize}
\item \emph{Optimiser.} All full-batch runs use gradient descent in whitened variables with heavy-ball momentum ($\gamma=0.9$). The fixed step size is $\eta=10^{-4}$ in two fine-tuned three-layer CIFAR-10 runs at $n=100$ and $\eta=5\times10^{-4}$ in the other runs. Unregularised runs train for $T=3\times10^{5}$ steps.
\item \emph{Stopping.} Float64 weight-decayed runs stop at $\varepsilon\le10^{-8}$, after $T=3\times10^{5}$ steps, or after 8 hours of training. The time limit stops the MNIST-50 runs at $m=32768$ with anchored feature learning and without weight decay in both regimes (\cref{app:twolayer}), three of the five three-layer MNIST NTK runs at $m=2048$ with standard decay, and the matched two-layer synthetic runs at $m=88{,}491$ with $n=50$ and $100$ (plus one seed at $m=5739$, $n=200$; \cref{app:id-vs-search}). Float32 runs stop once $\varepsilon$ has not improved by 1\% over $20{,}000$ steps after the labels are fitted, or after $T$ steps.
\item \emph{Single precision.} Single-precision training keeps parameters, the reference, arithmetic and velocity state in float32. The exception is the $\Delta$-parametrised diagnostic control of \cref{app:single}, which stores $\Delta\vtheta=\vtheta-\vtheta_0$ in float32.
\item \emph{Ablations (\cref{app:ablations}).} The $\lambda\in\{10^{-3},10^{-2},10^{-1},1\}$ sweep uses a fixed budget of $3\times10^{5}$ momentum steps, stopping early if $\varepsilon\le10^{-8}$. Logistic-loss runs minimise $\sum_i\log(1+e^{-y_if_\vtheta(\vx_i)})$ with $\lambda=0.1$. Minibatch SGD runs use batch size $B=5$ or $10$ for $2\times10^{5}$ steps with heavy-ball momentum ($\gamma=0.9$), stopping early if $\varepsilon\le10^{-8}$. The step size is $\eta_0=2\times10^{-4}$ for two layers and $10^{-4}$ for three layers, either held constant or cosine-decayed to $0.01\eta_0$.
\end{itemize}

\paragraph{Data-span coordinates for float64 training.}
For $n<d$, float64 runs train the first layer in an orthonormal basis of the input span. Let $\mV_{\mX}\in\R^{d\times r}$ have orthonormal columns that span $\Sp\{\vx_i:i\le n\}$, so that $r=n$ for our data. Every first-layer gradient of $\Ltrain$ is a sum of outer products with the training inputs $\vx_i^\top$, so its rows lie in $\mathrm{col}(\mV_{\mX})$. We therefore write
\begin{equation*}
\mW_1=\widetilde\mW_1\mV_{\mX}^\top+\omega\,\mW_{1,0}(\mI-\mV_{\mX}\mV_{\mX}^\top),
\end{equation*}
train $\widetilde\mW_1\in\R^{m_1\times r}$ as the first-layer weights of a network with inputs $\mV_{\mX}^\top\vx_i$, and track the scalar $\omega$.
\begin{itemize}
\item \emph{Out-of-span part.} With anchored weight decay and without weight decay this part receives no update, so $\omega=1$. With standard weight decay its only gradient is the penalty $\lambda\omega$, and $\omega$ follows the same heavy-ball recursion as the other parameters.
\item \emph{Exactness.} Gradient descent, heavy-ball momentum and minibatch SGD with one multiplier $P_\iota$ per tensor act on these coordinates exactly as on $\mW_1$, so in exact arithmetic the iterates equal those of training in $\R^d$. Entrywise adaptive methods such as AdamW would not preserve this (\cref{prop:twolayer}).
\item \emph{Which runs.} All float64 runs on CIFAR-10 and MNIST, MNIST-50 runs with $n<50$ and synthetic runs with $d\in\{50,200,784\}$ use these coordinates. Float64 runs with $n\ge d$, the runs of \cref{fig:wd}, and every float32 run train in $\R^d$.
\item \emph{Residuals and diagnostics.} We compute $\varepsilon$ and $\rho$ on the full model rebuilt in $\R^d$, and near-truth attacks run in the full input space. The Jacobian diagnostics of image runs are computed in span coordinates, so they measure local identifiability within the input span.
\item \emph{The attacker's span.} In float64 runs the blind and second-layer searches use $\mathrm{col}(\mV_{\mX})$, which equals $\mathrm{row}(\Delta\mW_1)$ when $\Delta\mW_1\mV_{\mX}$ has rank $r$ (\cref{prop:rank}(ii)). Float32 runs instead use the leading $\min\{n,d\}$ right singular vectors of $\Delta\mW_1$. Under standard weight decay, $\Delta\mW_1=\mW_1$ also contains the decaying term $\omega\,\mW_{1,0}(\mI-\mV_{\mX}\mV_{\mX}^\top)$, so $\mathrm{col}(\mV_{\mX})$ is not determined exactly by the released weights. Blind recovery under standard weight decay is nonetheless 0 in every run.
\end{itemize}

\paragraph{Attacks.}
\begin{itemize}
\item \emph{Stationarity attack.} We minimise \eqref{eq:attack}, normalised by $\|\vtheta-\thref\|^2$, in whitened variables. The coefficients $\hat\vbeta$ are eliminated at every step by variable projection \citep{golub1973differentiation,iurada2026law,tansley2026efficient}, and only $\hat\mX$ is optimised, by L-BFGS. We use $k=2n$ candidates restricted to $\mathrm{row}(\Delta\mW_1)$ \citep{tansley2026efficient}, with starts at the data scale, and keep the restart with the lowest normalised objective \eqref{eq:attack}. Two-layer blind attacks ($k=2n$, and $k=n$ for output-only attacks in \cref{fig:wd}) run $R=8$ restarts of at most $10{,}000$ float64 L-BFGS iterations each. Near-truth attacks (at $1\%$ and at each radius in \cref{tab:radii}) run one start of at most $10{,}000$ float64 L-BFGS iterations in the full input space.
\item \emph{Second-layer attack} (\cref{alg:subspace}). Singular vectors come from a full SVD of $\Delta\mW_2$ in float64.

\emph{Rank.} Since $n$ is known under our threat model, we set $\hat q=\min\{n,m_1-1\}$, so $\hat q=n$ whenever $m_1>n$. All examples are strictly active at finite weights for the logistic loss, and almost surely active at exact anchored stationary points for the squared loss. A log-gap search over $j\le n$ is needed only when points may be inactive.

\emph{Search.} Each start runs up to $1{,}000$ L-BFGS iterations on $D_{S_{k_S}}$ with analytic gradients, and candidates closer than $10^{-3}$ (relative) are merged.

\emph{Acceptance.} Write $\mQ_{\hat q},\mZ_{\hat q}$ for the leading $\hat q$ left and right singular vectors of $\Delta\mW_2$, with $Q_{\hat q}=\Sp(\mQ_{\hat q})$ and $S_{\hat q}=\Sp(\mZ_{\hat q})$, and let $\mB(\vx)\coloneqq\ve_2(\vx)\vh_1(\vx)^\top$. A candidate is accepted if
\begin{equation*}
\|\mB(\vx)\|>0,\qquad D_{S_{\hat q}}(\vx)\le\tau^2\qquad\text{and}\qquad\frac{\|\mB(\vx)-\mPi_{Q_{\hat q}}\mB(\vx)\mPi_{S_{\hat q}}\|}{\|\mB(\vx)\|}<\tau_{\mathrm{sup}},
\end{equation*}
with $\tau_{\mathrm{sup}}=10^{-3}$ (\cref{prop:rank}(i)). Because $\mB(\vx)$ has rank one and $\mM\mapsto\mPi_{Q_{\hat q}}\mM\mPi_{S_{\hat q}}$ is an orthogonal projection,
\[
\frac{\|\mB(\vx)-\mPi_{Q_{\hat q}}\mB(\vx)\mPi_{S_{\hat q}}\|^2}{\|\mB(\vx)\|^2}
= D_{S_{\hat q}}(\vx) + \bigl(1-D_{S_{\hat q}}(\vx)\bigr)\frac{\|(\mI-\mPi_{Q_{\hat q}})\ve_2(\vx)\|^2}{\|\ve_2(\vx)\|^2} \ge D_{S_{\hat q}}(\vx),
\]
so the support check tests both $\mathrm{row}(\Delta\mW_2)$ and $\mathrm{col}(\Delta\mW_2)$ and enforces $D_{S_{\hat q}}(\vx)<\tau_{\mathrm{sup}}^2=10^{-6}$.
\item \emph{Continuation and refinement.} Starting from $k_S=\hat q$, $k_S$ grows in steps of $\floor{n/4}$ up to $\min(\floor{0.6\,m_1}-r,2n)$. Each step uses $\min(4000,\max(200,20k_S))$ starts, and accepted points are kept fixed. The acceptance tolerance is
\begin{equation*}
\tau^2=\max\big(10^{-8},\,100(s_{\hat q+1}/s_{\hat q})^2\big),
\end{equation*}
and accepted candidates must differ by at least 5\% (relative). The remaining pooled candidates are ranked by $D_{S_{\hat q}}$. The top $4n$ seed a joint refinement of the unaccepted slots with \eqref{eq:attack} ($R=8$ restarts of at most $10{,}000$ float64 L-BFGS iterations), keeping accepted candidates fixed.
\item \emph{Precision of the attacker.} The $D_{S}$ searches of \cref{alg:subspace} run batched L-BFGS in float32 and refine every candidate with $10^{-6}\le D_S<10^{-3}$ by 200 float64 iterations. All other searches run L-BFGS in float64 on up-cast weights, and all reported objectives, residuals and errors are computed in float64.
\end{itemize}
\paragraph{Metrics and diagnostics.}
\emph{Recovery.} Recovery measures coverage: a training point is recovered if some returned candidate lies within relative $L_2$ distance $0.05$. For images, the recovered images have SSIM at least $0.9$ in the reported runs. For the second-layer attack we also report the precision of accepted candidates.

\emph{Local identifiability.} We use two diagnostics. First, the attack started at the true data perturbed by 1\% must return. Second, the smallest singular value of the column-normalised Jacobian of the stacked candidate measurement map in \eqref{eq:attack} at $(\mX,\vbeta)$ must be well above zero. It is computed when the Jacobian has at most 25,500 columns. The nullity counts singular values below $10^{-6}$ times the largest.

\emph{Stopping residual.} In whitened variables $\vu_\iota\coloneqq\vtheta_\iota/\sqrt{P_\iota}$, with $\Delta\vu_\iota\coloneqq(\vtheta_\iota-\bar\vtheta_\iota)/\sqrt{P_\iota}$, we stop on $\varepsilon$ rather than on the relative stationarity residual
\begin{equation*}
\rho\coloneqq\frac{\|\frac1\lambda\nabla_\vu\Ls\|}{\|\Delta\vu\|},
\end{equation*}
which reduces to the definition in \cref{app:tools} for two layers. Since
\begin{equation*}
\tfrac1\lambda\nabla_\vu\Ls=\Delta\vu-\sum_i\beta_i\nabla_\vu f_\vtheta(\vx_i)
\end{equation*}
differs from $\Delta\vu$ by a vector in the gradient span, $\rho^2\ge\varepsilon$ always. In every weight-decayed CIFAR-10 network of \cref{sec:experiments,app:cifar-deep}, $\rho^2$ and $\varepsilon$ agree to within 0.2\%, so $\varepsilon\le10^{-8}$ gives $\rho\approx10^{-4}$ (at most $\sqrt{1.002}\times10^{-4}$).

\emph{Neuron counts.} Distinct neurons are counted by greedy clustering of normalised neuron vectors at cosine similarity $0.9999$, ignoring neurons with less than 1\% of the largest norm.

\paragraph{Compute.}
Small-scale experiments ran on single CPU cores in double precision, a few hundred core-hours in total. Larger jobs ran on shared GPU servers (NVIDIA H100 and RTX~3090~Ti) or on CPU servers. The experiments of \cref{sec:experiments,app:twolayer,app:results,app:precision-results,app:ablations} took approximately 1,000 single-core hours of training, 500 hours of attacks at the main checkpoints and 800 hours across all checkpoints.

\section{Two-layer experiments}
\label{app:twolayer}

The small-scale experiments use tanh with biases, the squared loss, three seeds and float64 training to numerical stationarity, on synthetic points on the sphere with $d\le20$ unless stated. At short times without weight decay, the measured ratio $\varepsilon/(s_mt)^2$ agrees with the computed $\kappa_m$ within a few percent under gradient flow in both regimes.

\subsection{Collapse, local conditioning and search}

\begin{figure}[H]
\centering
\includegraphics[width=\textwidth]{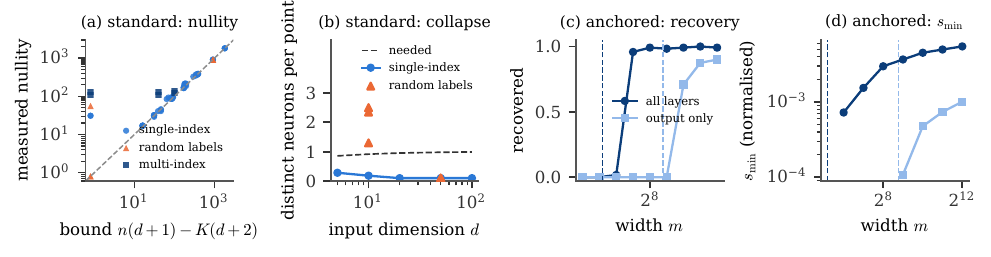}
\caption{Standard and anchored weight decay under feature learning. (a,b) With standard decay ($\lambda=0.1$), the numerical Jacobian nullity is at least $n(d+1)-K(d+2)$, and with single-index labels the distinct-neuron counts remain below the count needed for uniqueness. (c,d) With anchoring ($n=40$, $d=10$), recovery and the smallest column-normalised Jacobian singular value increase above the local equation counts (dashed: $m(d+2)=n(d+1)$ for all parameters, $m=n(d+1)$ for the output weights).}
\label{fig:wd}
\end{figure}

Across 75 standard-decayed networks ($\lambda=0.1$, $d\le100$, $n\le40$, three seeds), 62 reach $\varepsilon\le10^{-8}$ within $T=3\times10^{5}$ steps. The numerical nullity is at least the lower bound $n(d+1)-K(d+2)$ of \cref{prop:fix}, up to $5\%$ of $n(d+1)$, in 74 networks, and agrees with it within $\pm5\%$ of $n(d+1)$ in 52. Blind recovery is $0.00$ in every run.

With single-index labels ($n=20$, $m=2000$), the number of distinct neurons falls from 4--8 at $d=5$ to 2 for $d\ge20$. Multi-index and random labels at $d=10$ leave 10--50 distinct neurons, and random labels at $d=50$ leave 2. Blind restarts fit the equations to a normalised objective of at most $6\times10^{-8}$ (median $5\times10^{-9}$) at datasets far from the true inputs. The counts use numerical clustering and rank tolerances (\cref{app:details}), so near-duplicates need not imply exact non-identifiability.

Using all parameter blocks suggests $m(d+2)\ge n(d+1)$ ($m\ge37$ here), whereas the output-weight equations alone have the proved local threshold $m\ge n(d+1)=440$ (\cref{prop:localread}). Anchored recovery rises from 0.02 at $m=64$ to 0.97 at $m=128$, and recovery from the output weights alone rises from 0.00 at $m=512$ to 0.61 at $m=1024$ and 0.87 at $m=2048$ (\cref{fig:wd}c). Above these widths, the smallest column-normalised singular value grows slowly with width, from $1.5\times10^{-3}$ at $m=128$ to $5.5\times10^{-3}$ at $m=4096$ (\cref{fig:wd}d).

At larger scale, we train on MNIST-50 ($n=100$, $m\in\{2048,8192,32768\}$, $\lambda=0.01$, with standard weight decay run at $m=2048,8192$). Feature-learning and standard-NTK runs stop at $T=3\times10^{5}$ with $\varepsilon\in[2.6\times10^{-4},1.3\times10^{-3}]$, except at $m=32768$ where anchored feature learning and unregularised runs hit the 8-hour limit.
\begin{itemize}
\item \emph{Standard weight decay.} The networks retain hundreds of distinct neurons ($K=531,1186$ under feature learning and $202,349$ in NTK). Under feature learning, $\smin=1.6\text{--}1.9\times10^{-2}$ and near-truth recovery is $0.47,0.61$. In NTK, $\smin=3.2\text{--}5.7\times10^{-4}$ and near-truth recovery is $0.00,0.00$. Blind recovery is 0 in both regimes.
\item \emph{Anchored weight decay} ($m=2048,8192,32768$). All $m$ neurons stay distinct, with $\smin\ge7.2\times10^{-2}$ (FL) and $\ge3.3\times10^{-2}$ (NTK). The global bound of \cref{thm:full}(i) at $k=2n$ holds at $m=32768$. Near-truth recovery is $0.90\text{--}0.94$ (FL) and $1.00$ (NTK, $\varepsilon\le6\times10^{-8}$). Blind attacks recover $0.82,0.84,0.85$ (FL) and $0.97,0.98,0.98$ (NTK).
\item \emph{No weight decay} ($m=2048,8192,32768$). Feature-learning networks yield 0 blind recovery, whereas NTK blind recovery rises with width, as $0.23$, $0.68$ and $0.88$.
\end{itemize}
The precision comparison is in \cref{app:precision-results}.

\subsection{CIFAR-10: starting point, regime and procedure}
\label{app:cifar}

\Cref{tab:cifar} gives the two-layer results behind \cref{fig:residual,fig:images} at $m=2^{12}$, for both starting points. Across widths $m\in\{2^{10},2^{12},2^{14}\}$, blind recovery (fine-tuned\,/\,from initialisation) is:
\begin{itemize}
\item $0.99\,/\,0.90$, $1.00\,/\,0.95$ and $1.00\,/\,0.87$ for anchored feature learning;
\item $1.00\,/\,1.00$, $1.00\,/\,0.99$ and $1.00\,/\,1.00$ for anchored NTK;
\item $0$ for standard decay and unregularised feature learning at every width;
\item $0.01\,/\,0.00$, $0.20\,/\,0.00$ and $0.53\,/\,0.10$ for unregularised NTK, rising with width.
\end{itemize}
Without weight decay, no feature-learning reconstruction meets the 5\% relative-error criterion or has SSIM at least 0.9, from either starting point, although fine-tuning gives a smaller relative first-layer change (0.22 vs.\ 1.08).

\begin{table}[H]
\centering\footnotesize
\setlength{\tabcolsep}{2.0pt}
\caption{Two layers, CIFAR-10, $n=20$, $m=2^{12}$; mean over five seeds, fine-tuned\,/\,from initialisation (geometric mean for $\varepsilon$). Blind, near: median relative error of the blind attack and of the $1\%$ near-truth attack; returned: fraction ending below $0.5\%$. SSIM: fraction $\ge0.9$. Kernel: relative tangent-kernel change. Standard NTK stops at $T=3\times10^{5}$ before reaching $\varepsilon\le10^{-8}$. Without weight decay, values are at $T$.}
\label{tab:cifar}
\begin{tabular}{@{}llccccccc@{}}
\toprule
proc. & reg. & $\varepsilon$ & rec. & blind & near & ret. & SSIM$\ge$0.9 & kernel\\
\midrule
anch. & FL & $5.5/8.0{\times}10^{-9}$ & 1.00/0.95 & $0.54/7.4{\times}10^{-5}$ & $2.6/7.1{\times}10^{-5}$ & 1.00/1.00 & 1.00/0.99 & 0.19/0.71\\
anch. & NTK & $9.4/9.5{\times}10^{-9}$ & 1.00/0.99 & $0.83/2.2{\times}10^{-4}$ & $0.87/1.4{\times}10^{-4}$ & 1.00/0.99 & 1.00/0.99 & .006/.007\\
std. & FL & $9.3/9.5{\times}10^{-9}$ & 0/0 & 0.9/0.9 & .041/.040 & 0/0 & 0/0 & 0.98/0.88\\
std. & NTK & $1.8/1.9{\times}10^{-6}$ & 0/0 & 1.2/1.3 & .15/.11 & 0/0 & 0/0 & 0.99/0.99\\
none & FL & 1.0/0.7 & 0/0 & 0.9/0.9 & 1.0/0.3 & 0/0 & 0/0 & 0.76/0.90\\
none & NTK & $1.0/1.4{\times}10^{-2}$ & 0.20/0 & .085/0.3 & .095/0.4 & 0/0 & 0.83/0.47 & .008/.010\\
\bottomrule
\end{tabular}
\end{table}

\begin{table}[H]
\centering\small
\setlength{\tabcolsep}{3.6pt}
\caption{Near-truth recovery ($\le5\%$ error) on CIFAR-10 fine-tuning ($n=20$, five seeds) across starting perturbation radii $r$, with median final error from $r=25\%$. Standard-decay NTK networks stop at $T=3\times10^{5}$ with $\varepsilon\approx2\times10^{-6}$, and all other networks reach $\varepsilon\le10^{-8}$.}
\label{tab:radii}
\begin{tabular}{@{}lllcccccc@{}}
\toprule
layers & regime & procedure & $r=1\%$ & $5\%$ & $10\%$ & $25\%$ & $50\%$ & median err ($25\%$)\\
\midrule
2 ($m=2^{12}$) & FL & anchored & 1.00 & 1.00 & 1.00 & 0.98 & 0.85 & $5.2\times10^{-5}$\\
2 ($m=2^{12}$) & FL & standard & 0.55 & 0.08 & 0 & 0 & 0 & 0.25\\
2 ($m=2^{12}$) & NTK & anchored & 1.00 & 1.00 & 1.00 & 1.00 & 1.00 & $8.7\times10^{-5}$\\
2 ($m=2^{12}$) & NTK & standard & 0.21 & 0.33 & 0 & 0 & 0 & 0.36\\
3 ($m=1024$) & \muP{} & anchored & 1.00 & 1.00 & 1.00 & 0.99 & 0.88 & $5.9\times10^{-5}$\\
3 ($m=1024$) & \muP{} & standard & 0.64 & 0.39 & 0.02 & 0 & 0 & 0.25\\
\bottomrule
\end{tabular}
\end{table}

\Cref{tab:radii} separates local attraction from starting within the $5\%$ ball. Under standard weight decay the final error stays near $r$, with recovery at most 0.02 from $10\%$ onwards. Anchored points converge back from $25\%$ (median errors $5.2\times10^{-5}$ to $8.7\times10^{-5}$) and mostly from $50\%$ (0.85--1.00).

Without weight decay under feature learning, optimal per-image rescaling $\min_{\gamma\ge0}\|\gamma\hat\vx-\vx\|/\|\vx\|$ lowers the fine-tuned median error only from 0.86 to 0.82 (0\% within $5\%$, $m=2^{12}$, five seeds). Faintness therefore does not account for the error.

The blockwise projected residuals of these fine-tuned networks at $\vtheta$ are 0.99 on the first layer and 0.60 on the readout, against 0.010 and 0.050 in NTK. Evaluating the per-example gradients at $\vtheta_0$ lowers the feature-learning residuals to 0.23 and 0.13, and evaluating them at the midpoint $\tfrac12(\vtheta_0+\vtheta)$ leaves them at 0.97 and 0.57. None of the three evaluation points makes the equation hold under feature learning.

\section{Three-layer experiments}
\label{app:results}

\subsection{CIFAR-10}
\label{app:cifar-deep}

We train three-layer networks with $m_1=m_2=1024$ and $n=20$ (fine-tuned\,/\,from initialisation, five seeds). Running \cref{alg:subspace} in the full input space ($\mU=\mI$) instead of $\mathrm{row}(\Delta\mW_1)$ recovers 0.00 in every seed, in the second-layer search alone and after joint refinement.

\emph{Fine-tuned.} Anchored feature-learning networks reach $\varepsilon=8.8\times10^{-9}$ and give blind and near-truth recovery 1.00 in every seed (second-layer search alone: 0.98), with precision 1 on accepted candidates. The $\Delta\mW_2$ fit residual is $3.1\times10^{-5}$, the geometric mean gap is $s_n/s_{n+1}=9.0\times10^{4}$, and the tangent-kernel change is 0.50 (balanced test accuracy 0.81).

\emph{From initialisation.} Runs stop at $T=3\times10^{5}$ with $\varepsilon=8.2\times10^{-7}$, gap 33, fit residual $9.0\times10^{-4}$, near-truth 0.98 and blind recovery 0.54 (precision 1 in the two seeds that accept candidates). The tangent-kernel change is 0.74 (balanced accuracy 0.75).

\emph{Without weight decay.} Outer-product updates under gradient descent, minibatch SGD or heavy-ball momentum satisfy only the trajectory-feature inclusion
\begin{equation*}
\mathrm{row}(\mW_2^{(T)}-\mW_2^{(0)})\subseteq\Sp\{\vh_1(\vx_i;\vtheta^{(s)}):i\le n,\ s<T\},
\end{equation*}
rather than \cref{prop:rank}. On three-layer CIFAR-10 the final-feature fit residual is 0.7\,/\,0.3 with gap 1.0\,/\,1.1. At both the anchored stopping step and $T$, blind recovery is 0 and near-truth recovery is at most 0.01. Across three-layer MNIST float32 runs without weight decay, blind recovery is 0 in both regimes (\cref{app:single}).

Across $n$ (anchored, feature learning), fine-tuned three-layer networks reach $\varepsilon\le9.5\times10^{-9}$ for $n\le50$. At $n=100$, the two runs trained at $\eta=10^{-4}$ stop at $\varepsilon\approx1.3\times10^{-5}$ (geometric mean over the five runs $1.5\times10^{-7}$). Blind recovery is 1.00, 1.00, 1.00 and 0.93 at $n=10$, 20, 50 and 100 (gaps $3.9\times10^{5}$, $9.0\times10^{4}$, $5.1\times10^{4}$, 284; second-layer search alone: 0.96, 0.98, 0.94, 0.57). From initialisation (runs stopping at $T$, geometric mean $\varepsilon$ between $8.2\times10^{-7}$ and $2.7\times10^{-6}$), blind recovery is 0.76, 0.54, 0.93 and 0.88.

On matched two-layer networks ($m=1365$, geometric mean $\varepsilon\le1.2\times10^{-8}$), blind recovery is 1.00\,/\,0.84, 0.99\,/\,0.87, 0.89\,/\,0.71 and 0.06\,/\,0.07. At $n=20$, adding restarts up to the same wall-clock budget as \cref{alg:subspace} raises matched two-layer recovery to 0.99\,/\,0.98.

Joint optimisation of \eqref{eq:attack} inside $\mathrm{row}(\Delta\mW_1)$, on the same three-layer models, isolates the second-layer objective from the first-layer span restriction. At matched wall-clock time on the same device, it recovers $0.90\,/\,0.97$ at $n=20$ (fine-tuned\,/\,from initialisation) and 0.76 against 1.00 for \cref{alg:subspace} (fine-tuned) at $n=50$. At the matched iteration budget ($R=8$ restarts of up to $10{,}000$ L-BFGS iterations), it recovers $1.00\,/\,0.97$ at $n=20$ and 0.97 at $n=50$, taking 1.3--36 times as long as \cref{alg:subspace} on the fine-tuned models. From initialisation, \cref{alg:subspace} rerun in the same jobs recovers 0.50.

Fine-tuning from a public CIFAR-10 anchor pretrained with weight-decayed minibatch SGD ($\lambda_{\mathrm{pre}}=10^{-3}$) likewise reaches $\varepsilon\le9.4\times10^{-9}$. It gives blind and near-truth recovery 1.00 in both two layers (balanced accuracy 0.82) and three layers (balanced accuracy 0.81), consistent with \cref{cor:ft}(a).

Four-layer networks ($m_1=m_2=m_3=1024$, feature learning, anchored, $n=20$, five seeds) are attacked with \cref{alg:subspace} on $\Delta\mW_2$. On fine-tuned CIFAR-10 they reach $\varepsilon=9.4\times10^{-9}$, with blind and near-truth recovery 1.00 (second-layer search 0.99, gap $3.5\times10^{5}$). On synthetic data from initialisation ($d=10$), training stops at $T$ with $\varepsilon=1.3\times10^{-6}$, and blind recovery is 0.95 (near-truth 1.00, second-layer 0.45, gap 119).

With standard weight decay on CIFAR-10 ($\varepsilon\le9.3\times10^{-9}$, gap 1.0\,/\,1.0, balanced accuracy 0.75\,/\,0.75), the second layer has two distinct neurons and blind recovery is 0. Near-truth starts at $1\%$ drift outside 5\% on many examples (0.63\,/\,0.83) without returning (\cref{tab:radii}).

Across three-layer MNIST ($m=1024,2048$) and synthetic ($m=1024$) networks ($n=20$, both regimes, float64, five seeds), every model has $K_2=2$ distinct second-layer neurons and zero blind recovery. Feature-learning runs reach $\varepsilon\le10^{-8}$ except one synthetic run ($1.1\times10^{-7}$), whereas most NTK runs stop at $T=3\times10^{5}$ or at the 8-hour limit, with geometric mean $\varepsilon$ between $9.6\times10^{-8}$ and $3.6\times10^{-6}$. This contrasts with two-layer standard-decayed networks at scale (\cref{app:twolayer}).

\subsection{Identifiability versus search as the dataset grows}
\label{app:id-vs-search}

\begin{figure}[H]
\centering
\includegraphics[width=\textwidth]{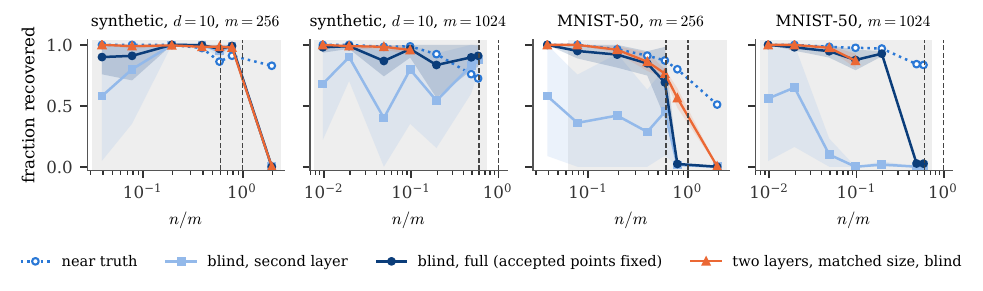}
\caption{Identifiability and search as the private dataset grows (anchored weight decay, feature learning, float64 training, five seeds). Synthetic inputs have $d=10$; MNIST-50 has $d=50$. Widths are $m=256$ and 1024, with $n$ from 10 to 600. Curves show the mean of a near-truth start (dotted), blind second-layer search, the full attack with accepted points kept fixed, and the two-layer stationarity attack at matched size ($m=5739$, 88{,}491, 1521 and 21{,}209), with bands of one standard deviation. Grey: the median $\varepsilon$ exceeds $10^{-7}$. Vertical lines mark $n/m=0.6$ and 1; the largest two-layer models ($m=88{,}491$ and $21{,}209$) were not trained at $n\ge200$.}
\label{fig:infosearch}
\end{figure}

\Cref{fig:infosearch} separates local identifiability from blind search as $n$ grows. The sweep uses anchored feature-learning networks with $n\in\{10,20,50,100,150,200,500\}$ ($m=256$) and $n\in\{10,20,50,100,200,500,600\}$ ($m=1024$), synthetic data ($d=10$) and MNIST-50, and two-layer models of approximately matched parameter count, 140 three-layer and 110 two-layer networks in total. The largest two-layer models were not trained at $n\ge200$.

Near-truth starts recover every point in 29 of the 31 three-layer networks that reach $\varepsilon\le10^{-7}$ (0.99 and 0.96 in the other two). Only 4 of the 80 three-layer networks with $n\ge100$ reach $\varepsilon\le10^{-8}$ within the step limit, and over the 84 networks with $\varepsilon>10^{-6}$ the mean near-truth recovery is 0.86. The smallest column-normalised Jacobian singular value is at least $10^{-3}$ in all 160 (of the 250 two- and three-layer) networks where it was computed.

For runs from initialisation (most of which stop at $T=3\times10^{5}$ before $\varepsilon\le10^{-8}$ at $m=1024$ and large $n$), three-layer blind recovery is:
\begin{itemize}
\item at $m=256$, 0.90--1.00 on synthetic data up to $n=200$ (0.00 at $n=500>m_1$, where $D_S$ is vacuous by \cref{sec:depth}), and 1.00, 0.95, 0.92, 0.85, 0.69 on MNIST-50 for $n=10,20,50,100,150$ (falling to 0.02 at $n=200$);
\item at $m=1024$, 0.83--0.99 on synthetic data all the way to $n=600$ (0.90 and 0.91 at $n=500,600$), and 1.00, 0.98, 0.95, 0.88, 0.93 on MNIST-50 up to $n=200$ (falling to 0.03 at $n=500,600$).
\end{itemize}
On matched two-layer networks, blind recovery is:
\begin{itemize}
\item matched to $m=256$, 0.98--1.00 on synthetic data up to $n=200$, and 1.00, 1.00, 0.96, 0.86, 0.77 on MNIST-50 for $n=10,20,50,100,150$ (0.56 at $n=200$);
\item matched to $m=1024$, 1.00, 0.99, 0.98, 0.96 on synthetic data and 1.00, 1.00, 0.98, 0.87 on MNIST-50 for $n=10,20,50,100$.
\end{itemize}
At $n=500$, neither depth recovers more than 0.004 at $m=256$ or its matched size.

We rescaled the acceptance threshold $\tau^2$ by factors from $0.01$ to $100$ and varied the support tolerance $\tau_{\mathrm{sup}}\in\{10^{-4},10^{-3},10^{-2},10^{-1}\}$ across the 102 anchored three-layer runs (86 configurations, float64 and float32). Because the support check implies $D_{S_{\hat q}}<\tau_{\mathrm{sup}}^2$ (\cref{app:details}), the effective bound on $D_{S_{\hat q}}$ is $\min\{\tau^2,\tau_{\mathrm{sup}}^2\}$, and the factor on $\tau^2$ changes accepted precision in only 9 of the 290 (run, tolerance) pairs with accepted candidates.
\begin{itemize}
\item \emph{Default $\tau_{\mathrm{sup}}=10^{-3}$.} Accepted precision is 1.00 wherever a candidate is accepted, except at $n=500>m_1=256$, where no correct candidate is accepted, and on synthetic data with $d=784$ (0.42 under feature learning and 0.75 in NTK).
\item \emph{Looser tolerances.} At $\tau_{\mathrm{sup}}=10^{-2}$ more points are accepted in some runs that stop above $\varepsilon=10^{-8}$ (for example, 0.90 at precision 1.00 on float64 MNIST-50 with $n=100$, against none at the default), but several float32 runs from initialisation then accept only wrong candidates.
\end{itemize}

\subsection{Input dimension}

We train in float64 with $n=20$ and five seeds, using $m=1024$ for $d\le200$ and $m=2048$ for $d=784$. The attack started near the truth recovers 1.00 at every $d$ in both regimes, except 0.99 under feature learning at $d=784$. Second-layer search restricted to $\mathrm{row}(\Delta\mW_1)$ recovers:
\begin{itemize}
\item 0.90 (FL, $\varepsilon=2.1\times10^{-7}$) and 1.00 (NTK) at $d=10$;
\item 1.00 at $d=50$;
\item 1.00 (FL) and 0.99 (NTK) at $d=200$;
\item 1.00 in both regimes at $d=784$.
\end{itemize}
NTK networks reach $\varepsilon\le9.3\times10^{-9}$ everywhere, and FL networks reach $\varepsilon\in[1.2\times10^{-8},5.0\times10^{-8}]$ for $d\ge50$ (geometric means). The full attack recovers at least 0.99 at every $d$, including 1.00 in both regimes at $d=784$. Accepted precision is 1.00 for $d\le200$, and 0.42 (FL) and 0.75 (NTK) at $d=784$, where on average 53 and 35 candidates are accepted for $n=20$. Running \cref{alg:subspace} in the full input space ($\mU=\mI$) at $d\in\{50,200,784\}$ (where $m_1\ge q+d+1$ holds) recovers 1.00, 1.00, 0.67 (FL) and 1.00, 0.79, 0.05 (NTK) in the second-layer search alone, and 1.00, 1.00, 0.75 (FL) and 1.00, 0.96, 0.05 (NTK) after joint refinement.

\section{Single-precision training and private images}
\label{app:precision-results}
\label{app:single}

Where both training precisions are reported, float32 and float64 twins share their anchor, data and seed. We compare float32 and float64 gradient-descent training on two tasks:
\begin{itemize}
\item MNIST fine-tuning ($n=20$, pretrained anchor, five seeds; $m_1=m_2=2048$ for three layers and matched $m=7387$ for two layers; \cref{tab:single-images});
\item CIFAR-10 ($n=20$, both starting points, five seeds; \cref{tab:single-cifar}).
\end{itemize}
Blind recovery on anchored float32 networks is 0.92 (3L FL), 0.94 (3L NTK), 0.99 (2L FL) and 0.99 (2L NTK) on MNIST, and 0.96 (3L FL fine-tuned), 0.79 (3L FL from initialisation), 0.94--0.96 (3L NTK), 0.98--0.99 (2L FL) and 0.90--0.99 (2L NTK) on CIFAR-10.

Without weight decay in float32 on MNIST, feature-learning networks yield 0.00 blind recovery at both depths, and NTK networks yield 0.17--0.19 (two layers) and 0.00 (three layers). Standard weight decay yields 0.00 everywhere.

\begin{table}[H]
\centering\small
\setlength{\tabcolsep}{2.4pt}
\caption{Anchored fine-tuning on MNIST in float32 vs.\ float64 ($n=20$, five seeds, $m_1=m_2=2048$ for 3L and $m=7387$ for 2L). Blind: \cref{alg:subspace} ($\hat q=n$) or two-layer attack; gap: geometric mean $s_n/s_{n+1}$ of $\Delta\mW_2$; $\varepsilon$: geometric mean; bal.\ acc.: balanced test accuracy. $\smin$ is computed in the coordinates of the input span. Two of the five 3L \muP{} float64 runs stop at $T$ ($\varepsilon=3.3\times10^{-8}$ and $1.7\times10^{-7}$).}
\label{tab:single-images}
\begin{tabular}{@{}llcccccc@{}}
\toprule
layers & regime & blind f32\,/\,f64 & near f32 & $\smin$ f32 & gap f32\,/\,f64 & $\varepsilon$ f32\,/\,f64 & bal.\ acc.\ f32\,/\,f64\\
\midrule
3 & \muP{} & 0.92\,/\,1.00 & 0.93 & 0.020 & 1.0\,/\,$565$ & $3.1\times10^{-5}$\,/\,$2.1\times10^{-8}$ & 0.762\,/\,0.762\\
3 & NTK & 0.94\,/\,1.00 & 0.92 & 0.017 & 1.0\,/\,$862$ & $6.4\times10^{-4}$\,/\,$9.3\times10^{-9}$ & 0.801\,/\,0.801\\
2 & FL & 0.99\,/\,0.99 & 0.99 & 0.026 & -- & $5.4\times10^{-7}$\,/\,$9.1\times10^{-9}$ & 0.769\,/\,0.769\\
2 & NTK & 0.99\,/\,1.00 & 0.99 & 0.014 & -- & $7.2\times10^{-5}$\,/\,$9.5\times10^{-9}$ & 0.808\,/\,0.808\\
\bottomrule
\end{tabular}
\end{table}

\paragraph{Second-layer spectral gaps in float32.}
In float32 training, $s_n/s_{n+1}$ of $\Delta\mW_2$ stays at $1.0$--$1.3$ across three-layer MNIST, CIFAR-10, synthetic and MNIST-50 runs. The rank-one support tolerance $\tau_{\mathrm{sup}}=10^{-3}$ therefore keeps accepted precision at $1.00$ by accepting almost nothing (standalone second-layer recovery 0.00).

The search starts at $k_S=\hat q=n$. Candidates ranked by $D_{S_n}$ initialise the joint refinement \eqref{eq:attack}, which recovers 0.92--0.94 on MNIST and 0.96 on fine-tuned CIFAR-10.

Two controls from our diagnostic ablation locate the source of the float32 floor.
\begin{enumerate}[label=(\roman*)]
\item Casting float64-trained CIFAR-10 models to float32 at release changes $\Delta\vtheta$ by at most $1.0\times10^{-5}$ (relative). It lowers the $\Delta\mW_1$ gap $s_n/s_{n+1}$ to $4\times10^{2}$--$4\times10^{6}$ and the three-layer $\Delta\mW_2$ gap to 106 fine-tuned and 21 from initialisation (geometric means), still above the 1.0--1.3 of float32 training. Blind recovery on the cast models is $1.00\,/\,0.97$ in three layers and $1.00\,/\,0.93$ (FL) and $1.00\,/\,0.99$ (NTK) in two layers, which rules out release rounding.
\item Training in float32 while storing $\Delta\vtheta=\vtheta-\vtheta_0$ separately lowered the fine-tuned three-layer CIFAR-10 residual from $\varepsilon=2.7\times10^{-4}$ to $4.3\times10^{-8}$ (three of five runs reach $10^{-8}$) and restored $s_n/s_{n+1}=89$, with second-layer search alone recovering 0.96 against 0.00.
\end{enumerate}
Standard float32 training therefore stalls when small updates are rounded away in $\mW_2=\mW_{2,0}+\Delta\mW_2$.

\begin{table}[H]
\centering\small
\setlength{\tabcolsep}{3.4pt}
\caption{Anchored training on CIFAR-10 in float32 vs.\ float64 ($n=20$, five seeds). Kernel: relative tangent-kernel change; bal.\ acc.: balanced test accuracy (f32). 3L NTK float64 was not run; 3L FL from-init.\ float64 stops at $T$ with $\varepsilon=8.2\times10^{-7}$.}
\label{tab:single-cifar}
\begin{tabular}{@{}lllccccc@{}}
\toprule
layers & regime & start & blind f32\,/\,f64 & near f32 & $\varepsilon$ f32 (geo) & kernel & bal.\ acc.\\
\midrule
2 ($m=4096$) & FL & fine-tuned & 0.99\,/\,1.00 & 0.99 & $7.7\times10^{-6}$ & 0.19 & 0.819\\
2 ($m=4096$) & FL & from init. & 0.98\,/\,0.95 & 1.00 & $6.5\times10^{-7}$ & 0.71 & 0.749\\
2 ($m=4096$) & NTK & fine-tuned & 0.99\,/\,1.00 & 0.94 & $1.4\times10^{-4}$ & 0.006 & 0.804\\
2 ($m=4096$) & NTK & from init. & 0.90\,/\,0.99 & 0.86 & $1.0\times10^{-4}$ & 0.007 & 0.742\\
3 ($m=1024$) & \muP{} & fine-tuned & 0.96\,/\,1.00 & 0.96 & $2.7\times10^{-4}$ & 0.50 & 0.812\\
3 ($m=1024$) & \muP{} & from init. & 0.79\,/\,0.54 & 0.91 & $2.5\times10^{-5}$ & 0.75 & 0.749\\
3 ($m=1024$) & NTK & fine-tuned & 0.96\,/\,-- & 0.95 & $4.6\times10^{-4}$ & 0.03 & 0.815\\
3 ($m=1024$) & NTK & from init. & 0.94\,/\,-- & 0.88 & $7.5\times10^{-4}$ & 0.08 & 0.731\\
\bottomrule
\end{tabular}
\end{table}

\begin{table}[H]
\centering\small
\setlength{\tabcolsep}{3.4pt}
\caption{Float32 vs.\ float64 training against $n$ (three layers, anchored, \muP{}, from initialisation, $m=1024$, five seeds). From-initialisation float64 runs stop at $T=3\times10^{5}$ before reaching $\varepsilon\le10^{-8}$.}
\label{tab:single-n}
\begin{tabular}{@{}llccccc@{}}
\toprule
data & $n$ & near f32\,/\,f64 & sub f32\,/\,f64 & blind full f32\,/\,f64 & $\varepsilon$ f32\,/\,f64 & gap f32\,/\,f64\\
\midrule
synthetic $d=10$ & 20 & 0.84\,/\,1.00 & 0.00\,/\,0.90 & 0.56\,/\,0.99 & $6.3\times10^{-4}$\,/\,$2.1\times10^{-7}$ & 1.3\,/\,600\\
synthetic $d=10$ & 50 & 0.70\,/\,0.98 & 0.00\,/\,0.40 & 0.44\,/\,0.83 & $2.0\times10^{-4}$\,/\,$1.2\times10^{-6}$ & 1.1\,/\,20\\
synthetic $d=10$ & 100 & 0.55\,/\,0.99 & 0.00\,/\,0.80 & 0.29\,/\,0.98 & $2.1\times10^{-4}$\,/\,$4.8\times10^{-7}$ & 1.0\,/\,16\\
MNIST-50 & 20 & 0.99\,/\,1.00 & 0.00\,/\,0.65 & 0.96\,/\,0.98 & $3.1\times10^{-5}$\,/\,$3.0\times10^{-7}$ & 1.2\,/\,973\\
MNIST-50 & 50 & 0.97\,/\,0.98 & 0.00\,/\,0.10 & 0.94\,/\,0.95 & $1.8\times10^{-5}$\,/\,$4.4\times10^{-6}$ & 1.1\,/\,17\\
MNIST-50 & 100 & 0.93\,/\,0.98 & 0.00\,/\,0.00 & 0.83\,/\,0.86 & $4.3\times10^{-5}$\,/\,$6.2\times10^{-6}$ & 1.0\,/\,3.9\\
\bottomrule
\end{tabular}
\end{table}

Across $n\in\{20,50,100\}$ on synthetic data and MNIST-50 (\cref{tab:single-n}), float32 momentum training produces $s_n/s_{n+1}\le1.3$ and zero standalone acceptance. Yet $\hat q=n$ recovers 0.96, 0.94 and 0.83 on MNIST-50, and 0.56, 0.44 and 0.29 on synthetic $d=10$, where float32 stops at larger $\varepsilon=2\text{--}6\times10^{-4}$.

At $n=500$ ($n/m\approx0.5$, float64 only), even float64 gives gap $\approx1.1$--$1.2$, with blind recovery 0.90 on synthetic data and 0.03 on MNIST-50 (near-truth 0.76 and 0.84).

\section{Utility, regularisation strength, minibatch SGD and logistic loss}
\label{app:ablations}

\paragraph{Held-out utility and regularisation strength.}
\Cref{tab:utility-lam} reports balanced test accuracy on the 5,000 held-out private-class images alongside reconstruction across $\lambda\in\{10^{-3},10^{-2},10^{-1},1\}$ on CIFAR-10 ($n=20$, fine-tuned, fixed budget $3\times10^{5}$ momentum steps or $\varepsilon\le10^{-8}$), and at $\lambda=0.1$ on MNIST (\cref{tab:single-images}).

\emph{Standard weight decay.} Driven to stationarity, standard weight decay ($\bar\vtheta=0$) makes \eqref{eq:objective} independent of $\vtheta_0$. On CIFAR-10 its fine-tuned balanced accuracy (0.746 in two-layer FL and three-layer $\mu$P at $\lambda=0.1$) matches training from random initialisation (0.749 and 0.75). Without weight decay, fine-tuning reaches 0.776 and 0.75.

\emph{An anchor that transfers well.} When the public anchor transfers well (CIFAR-10 vehicles vs.\ animals), anchored fine-tuning keeps 0.812--0.819 balanced accuracy for $\lambda\ge10^{-2}$. Blind recovery rises from 0.00 at $\lambda=10^{-3}$ ($\varepsilon\approx0.4$--$0.8$) to 0.93--0.98 at $\lambda=10^{-2}$, already before stationarity ($\varepsilon\approx0.8\text{--}1.3\times10^{-4}$), and to 1.00 for $\lambda\ge0.1$. Standard decay instead yields zero blind recovery and loses about 6--7 points of balanced accuracy at $\lambda\ge10^{-2}$.

\emph{An anchor near chance.} When the public anchor starts near chance on the downstream task (balanced accuracy 0.50; MNIST digits 0--4 fine-tuned on 5--9 odd vs.\ even), staying near $\vtheta_0$ lowers three-layer $\mu$P balanced accuracy: 0.762 anchored against 0.819--0.820 standard (\cref{tab:sgd}). In NTK, anchored fine-tuning reaches 0.801 in 3L and 0.808 in 2L.

\begin{table}[H]
\centering\small
\setlength{\tabcolsep}{3.0pt}
\caption{Balanced test accuracy and blind recovery on CIFAR-10 fine-tuning ($n=20$, five seeds, fixed budget $3\times10^{5}$ momentum steps or $\varepsilon\le10^{-8}$; $\lambda=0.1$ from \cref{tab:cifar} and \cref{app:cifar-deep}). $\varepsilon$ and $\rho$ are geometric means; near: $1\%$ near-truth recovery ($\le5\%$).}
\label{tab:utility-lam}
\begin{tabular}{@{}llccccc@{}}
\toprule
layers & procedure & $\lambda$ & balanced acc. & $\varepsilon$ ($\rho$) & blind recovered & near\\
\midrule
2 (FL, $m=4096$) & anchored & $10^{-3}$ & 0.816 & 0.4 (0.6) & 0.00 & 0.00\\
2 (FL, $m=4096$) & anchored & $10^{-2}$ & 0.818 & $7.9\times10^{-5}$ ($8.9\times10^{-3}$) & 0.98 & 0.96\\
2 (FL, $m=4096$) & anchored & $10^{-1}$ & 0.819 & $5.5\times10^{-9}$ ($7.4\times10^{-5}$) & 1.00 & 1.00\\
2 (FL, $m=4096$) & anchored & $1$ & 0.819 & $8.0\times10^{-9}$ ($9.0\times10^{-5}$) & 1.00 & 1.00\\
2 (FL, $m=4096$) & standard & $10^{-3}$ & 0.752 & 0.4 (0.7) & 0.00 & 0.00\\
2 (FL, $m=4096$) & standard & $10^{-2}$ & 0.745 & $4.3\times10^{-7}$ ($6.6\times10^{-4}$) & 0.00 & 0.21\\
2 (FL, $m=4096$) & standard & $10^{-1},1$ & 0.746--0.749 & ${\le}9.3\times10^{-9}$ (${\le}9.6\times10^{-5}$) & 0.00 & 0.57--1.00\\
\midrule
3 (\muP{}, $m=1024$) & anchored & $10^{-3}$ & 0.804 & 0.8 (0.9) & 0.00 & 0.00\\
3 (\muP{}, $m=1024$) & anchored & $10^{-2}$ & 0.812 & $1.3\times10^{-4}$ ($1.1\times10^{-2}$) & 0.93 & 0.93\\
3 (\muP{}, $m=1024$) & anchored & $10^{-1}$ & 0.812 & $8.8\times10^{-9}$ ($9.4\times10^{-5}$) & 1.00 & 1.00\\
3 (\muP{}, $m=1024$) & anchored & $1$ & 0.812 & $8.1\times10^{-9}$ ($9.0\times10^{-5}$) & 1.00 & 1.00\\
3 (\muP{}, $m=1024$) & standard & $10^{-3}$ & 0.748 & 0.9 (1.0) & 0.00 & 0.00\\
3 (\muP{}, $m=1024$) & standard & $10^{-2}$ & 0.745 & $2.4\times10^{-6}$ ($1.6\times10^{-3}$) & 0.00 & 0.16\\
3 (\muP{}, $m=1024$) & standard & $10^{-1},1$ & 0.746--0.752 & ${\le}8.8\times10^{-9}$ (${\le}9.4\times10^{-5}$) & 0.00 & 0.63--1.00\\
\bottomrule
\end{tabular}
\end{table}

\paragraph{Minibatch SGD.}
With batch size $B=5$ or $10$ on $n=20$ examples ($2\times10^{5}$ minibatch steps with heavy-ball momentum, \cref{tab:sgd}), minibatch gradient noise leaves anchored runs at $\varepsilon$ between $4.4\times10^{-7}$ and $3.6\times10^{-3}$ ($B=5$). A cosine schedule to $0.01\eta_0$ ends at a smaller $\varepsilon$ than a constant step on two-layer CIFAR-10, and at a larger one in the other settings.

Under minibatch SGD, $\mathrm{row}(\Delta\mW_1)\subseteq\Sp\{\vx_i\}$ still holds. From anchored runs with a constant step and $B=5$, the blind attack recovers 0.94 (two layers) and 0.92 (three layers) on CIFAR-10, and 0.98 and 0.82 on MNIST. With $B=10$ it recovers 0.99, 0.93, 0.98 and 0.74, and with the cosine schedule 0.58--0.98. Float64 and float32 cosine SGD behave similarly (1.00 and 0.90 against 0.98 and 0.89 on CIFAR-10 with $B=5$), and standard weight decay yields 0.00 blind recovery in every setting.

\begin{table}[H]
\centering\small
\setlength{\tabcolsep}{3.0pt}
\caption{Minibatch SGD ($2\times10^{5}$ steps with heavy-ball momentum $\gamma=0.9$, $\lambda=0.1$, $n=20$, fine-tuned, five seeds, float32 unless marked f64). $\varepsilon$ and balanced accuracy are for $B=5$.}
\label{tab:sgd}
\begin{tabular}{@{}llllcccc@{}}
\toprule
data & layers & proc. & sched. & $\varepsilon$ (geo) & bal.\ acc. & blind, $B=5$ & blind, $B=10$\\
\midrule
CIFAR-10 & 2 FL & anch. & const\,/\,cos & $1.6\times10^{-4}$\,/\,$3.3\times10^{-5}$ & 0.819\,/\,0.819 & 0.94\,/\,0.98 & 0.99\,/\,0.97\\
CIFAR-10 & 2 FL & anch. & cos (f64) & $3.4\times10^{-5}$ & 0.819 & 1.00 & 0.97\\
CIFAR-10 & 3 \muP{} & anch. & const\,/\,cos & $2.0\times10^{-3}$\,/\,$3.6\times10^{-3}$ & 0.813\,/\,0.813 & 0.92\,/\,0.89 & 0.93\,/\,0.88\\
CIFAR-10 & 3 \muP{} & anch. & cos (f64) & $2.6\times10^{-4}$ & 0.813 & 0.90 & 0.96\\
CIFAR-10 & 2\,/\,3 & std. & const, cos & $1.2\times10^{-8}$--$1.6\times10^{-4}$ & 0.746 & 0.00 & 0.00\\
\midrule
MNIST & 2 FL & anch. & const\,/\,cos & $4.4\times10^{-7}$\,/\,$5.9\times10^{-5}$ & 0.769\,/\,0.769 & 0.98\,/\,0.91 & 0.98\,/\,0.95\\
MNIST & 3 \muP{} & anch. & const\,/\,cos & $1.1\times10^{-4}$\,/\,$6.6\times10^{-4}$ & 0.762\,/\,0.762 & 0.82\,/\,0.58 & 0.74\,/\,0.59\\
MNIST & 2\,/\,3 & std. & const, cos & $8.9\times10^{-9}$--$1.5\times10^{-4}$ & 0.819--0.820 & 0.00 & 0.00\\
\bottomrule
\end{tabular}
\end{table}

\paragraph{Logistic loss.}
Replacing the squared loss by $\ell(f,y)=\log(1+e^{-yf})$ on CIFAR-10 fine-tuning ($n=20$, $\lambda=0.1$, float64, five seeds) leaves every training point strictly active at finite weights, because $\ell'(f,y)\neq0$. The mean $\min_i|\beta_i|$ and $\max_i|\beta_i|$ are $0.05$ and $0.41$ in two layers and $0.12$ and $0.17$ in three layers.

Anchored blind and near-truth recovery are 1.00 in two layers ($\varepsilon=7.0\times10^{-9}$, balanced accuracy 0.784) and in three layers ($\varepsilon=9.3\times10^{-9}$, balanced accuracy 0.786). Without weight decay, blind recovery is 0.00 ($\varepsilon=5.9\times10^{-2}$ and $6.4\times10^{-2}$, balanced accuracy 0.763 and 0.765).

A smaller $|\beta_i|$ scales down example $i$'s rank-one contribution to $\Delta\mW_2$ in \cref{prop:rank} (upper-bounding $s_q(\Delta\mW_2)$ by Weyl's inequality) and to $\Delta\vtheta$ in \eqref{eq:stat-deep}. Examples with weaker coefficients therefore contribute less signal. Empirically, the per-example near-truth error correlates negatively with $|\beta_i|$ (mean Spearman correlation $-0.51$ in two layers and $-0.53$ in three layers, over five seeds), and the per-example blind error more weakly ($-0.30$ and $-0.09$).

\end{document}